\documentclass[10pt,twocolumn,letterpaper]{article}

\usepackage[pagenumbers]{cvpr}

\usepackage[OT1]{fontenc}

\usepackage{cuted} 

\usepackage{currfile} 

\usepackage{needspace}

\usepackage[colaction]{multicol}

\definecolor{cvprblue}{rgb}{0.21,0.49,0.74}
\usepackage[pagebackref,breaklinks,colorlinks,allcolors=cvprblue]{hyperref}

\title{CamDoctor: Benchmarking, Diagnosing, and Correcting Failures in Camera-Controlled Video Generation}

\author{Haoyu Tang\qquad Lisheng Wen\qquad Lei Zhang\textsuperscript{*}\\
Chongqing University\\
{\small \textsuperscript{*}Corresponding author}}

\usepackage{pifont}
\usepackage{float}
\usepackage{multirow}

\makeatletter
\patchcmd{\@maketitle}{\vspace*{12pt}}{\vspace*{0pt}}{}{\PackageError{CamDoctor}{Unexpected title footer spacing}{Check cvpr.sty}}
\patchcmd{\@maketitle}{\vspace*{24pt}}{\vspace*{8pt}}{}{\PackageError{CamDoctor}{Unexpected title byline spacing}{Check cvpr.sty}}
\makeatother

\begin{document}
\maketitle

\begin{strip}
\centering

\includegraphics[width=\textwidth]{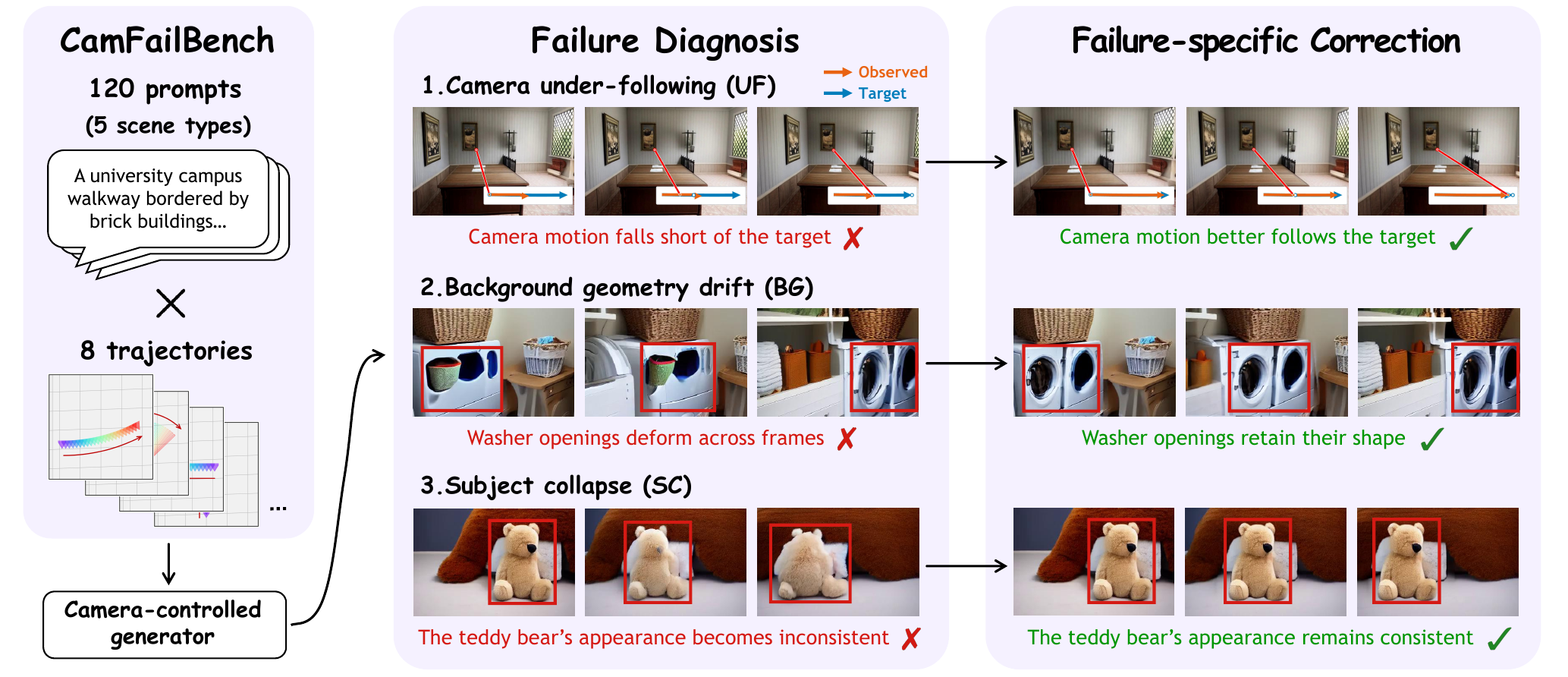}

\captionsetup{hypcap=false}
\captionof{figure}{\textbf{Overview of CamFailBench and CamDoctor.} Video generators conditioned on camera trajectories still face major challenges in overcoming common failures, including camera under-following (UF), background geometry drift (BG), and subject collapse (SC). CamDoctor addresses these challenges through a training-free, plug-and-play framework that unifies failure diagnosis and targeted (failure-specific) correction in a closed loop. To support this framework, CamFailBench provides a standardized testbed with structured prompt--trajectory pairs, enabling cross-generator evaluation of diagnosis and correction.}
\captionsetup{hypcap=true}

\label{fig:pipeline}
\end{strip}
\begin{abstract}
Camera-controlled video generation enables viewpoint control through prescribed camera trajectories, yet existing models remain susceptible to three typical failure modes: camera under-following (UF), background geometry drift (BG), and subject collapse (SC). Despite advances in camera-controlled video generation, video evaluation and video refinement, systematic diagnosis and targeted correction of these failures remain underexplored. To address this gap, we introduce \textbf{CamDoctor}, a training-free, plug-and-play framework that unifies failure diagnosis and targeted correction in a closed loop. For cross-generator evaluation, we introduce \textbf{CamFailBench}, a structured benchmark comprising 960 prompt--trajectory pairs formed by crossing 120 prompts balanced across five scene categories with eight camera-trajectory settings. CamDoctor first performs shared subject and background analysis on generated videos to diagnose failures. These diagnoses and the shared analysis further guide camera-response refinement, background repair, and subject restoration to produce candidate videos. These candidates are then re-diagnosed and accepted only when they resolve the target failures and pass all safeguards. Across seven camera-controlled generators, CamDoctor achieves a macro-averaged complete correction rate of 83.45\% on initially flagged videos. Controlled validation and human annotations support diagnostic reliability, while human evaluation indicates that correction clearly improves visual quality.
\end{abstract}

\section{Introduction}

\label{sec:intro}

Recent advances in video generation have extended controllability beyond textual content to explicit camera motion, allowing users to prescribe how the viewpoint evolves over time~\cite{he2025cameractrl,wang2024motionctrl,bahmani2025ac3d}. For example, users can specify viewpoint motion through camera rotations, translations and orbiting motions, expanding the controllability of video generation for applications such as cinematic content creation~\cite{he2025cameractrl}, virtual production~\cite{10.1145/3757377.3763888}, and interactive scene synthesis~\cite{He_2025_ICCV}.

\begin{figure}[t]
    \centering
    \includegraphics[width=\columnwidth]{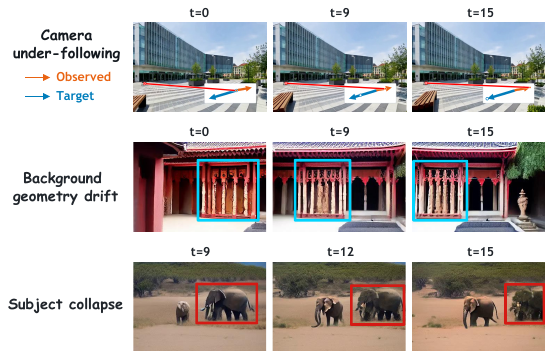}
    \caption{\textbf{Three characteristic failure modes.}
UF: observed motion (orange) opposes the target direction (blue).
BG: the temple's vertical structures deform across frames (cyan boxes).
SC: the elephant progressively transforms into vegetation (red boxes).}
    \label{fig:failure_taxonomy}
\end{figure}

However, explicit camera conditioning does not guarantee reliable camera-controlled generation. Given valid camera trajectories, existing generators can exhibit failures in how camera motion, scene structure and foreground subjects evolve over time. Prior studies have reported related issues, including limited or inaccurate camera motion~\cite{Cheong_2025_BMVC}, non-rigid deformation under camera movement~\cite{gu2026geco}, and object distortion or texture collapse~\cite{cheng2026moca}. We systematically organize these observations into three characteristic failure modes. (1)~\textit{Camera under-following (UF)} occurs when the realized camera motion is insufficient in magnitude or inconsistent in direction with the prescribed trajectory. (2)~\textit{Background geometry drift (BG)} refers to persistent geometric inconsistencies in background structures during camera movement. (3)~\textit{Subject collapse (SC)} captures abnormal changes in subject appearance, geometry, or spatial position across frames. Representative examples of these three failure modes are shown in Fig.~\ref{fig:failure_taxonomy}.

Existing video refinement methods address failures in generated outputs. For example, feedback-guided refinement methods target text--video misalignment~\cite{lee2026self,chen2026mllm} or physical inconsistency~\cite{xue2025phyt2v,guan2026agentic}. However, these methods do not provide a systematic solution to UF, BG, and SC under prescribed camera trajectories. Reliably correcting these failures remains challenging and underexplored.

To bridge this gap, we introduce \textbf{CamDoctor}, a training-free, plug-and-play framework for systematically diagnosing and correcting failures in camera-controlled video generation (Fig.~\ref{fig:pipeline}). CamDoctor first analyzes subjects and backgrounds to extract appearance, spatial, and motion cues for both failure diagnosis and targeted correction. It then diagnoses UF by assessing camera-response magnitude and direction relative to the prescribed trajectory, BG by detecting persistent background inconsistency, and SC by evaluating subject appearance consistency and position stability. Guided by these diagnoses, CamDoctor performs camera-response refinement, localized temporal background repair, or anchor-guided subject restoration to produce candidate videos without retraining the underlying generator. These candidates are re-diagnosed using the same UF, BG, and SC assessments and accepted only when they resolve the target failures and satisfy all safeguards. These safeguards include checks to ensure that no new failures remain and that diagnostic validity and subject observability are preserved.

To support CamDoctor's failure diagnosis and correction across diverse scenes and camera motions, we introduce \textbf{CamFailBench}, which provides structured prompt--trajectory inputs for video generation. It fully crosses 120 prompts balanced across 5 scene categories with 8 camera-trajectory settings, yielding 960 standardized prompt--trajectory pairs. This design supports comparing failure rates, failure type distributions and correction outcomes across generators, scene categories, and camera trajectories.

Our contributions are threefold:
\begin{itemize}
    \item We introduce \textbf{CamDoctor}, a training-free, plug-and-play framework that uses shared subject and background evidence to diagnose failures and guide targeted correction.

    \item We introduce \textbf{CamFailBench}, a failure-centric benchmark comprising 960 prompt--trajectory pairs for comparing diagnostic and correction outcomes across generators, scene categories, and camera trajectories.

    \item CamDoctor achieves an 83.45\% macro-averaged complete correction rate across seven camera-controlled generators. Extensive experiments demonstrate the reliability of its diagnosis and the effectiveness of its correction.
\end{itemize}

\section{Related work}

\begin{table*}[!t]
  \centering
  \caption{\textbf{Comparison of evaluation-set coverage.}
  We compare input counts, content organization, camera-motion coverage, and content--motion crossing. Checkmarks indicate satisfied criteria; crosses indicate unmet criteria.}
  \label{tab:dataset_comparison}
  \small
  \setlength{\tabcolsep}{3pt}
  \renewcommand{\arraystretch}{1.12}
  \newcommand{\cbY}{\textcolor[RGB]{34,139,34}{\ding{51}}}
  \newcommand{\cbN}{\textcolor[RGB]{210,35,25}{\ding{55}}}
  \begin{tabular*}{\textwidth}{@{\extracolsep{\fill}}lcccccc@{}}
    \toprule
    Design property
      & \shortstack{GeCo-Eval\\\cite{gu2026geco}}
      & \shortstack{R2M-Bench\\\cite{gu2026r2m}}
      & \shortstack{CamWorldQA\\\cite{li2026camworldqa}}
      & \shortstack{WRBench\\\cite{lu2026current}}
      & \shortstack{MotionCtrl\\eval.~\cite{wang2024motionctrl}}
      & \shortstack{\textbf{CamFailBench}\\\textbf{(Ours)}} \\
    \midrule
    Number of test inputs
      & 80 & 300 & 120 & 300/400/500 & 407 & \textbf{960} \\
    \midrule
    Balanced content strata
      & \cbY & \cbN & \cbY & \cbY & \cbN & \cbY \\
    Subject-/scene-centric groups
      & \cbY & \cbN & \cbY & \cbN & \cbN & \cbY \\
    Background-type groups
      & \cbY & \cbY & \cbY & \cbY & \cbN & \cbY \\
    \midrule
    Numerical camera conditions
      & \cbN & \cbY & \cbY & \cbY & \cbY & \cbY \\
    Rotation and translation
      & \cbY & \cbY & \cbN & \cbN & \cbY & \cbY \\
    Compound camera motion
      & \cbY & \cbY & \cbN & \cbN & \cbY & \cbY \\
    \midrule
    Full content--motion crossing
      & \cbN & \cbY & \cbY & \cbY & \cbN & \cbY \\
    \bottomrule
  \end{tabular*}
  \par\smallskip
  \begin{minipage}{\textwidth}
    \footnotesize
    Input counts exclude repetitions across models and random seeds.
    WRBench uses 300, 400, or 500 inputs depending on the evaluated model.
  \end{minipage}
\end{table*}

\textbf{Camera-Controlled Video Generation.} \emph{Training-based methods} learn control modules or fine-tune generators to enable camera control. MotionCtrl and CameraCtrl incorporate camera poses via learned modules~\cite{wang2024motionctrl,he2025cameractrl}. AC3D~\cite{bahmani2025ac3d} refines where and when camera conditions enter diffusion transformers. CMG~\cite{Cheong_2025_BMVC} combines camera augmentation during training with camera-motion guidance during sampling. GEN3C~\cite{ren2025gen3c} conditions generation on target-trajectory 3D-cache renderings. OmniCamera~\cite{wang2026omnicamera} supports flexible combinations of camera and content conditions, and UCPE~\cite{zhang2026unified} handles diverse intrinsics and lens distortions. \emph{Training-free methods} achieve camera control by steering pretrained generators at inference time. CamTrol~\cite{ICLR2025_d344cc77} initializes camera-aware noisy latents from point-cloud renderings. Latent-Reframe~\cite{zhou2025latent} reframes intermediate predictions using time-aware point clouds. WorldForge~\cite{song2026taming} applies trajectory-aligned sampling guidance. CamDoctor complements this line of work by explicitly diagnosing failures in generated videos and applying targeted corrections without retraining the underlying generators.

\textbf{Video Evaluation.} VBench~\cite{huang2024vbench} and EvalCrafter~\cite{liu2024evalcrafter} assess visual quality, temporal consistency, motion, and text--video alignment. VideoScore~\cite{he2024videoscore} learns to predict human quality ratings. FVMD~\cite{liu2024fr} evaluates motion consistency through distributions of keypoint-based motion features. WorldScore~\cite{duan2025worldscore} evaluates camera controllability and 3D consistency, while CWQA~\cite{li2026camworldqa} predicts perceptual quality scores for camera-controlled generated videos.  These methods primarily evaluate generation outcomes through quality and consistency scores, which do not necessarily reveal the underlying problems behind poor outcomes. CamDoctor complements such evaluation through systematic failure diagnosis.

\textbf{Video Refinement.} VEnhancer~\cite{he2024venhancer} refines videos via spatial and temporal upsampling, while Upscale-A-Video~\cite{zhou2024upscale} focuses on video super-resolution. SeedVR2~\cite{wang2026seedvr2} performs one-step video restoration. Text--video misalignment is addressed through localized regeneration or MLLM-guided diffusion sampling~\cite{lee2026self,chen2026mllm}.
Physical inconsistency is addressed via prompt refinement or causally constrained local repair~\cite{xue2025phyt2v,guan2026agentic}. These methods address visual degradation, semantic misalignment, or physical inconsistency, but do not provide a systematic solution to UF, BG, and SC. CamDoctor addresses this gap with diagnosis-guided corrections that refine camera response, repair temporally inconsistent background regions, and restore subjects using reliable anchors.

\section{CamFailBench}
\label{sec:camfailbench}

\begin{figure}[t]
    \centering
    \includegraphics[width=\columnwidth]{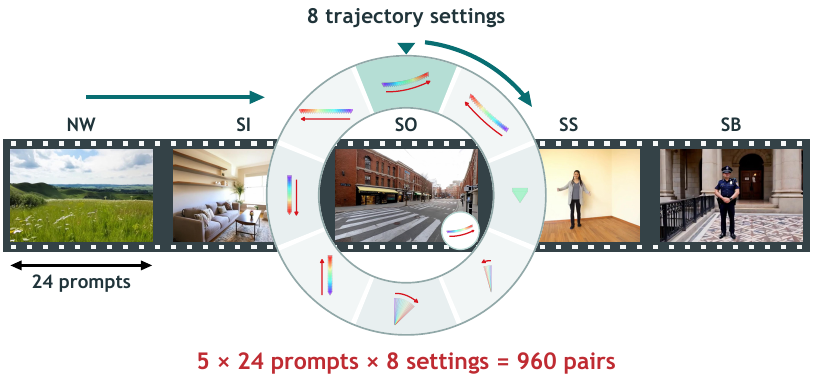}
    \caption{\textbf{CamFailBench design.} Crossing 120 prompts from 5 scene categories with 8 trajectory settings yields 960 prompt--trajectory pairs.}
    \label{fig:camfailbench}
\end{figure}

CamFailBench (Fig.~\ref{fig:camfailbench}) standardizes cross-generator evaluation with 120 prompts balanced across 5 scene categories (24 prompts each) and fully crossed with 8 trajectory settings, yielding 960 prompt--trajectory pairs. The 5 categories include \textit{weakly structured natural environments (NW)}, \textit{structured indoor environments (SI)}, \textit{structured outdoor environments (SO)}, \textit{single-subject scenes with simple backgrounds (SS)}, and \textit{single-subject scenes with structured backgrounds (SB)}. This stratification supports BG analysis across background types and SC analysis in single-subject scenes. The 8 trajectory settings cover a stationary view, small/large yaw, forward/backward/lateral translation, orbit, and combined forward--orbital motion. Each trajectory specifies per-frame camera poses encoding rotation and translation. As shown in Table~\ref{tab:dataset_comparison}, this design provides broader scene--trajectory coverage than the compared sets for comparing failure rates, failure distributions, and correction outcomes across generators, scene categories, and camera trajectories. Full prompts and trajectory variants are provided in the supplementary material.

\section{CamDoctor}
\label{sec:camdoctor}

We next present CamDoctor (Fig.~\ref{fig:pipeline}), a framework for diagnosing and correcting failures in camera-controlled video generation. Given a generated video, its prompt, and camera trajectory, it extracts shared evidence, diagnoses failures, applies targeted corrections, and re-diagnoses candidates before acceptance.

\subsection{Shared cues analysis}
\label{sec:shared_analysis}

We first analyze subjects and backgrounds to extract appearance, spatial, and motion cues for use in both failure diagnosis and targeted correction.

\textbf{Subject analysis.}
We form masked subject crops by cropping around candidate masks and replacing pixels outside each mask with gray.
We link the mask candidates into a global subject track using two-pass Viterbi inference~\cite{viterbi1967error} over appearance, semantic, and quality evidence, followed by confidence gating. Masks and tracks support SC assessment and restoration, exclude subjects from background motion estimation, and protect them during BG repair. Up to three reliable, temporally diverse anchors form the set $\mathcal{A}$ for long-term SC assessment and correction.

\textbf{Background analysis.}
We fit adjacent-frame similarity transforms $W_t$ to tracked points excluding subjects and dynamic textures, where $W_t$ maps frame $t$ to $t+1$. These transforms support UF diagnosis and correction and camera-motion compensation for SC assessment. For background alignment, we warp frame $t+1$ to frame $t$ using $W_t^{-1}$, enabling BG residual detection and cross-frame correspondence estimation for background repair.

\subsection{Failure diagnosis}
\label{sec:diagnosis}

We use the shared subject and background cues to diagnose UF, BG, and SC. Each failure is assessed only when applicable and supported by valid evidence. Applicability and validity criteria are in the supplementary material.

\textbf{Camera under-following (UF).}
We detect UF by comparing observed background motion with the target motion in magnitude and direction.
We represent the target motion as flow vectors $\mathbf{g}_i$ by projecting image-grid points at fixed virtual depths between successive camera poses, where $i$ indexes flow samples. For the observed motion, we derive flow vectors $\mathbf{o}_i$ from the shared background transforms $W_t$ at the same points. We stack the valid flow samples into vectors $\mathbf{g}$ and $\mathbf{o}$. We then compute the Motion Response Ratio (MRR) and Target-Flow Direction Cosine (TFDC):
\begin{equation}
\mathrm{MRR}
= \frac{\mathbf{o}^{\top}\mathbf{g}}{\|\mathbf{g}\|_2^2},
\qquad
\mathrm{TFDC}
= \frac{\mathbf{o}^{\top}\mathbf{g}}
       {\|\mathbf{o}\|_2\,\|\mathbf{g}\|_2}.
\label{eq:uf_metrics}
\end{equation}
MRR measures the response ratio along the target flow, while TFDC measures directional agreement. For nonstationary target trajectories with valid evidence, we diagnose UF when $\mathrm{MRR}<0.5$ or $\mathrm{TFDC}<0.5$.

\textbf{Background geometry drift (BG).}
We detect BG by checking whether background points return to their original locations under forward--backward flow. Using the background alignment from Sec.~\ref{sec:shared_analysis}, we compute the forward flow $\mathbf{f}_t$ from frame $t$ to the aligned frame $t+1$ and the backward flow $\mathbf{b}_t$ in the reverse direction. The round-trip error at pixel location $\mathbf{x}$ in frame $t$ is
\begin{equation}
e_t(\mathbf{x})
=
\left\|
\mathbf{f}_t(\mathbf{x})
+
\mathbf{b}_t\bigl(\mathbf{x}+\mathbf{f}_t(\mathbf{x})\bigr)
\right\|_2.
\label{eq:bg_cycle}
\end{equation}

To obtain a residual map $r_t$ for BG diagnosis and repair localization, we normalize round-trip errors $e_t(\mathbf{x})$ by local flow magnitude and weight them by photometric disagreement. We then downweight dynamic-texture regions and apply local smoothing over reliable background structures.

Within the valid background scoring region, we define $R_t$ as the mean of residual values at or above the 80th percentile of $r_t$, measuring residual strength. We define $S_t$ as the fraction of pixels in the same region whose residual values meet or exceed a threshold, measuring spatial support. We combine residual strength $R_t$ and spatial support $S_t$ across valid frame pairs to define the Persistent Background Residual (PBR) score:
\begin{equation}
\mathrm{PBR}
=
Q_{0.25}\!\left(
\left\{R_t\sqrt{S_t}\right\}_{t\in\mathcal{V}}
\right).
\end{equation}
Here, $\mathcal{V}$ is the set of valid frame pairs, and $Q_{0.25}$ denotes the lower quartile, emphasizing persistent background inconsistency. BG is diagnosed when $\mathrm{PBR}\geq\tau_{\mathrm{BG}}$, where $\tau_{\mathrm{BG}}$ is the BG decision threshold.

\textbf{Subject collapse (SC).}
We assess subject appearance consistency between adjacent frames and against reference anchors. From valid masked subject crops along the track from Sec.~\ref{sec:shared_analysis}, we extract L2-normalized DINOv2~\cite{oquab2024dinov} features $\mathbf{z}_t$. We then measure short-term appearance consistency $C_{\mathrm{short}}$ between adjacent frames and long-term appearance consistency $C_{\mathrm{long}}$ against the best-matching anchor:
\begin{equation}
\begin{aligned}
C_{\mathrm{short}}
&= Q_{0.10}\bigl(\{\mathbf{z}_t^\top\mathbf{z}_{t+1}\}\bigr),\\
C_{\mathrm{long}}
&= Q_{0.10}\Bigl(
\bigl\{\max_{a\in\mathcal{A},\,a\ne t}
\mathbf{z}_t^\top\mathbf{z}_a\bigr\}\Bigr),
\end{aligned}
\label{eq:sc_appearance}
\end{equation}
where $\mathcal{A}$ is the anchor set and $Q_{0.10}$ is the 10th percentile over valid similarities.

Since appearance metrics alone may miss abrupt position jumps, we also assess position stability. Let $\mathbf{c}_t$ denote the subject-box center in frame $t$ and $W_t$ the background transform from frame $t$ to $t+1$. Then $d_t=\|\mathbf{c}_{t+1}-W_t(\mathbf{c}_t)\|_2$ measures subject-center displacement. To distinguish abrupt position jumps from ordinary local motion, we define the normalized position jump $J_{\mathrm{pos}}$ as the maximum positive deviation from the local median $\widetilde{d}_t$ after normalization by the frame pair's mean box diagonal $\overline{D}_t$:
\begin{equation}
J_{\mathrm{pos}}
=
\max_t
\frac{\max(0,d_t-\widetilde{d}_t)}{\overline{D}_t}.
\label{eq:sc_position}
\end{equation}
For an observable designated subject with valid evidence in both branches, SC is detected when $C_{\mathrm{short}}\leq\tau_{\mathrm{short}}$, $C_{\mathrm{long}}\leq\tau_{\mathrm{long}}$, or $J_{\mathrm{pos}}\geq\tau_{\mathrm{pos}}$, where $\tau_{\mathrm{short}}$, $\tau_{\mathrm{long}}$, and $\tau_{\mathrm{pos}}$ are the corresponding decision thresholds. All decision thresholds are listed in the supplementary material.

\begin{figure}[t]
  \centering
  \includegraphics[width=\columnwidth]{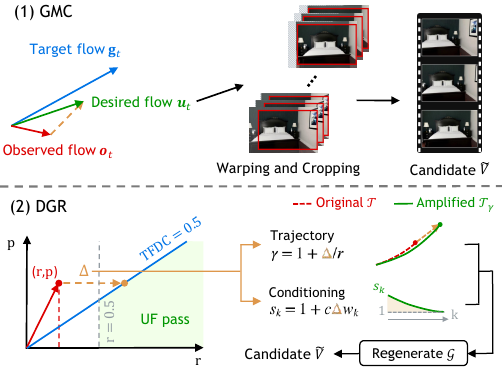}
  \caption{\textbf{Two-stage UF correction.}
GMC compensates motion and applies a shared crop (red boxes). If no GMC candidate is accepted, DGR uses the required response increase $\Delta$ to guide trajectory amplification and stronger camera conditioning.}
  \label{fig:uf_correction}
\end{figure}

\subsection{Targeted correction}
\label{sec:correction}

\textbf{(1) UF correction.}

Given a video $V$, its prompt $q$, and target trajectory $\mathcal{T}$, we first perform output-space correction by warping the generated frames to produce candidate videos. If no candidate is accepted, we switch to generation-space correction by adjusting the trajectory or conditioning strength and regenerating the video (Fig.~\ref{fig:uf_correction}).

\textbf{Geometric motion compensation (GMC).}
GMC allows partial compensation toward the target. This flexibility helps reduce the risk of introducing new failures from enforcing full motion matching.
With a compensation strength $\alpha$, the desired background flow is
\begin{equation}
\mathbf{u}_t=(1-\alpha)\mathbf{o}_t+\alpha\mathbf{g}_t,
\label{eq:uf_gmc_flow}
\end{equation}
where $\mathbf{o}_t$ is the background flow estimated from $V$ and $\mathbf{g}_t$ is the target flow induced by $\mathcal{T}$.
We fit similarity transforms to $\mathbf{u}_t$ and derive cumulative warps relative to the observed motion. Applying these warps and a common valid crop to $V$ yields a candidate $\widetilde V$.
We progressively increase $\alpha$ and retain the first candidate passing re-diagnosis and safeguards.

\textbf{Diagnosis-guided regeneration (DGR).}
If no GMC candidate is accepted, DGR regenerates with the same prompt by amplifying the trajectory, scaling up camera conditioning during denoising, or both.
Using $r=\mathrm{MRR}$ from Eq.~\ref{eq:uf_metrics}, we compute normalized target-orthogonal motion \mbox{$p=\|\mathbf{o}-r\mathbf{g}\|/\|\mathbf{g}\|$}. To guide regeneration, we compute the increase $\Delta$ in $r$ needed to satisfy both UF thresholds:
\begin{equation}
\Delta=\left[\max\!\left(0.5,\frac{p}{\sqrt{3}}\right)-r\right]_+.
\label{eq:uf_required_response}
\end{equation}
For a positive but insufficient response, we initially amplify $\mathcal{T}$ to $\mathcal{T}_\gamma$ with gain $\gamma=1+\Delta/r$, capped for valid projection.
To strengthen camera conditioning alone, we retain the original trajectory and set denoising-step scales $s_k=1+c\Delta w_k$, where $k$ indexes the $K$ denoising steps, $c\in[0,1]$ and $w_k$ decays from 1 to 0 during denoising.
Using the original generator $\mathcal{G}$, we regenerate a candidate video as \mbox{$\widetilde V=\mathcal{G}(q,\mathcal{T}_\gamma;\{s_k\}_{k=1}^{K})$}.

Two refinement rounds seek the lowest tested intervention strengths that yield candidates passing UF re-diagnosis and safeguards. We evaluate candidates against the original trajectory $\mathcal{T}$ and return the accepted one with the highest adjacent-frame DINO consistency.

\begin{figure}[t]
    \centering
    \includegraphics[width=\linewidth]{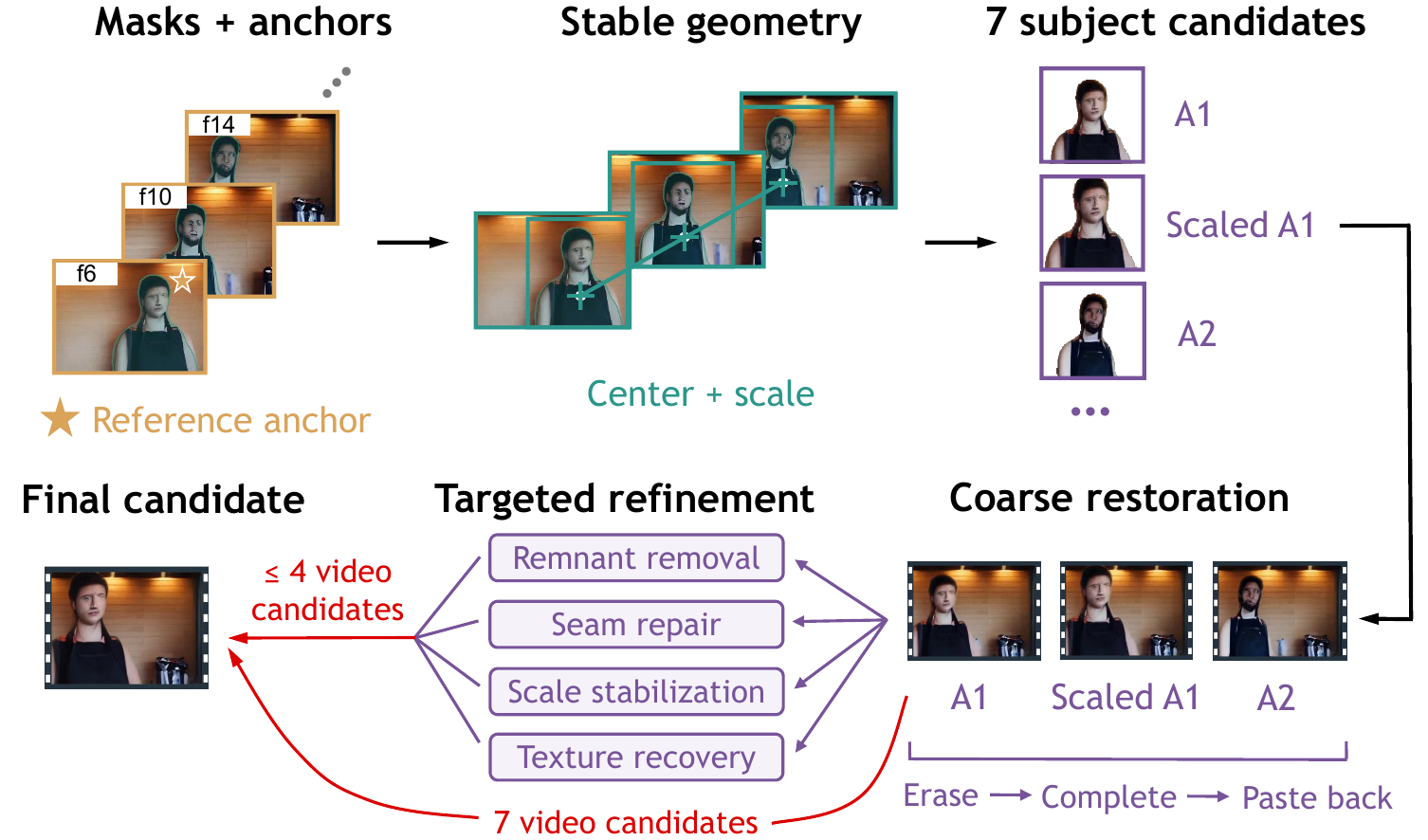}
    \caption{\textbf{Anchor-guided SC correction.}
    Stable geometry sets subject centers and scales for seven candidates. A1/A2 use different anchors; Scaled A1 uses an enlarged A1. Targeted refinement adds up to four candidates. We re-diagnose all candidates and select the lowest-risk one resolving SC and passing safeguards.}
    \label{fig:sc_correction}
\end{figure}

\textbf{(2) BG correction.}
Given a video $V$, we reconstruct background regions with detected errors, then refine the reconstruction to reduce remaining temporal inconsistencies.

\textbf{Background reconstruction.}
We threshold the residual maps $r_t$ and merge nearby regions to form per-frame repair masks excluding protected subjects. We optimize masked pixel colors under three types of constraints while keeping other pixels fixed. Canonical constraints (C) keep unknown colors close to stable references aggregated from intact matches. Normal temporal constraints (N) penalize color differences between unknown pixels and individual intact matches, while abnormal temporal constraints (A) encourage agreement between corresponding unknown colors in adjacent frames. For each color channel, we jointly solve
\begin{equation}
\mathbf{z}^{\star}
=\arg\min_{\mathbf{z}}
\sum_{h\in\{C,N,A\}}
\theta_h
\frac{\|A_h\mathbf{z}-\mathbf{b}_h\|_2^2}
     {\|A_h\|_F^2}.
\label{eq:bg_reconstruction}
\end{equation}
Here, $\mathbf{z}$ stacks unknown pixel colors across frames; $A_h$ is the constraint matrix for type $h$, and $\mathbf{b}_h$ is its target vector. We use $(\theta_C,\theta_N,\theta_A)=(0.5,0.25,0.25)$ and omit empty groups. Filling the repair masks with $\mathbf{z}^{\star}$ yields reconstructed frames $I_t$.

\textbf{Residual refinement.}
We recompute edge misalignment and coherent BG residuals on $I_t$ to locate remaining repair regions. We refine reconstructed frames $I_t$ toward the pixelwise median of aligned nearby frames, $\widehat I_t$:
\begin{equation}
I'_t=(1-\eta_t)I_t+\eta_t\widehat I_t.
\label{eq:bg_refinement}
\end{equation}
The pixelwise weights $\eta_t\in[0,0.5]$ taper to zero at repair boundaries and are zero outside repair regions. After two iterations, the refined frames form a candidate video $\widetilde V$, which must pass BG re-diagnosis and safeguards.

\textbf{(3) SC correction.}
Given a video $V$, we restore the subject from anchors, then refine remaining artifacts (Fig.~\ref{fig:sc_correction}).

\textbf{Coarse restoration.}
We select a reliable anchor for subject appearance and scale. Stable geometry sets per-frame centers along the shared track and constrains subject scales using the anchor. Position jumps are smoothed after camera-motion compensation. Using this geometry, we construct seven candidate subject sequences $S_i$ and their masks $M_i$ through direct anchor projection, bidirectional propagation, or fixed-scale alternatives. With an erasure mask $E_i$ covering the old subject and remnants, $\mathcal P$ removes the masked content and fills the resulting holes using ProPainter~\cite{zhou2023propainter}. We obtain coarse video candidates as
\begin{equation}
\widetilde V_i^{\mathrm c}
= (1-M_i)\odot\mathcal P(V,E_i) + M_i\odot S_i.
\label{eq:sc_coarse}
\end{equation}
Here, $\odot$ denotes pixel-wise multiplication. The mask $M_i$ equals one inside the subject and zero outside, with intermediate values at its boundary for blending.

\textbf{Targeted refinement.}
We diagnose coarse candidates and assess their quality to guide remnant removal, seam repair, scale stabilization, and texture restoration. Each operation $\mathcal R_j$ refines at most one selected coarse candidate via $\widetilde V_j^{\mathrm r}=\mathcal R_j(\widetilde V_i^{\mathrm c})$, adding up to four videos in total. Here, $j$ indexes the refinement operations, and superscripts $c$ and $r$ denote coarse and refined candidates, respectively. Since refinement may introduce new inconsistencies, we jointly evaluate all coarse and refined candidates, selecting the lowest-risk video $\widetilde V$ that resolves SC and passes safeguards.

\textbf{(4) Multi-failure correction.}
A video may contain multiple failure types. We process its original failure set in UF$\rightarrow$BG$\rightarrow$SC order, skipping resolved targets. Each module uses updated masks, tracks, anchors, and repair regions from the latest accepted video.

\textbf{(5) Re-diagnosis and acceptance.}
Each candidate is re-diagnosed using the original rules. Final acceptance requires resolving all original failures and passing all safeguards. These safeguards include checks for the absence of new failures and the preservation of diagnostic validity and subject observability. Eligible candidates with newly introduced or recurring failures may undergo at most one secondary correction round using the same correction methods described above. Detailed rules for secondary correction and safeguards are provided in the supplementary material.

\begin{figure}[t]
    \centering
    \includegraphics[width=\columnwidth]{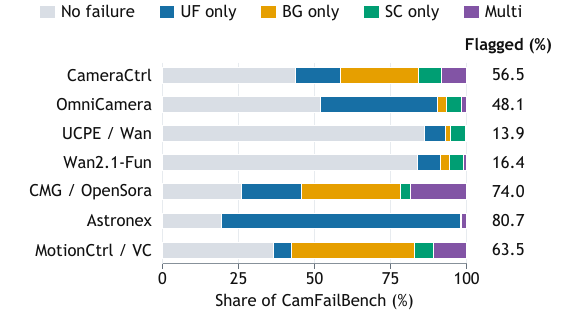}
    \caption{\textbf{Generator-dependent failure profiles on CamFailBench.} Bars show video proportions across failure types. ``Only'' denotes only one detected failure type; ``Multi'' denotes two or more. ``No failure'' includes cases with insufficient diagnostic evidence. ``Flagged'' denotes videos with any detected failure.}
    \label{fig:failure_distribution}
\end{figure}

\begin{figure*}[!t]
    \centering
    \includegraphics[width=\textwidth]{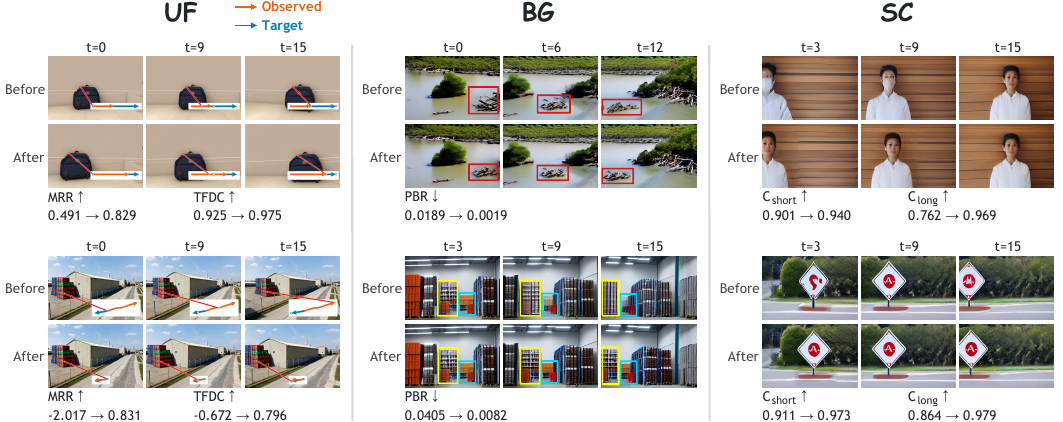}
    \caption{\textbf{Qualitative correction results.}
    Two examples per failure type show three frames before and after correction, illustrating improved camera following, background geometry, and subject consistency. UF overlays compare target and observed motion, while colored boxes highlight the affected BG regions. Metrics below each example report before-to-after changes over the full video.}
    \label{fig:qualitative_correction}
\end{figure*}

\section{Experiments}
\label{sec:experiment}

\subsection{Experimental setup}
\label{sec:experimental_setup}

On CamFailBench (Sec.~\ref{sec:camfailbench}), we evaluate CameraCtrl~\cite{he2025cameractrl}, OmniCamera (61k)~\cite{wang2026omnicamera}, UCPE/Wan~\cite{zhang2026unified}, Wan2.1-Fun-Camera~\cite{aigc_apps_VideoX_Fun_2026}, CMG/OpenSora~1.0~\cite{Cheong_2025_BMVC}, Astronex (bidirectional)~\cite{zhou2026astronex}, and MotionCtrl/VideoCrafter~\cite{wang2024motionctrl} with identical prompt--trajectory conditions and seed~2026. Model-native outputs are uniformly sampled to 16 frames and resized to $384\times256$. Generator-specific adapters convert trajectories to native camera conditions and implement DGR's trajectory and camera-branch strength interventions using each generator's own model. Diagnosis, GMC, BG correction, and SC correction share frozen configurations.

BG and SC thresholds are calibrated on a prompt-disjoint CameraCtrl Dev240 set (30 prompts $\times$ 8 trajectories) and frozen across generators. UF retains the preset thresholds in Sec.~\ref{sec:diagnosis}. Checkpoints, generation settings, and adapter details are in the supplementary material.

\subsection{Failure distribution and diagnosis validation}
\label{sec:diagnosis_validation}

\textbf{Failure distribution.} Figure~\ref{fig:failure_distribution} shows flagged rates ranging from 13.9\% to 80.7\%.
Astronex and OmniCamera mainly struggle with camera following, whereas background geometry drift is more prominent in CameraCtrl, CMG, and MotionCtrl/VideoCrafter. UCPE/Wan and Wan2.1-Fun show fewer detected failures, while CMG exhibits the largest share of co-occurring failures.

\textbf{UF validation.} We render 210 videos in Blender, spanning five scenes, seven camera trajectories, and six motion conditions, including reduced, reversed, and directionally deviated motion. We compare CamDoctor's video-based diagnoses with ground-truth labels derived from exact background motion computed using known scene geometry and camera poses. CamDoctor achieves 97.62\% accuracy, 97.86\% recall, and a 2.86\% false-positive rate, supporting reliable UF diagnosis across the tested conditions.

\textbf{Human validation of BG and SC.}
Three annotators each review all 960 CameraCtrl videos and a shared 240-video subset for each of the other six generators, following predefined criteria without access to automatic diagnosis results. The subset contains six videos per scene category--trajectory pair, covering all 120 prompts in CamFailBench. BG annotations indicate the presence or absence of background geometry drift; SC annotations distinguish no collapse, collapse, and unobservable. Invalid diagnostic outputs are excluded from the corresponding module evaluation, and SC is evaluated only where applicable. Accuracy measures agreement between diagnoses and each annotator's labels, averaged over the three annotators per generator. Across generators, the mean joint, BG, and SC accuracies in Table~\ref{tab:diagnosis_validation} are 89.52\%, 93.77\%, and 85.75\%, respectively, supporting diagnostic reliability.

\begin{table}[t]
\centering
\caption{\textbf{Human validation of BG/SC diagnosis (\%).}
Values are averaged over three annotators. Joint counts a video as correct only if all applicable BG/SC predictions match human labels. High joint accuracy supports diagnostic reliability.}
\label{tab:diagnosis_validation}
\begingroup
\small
\setlength{\tabcolsep}{3pt}
\renewcommand{\arraystretch}{1.05}
\begin{tabular*}{\columnwidth}{@{\extracolsep{\fill}}lccc@{}}
\toprule
\textbf{Generator} & \textbf{Joint}$\uparrow$ & \textbf{BG}$\uparrow$ & \textbf{SC}$\uparrow$ \\
\midrule
CameraCtrl      & \textbf{87.48} & 92.03 & 85.06 \\
OmniCamera      & \textbf{90.05} & 94.47 & 85.11 \\
UCPE / Wan      & \textbf{91.13} & 96.22 & 85.46 \\
Wan2.1-Fun      & \textbf{89.11} & 93.56 & 84.78 \\
CMG / OpenSora  & \textbf{81.75} & 86.58 & 81.00 \\
Astronex        & \textbf{97.99} & 99.57 & 96.01 \\
MotionCtrl / VC & \textbf{89.13} & 93.98 & 82.81 \\
\bottomrule
\end{tabular*}
\endgroup
\end{table}

\begin{table}[t]
\centering
\caption{\textbf{Cross-generator correction results.}
High complete correction rates support cross-generator effectiveness, while human judgments favor corrected videos for every generator.
DINO measures original--final frame similarity on changed videos.
Human B/C/W reports better/comparable/worse ratings (\%) for corrected videos in blinded comparisons, averaged across three raters.}
\label{tab:correction_results}
\begingroup
\setlength{\tabcolsep}{3pt}
\renewcommand{\arraystretch}{1.15}
\small
\newcommand{\humanwtl}[3]{\makebox[2.5em][r]{#1}\hspace{0.35em}\makebox[2.5em][r]{#2}\hspace{0.35em}\makebox[2.5em][r]{#3}}
\begin{tabular*}{\columnwidth}{@{\extracolsep{\fill}}lccc@{}}
\toprule
Generator & Corr. (\%)$\uparrow$ & DINO$\uparrow$ & \shortstack{Human (\%)\\\makebox[2.5em][c]{B}\hspace{0.35em}\makebox[2.5em][c]{C}\hspace{0.35em}\makebox[2.5em][c]{W}} \\
\midrule
CameraCtrl       & \textbf{78.78} & 0.921 & \humanwtl{62.67}{26.00}{11.33} \\
OmniCamera       & \textbf{94.59} & 0.955 & \humanwtl{82.67}{6.33}{11.00} \\
UCPE / Wan       & \textbf{80.45} & 0.942 & \humanwtl{56.33}{25.00}{18.67} \\
Wan2.1-Fun       & \textbf{83.44} & 0.946 & \humanwtl{61.00}{24.67}{14.33} \\
CMG / OpenSora   & \textbf{78.73} & 0.913 & \humanwtl{68.33}{21.00}{10.67} \\
Astronex         & \textbf{85.03} & 0.973 & \humanwtl{78.00}{16.67}{5.33} \\
MotionCtrl / VC  & \textbf{83.11} & 0.939 & \humanwtl{57.33}{30.67}{12.00} \\
\bottomrule
\end{tabular*}
\endgroup
\end{table}

\subsection{Correction effectiveness}
\label{sec:correction_effectiveness}

\textbf{Correction performance.} We report complete correction rates over all initially flagged CamFailBench videos. Success requires resolving all detected failures and passing safeguards. To assess content preservation, we compute DINOv2~\cite{oquab2024dinov} cosine similarity between corresponding original and corrected frames, averaging over 16 frame pairs per video and then over all changed videos per generator.

Table~\ref{tab:correction_results} reports complete correction rates of 78.73--94.59\% across the seven generators, with DINO similarities of 0.913--0.973 on changed videos, indicating content preservation alongside failure resolution. All six diagnostic metrics improve on average. Detailed results and valid sample counts are provided in the supplementary material. Figure~\ref{fig:qualitative_correction} illustrates improvements across all three failure types.

\textbf{Human evaluation.}
We select 100 changed videos per model, with proportional sampling across initial failure combinations. In blinded pairwise comparisons, three raters rate each corrected video as better (B), comparable (C), or worse (W) in overall quality relative to the original. Table~\ref{tab:correction_results} reports the percentage of judgments in each category, averaged across raters. CamDoctor's corrections are thus validated through human evaluation.

\subsection{Ablation studies and analyses}
\label{sec:ablation_robustness}

\textbf{Correction ablation.}
To isolate each component's contribution, we conduct ablations on CameraCtrl outputs diagnosed with only one failure type. These comprise 142 UF-only, 247 BG-only, and 73 SC-only videos. Table~\ref{tab:correction_ablation} compares each ablated configuration with the corresponding full configuration for each correction branch.

All tested variants reduce correction rates, and the ablation results help clarify each component's role within its correction branch. For UF correction, GMC is the primary correction stage, with DGR providing supplementary recovery. For BG correction, reconstruction uses reliable references primarily to restore background structure but may leave inter-frame inconsistencies. Residual refinement improves adjacent-frame consistency by removing local misalignments and coherent residuals, playing the primary role in resolving BG. Coherent residual support and stage order also contribute to correction success. For SC correction, using a single projection candidate while retaining refinement reduces correction success, supporting the multi-candidate design. Removing initial pixel restoration, targeted refinement, or both reduces success. Targeted refinement contributes only 1.37 percentage points, consistent with its primary role in repairing residual visual artifacts such as remnants, seams, and weak texture rather than resolving failures. Ablations of the BG and SC diagnostic components are provided in the supplementary material.

\begin{table}[t]
\centering
\caption{\textbf{Correction ablation.}
We report complete correction rates (\%) on 142 UF-only, 247 BG-only, and 73 SC-only CameraCtrl videos. Initial pixel restoration denotes the erase--inpaint--composite step within coarse restoration. Removing any component reduces correction success, with particularly large drops when GMC or BG residual refinement is removed.}
\label{tab:correction_ablation}
\begingroup
\small
\setlength{\tabcolsep}{2pt}
\renewcommand{\arraystretch}{1.12}
\begin{tabular*}{\columnwidth}{@{\extracolsep{\fill}}llr@{}}
\toprule
Correction type & Configuration & Corr. (\%)$\uparrow$ \\
\midrule
\multirow{3}{*}{\shortstack[l]{UF\\correction}} & w/o GMC & 66.90 \\
 & w/o DGR & 89.44 \\
 & \textbf{Full (Ours)} & \textbf{92.25} \\
\midrule
\multirow{5}{*}{\shortstack[l]{BG\\correction}} & w/o reconstruction & 65.18 \\
 & w/o residual refinement & 8.50 \\
 & w/o coherent residual support & 47.77 \\
 & Reversed stage order & 43.72 \\
 & \textbf{Full (Ours)} & \textbf{75.71} \\
\midrule
\multirow{5}{*}{\shortstack[l]{SC\\correction}} & w/o initial pixel restoration & 79.45 \\
 & w/o targeted refinement & 83.56 \\
 & w/o both & 65.75 \\
 & Single projection candidate & 71.23 \\
 & \textbf{Full (Ours)} & \textbf{84.93} \\
\bottomrule
\end{tabular*}
\endgroup
\end{table}

\textbf{Secondary correction.}
When re-diagnosis reveals new or reintroduced failures, one additional correction round recovers 39 of 62 eligible videos across seven generators. For example, secondary correction resolves SC introduced during BG correction in six MotionCtrl/VideoCrafter videos, with both BG and SC passing re-diagnosis. Therefore, secondary correction provides an opportunity to recover candidates rather than reject them outright.

\textbf{Cross-seed robustness.} We regenerate CameraCtrl videos with seed 3407 using the same prompt--trajectory pairs and settings. CamDoctor corrects 415/530 flagged videos (78.30\%), compared with 427/542 (78.78\%) for seed~2026, with DINO similarities of 0.914 and 0.921 on changed videos, respectively. These results suggest stable correction and content preservation across the two seeds.

\section{Limitations}
\label{sec:limitations}

CamDoctor targets generators with substantial output defects. Stronger generators leave less room for improvement, and correction may play only a minor role. Future work should adapt intervention strength to input quality. This could be achieved by calibrating correction parameter ranges using input quality scores, prioritizing milder adjustments for higher-quality videos.

\section{Conclusion}
\label{sec:conclusion}

We presented CamDoctor, a training-free framework for diagnosing UF, BG, and SC failures in camera-controlled video generation and enforcing targeted corrections. CamFailBench enables structured evaluation across generators, scenes and camera trajectories. Controlled validation and human annotations support diagnostic reliability, while experiments across seven generators demonstrate effective failure correction with content preservation. Human evaluation further supports overall quality gains.

\section*{LLM Usage Statement}
We used OpenAI Codex to assist with methodological discussion, research code implementation and debugging, and the preparation of code for statistical analysis and plotting experimental measurements. We also used it for manuscript drafting, language assistance, and LaTeX typesetting. The authors take full responsibility for the submitted content.

\par
{
    \small
    \bibliographystyle{ieeenat_fullname}
    \bibliography{main}
}

\end{document}


\onecolumn
\begin{center}
\Large\bfseries\thetitle\par
\vspace{0.5em}\normalfont Supplementary Material
\end{center}
\setcounter{tocdepth}{2}
\tableofcontents
\twocolumn

\appendix
\setcounter{figure}{0}
\setcounter{table}{0}
\setcounter{equation}{0}
\renewcommand{\thefigure}{S\arabic{figure}}
\renewcommand{\thetable}{S\arabic{table}}
\renewcommand{\theequation}{S\arabic{equation}}
\renewcommand{\theHfigure}{supp.\arabic{figure}}
\renewcommand{\theHtable}{supp.\arabic{table}}
\renewcommand{\theHequation}{supp.\arabic{equation}}
\section{Dataset and experimental setup}
\label{sec:app_dataset_setup}
\subsection{Scene construction and camera trajectories}
\label{sec:app_scene_trajectories}

We detail the scene categories, prompt split, and numerical camera trajectories that define the shared content--motion inputs of CamFailBench.

\paragraph{Scene categories.}
The five prompt categories are weakly structured natural environments (NW),
structured indoor environments (SI), structured outdoor environments (SO),
single-subject scenes with simple backgrounds (SS), and single-subject
scenes with structured backgrounds (SB). Natural scenes contain irregular elements such as vegetation, terrain, and water. Structured scenes emphasize architectural layouts and geometry. The two subject categories contrast uncluttered surroundings with contextual geometry. Figure~\ref{fig:app_scene_categories} provides examples.

\begin{table}[h]
  \centering
  \caption{Prompt and input counts in each category. Each prompt is paired with eight trajectory settings.}
  \label{tab:app_scene_counts}
  \small
  \setlength{\tabcolsep}{3pt}
  \begin{tabular*}{\columnwidth}{@{\extracolsep{\fill}}>{\raggedright\arraybackslash}p{0.53\columnwidth}rr@{}}
    \toprule
    Category & CamFailBench & Dev240 \\
    \midrule
    Weakly structured natural & 24 / 192 & 6 / 48 \\
    Structured indoor & 24 / 192 & 6 / 48 \\
    Structured outdoor & 24 / 192 & 6 / 48 \\
    Single subject, simple background & 24 / 192 & 6 / 48 \\
    Single subject, structured background & 24 / 192 & 6 / 48 \\
    \midrule
    Total & 120 / 960 & 30 / 240 \\
    \bottomrule
  \end{tabular*}
  \par\smallskip
  {\footnotesize Each cell reports prompts / prompt--trajectory inputs.}
\end{table}

\paragraph{Prompt split and pairing.}
Each category contributes 24 prompts for CamFailBench and 6 for Dev240 (Table~\ref{tab:app_scene_counts}), giving 120 evaluation and 30 development prompts with disjoint IDs and no identical texts. Each prompt is paired with eight trajectory settings, yielding 960 and 240 inputs, respectively. We use CamFailBench for evaluation and Dev240 for development and diagnostic calibration.

\paragraph{Camera representation.}
The trajectory files contain 16 poses, sampled at normalized times $s_i=i/15$ for $i=0,\ldots,15$. The initial camera is at the origin with identity orientation. Camera axes point right ($+x$), down ($+y$), and forward ($+z$). Each pose consists of a world-to-camera rotation matrix $R_i$ and
translation vector $\mathbf{t}_i$.
For a 3D point, its world coordinates $\mathbf{x}_{\mathrm{world}}$
and camera coordinates $\mathbf{x}_{\mathrm{cam}}$ satisfy
\begin{equation}
  \mathbf{x}_{\mathrm{cam}}=R_i\mathbf{x}_{\mathrm{world}}+\mathbf{t}_i,
  \qquad \mathbf{C}_i=-R_i^{\mathsf T}\mathbf{t}_i,
  \label{eq:app_pose_convention}
\end{equation}
where $R_i$ and $\mathbf{t}_i$ are the world-to-camera rotation matrix
and translation vector, respectively, and $\mathbf{C}_i$ is the camera
center in world coordinates.
It maps to the origin of the camera coordinate system, so
$R_i\mathbf{C}_i+\mathbf{t}_i=\mathbf{0}$, which gives the second relation. The shared files use fixed, image-normalized intrinsics with
$f_x\approx0.5077$, $f_y\approx0.9025$, and $(c_x,c_y)=(0.5,0.5)$. Translation magnitudes are expressed in the trajectory coordinate units, without a specified physical scale. These values define the shared input trajectories. Generator-specific adapters handle camera-representation conversion and temporal resampling.

\begin{figure*}[p]
  \centering
  \includegraphics[width=\textwidth]{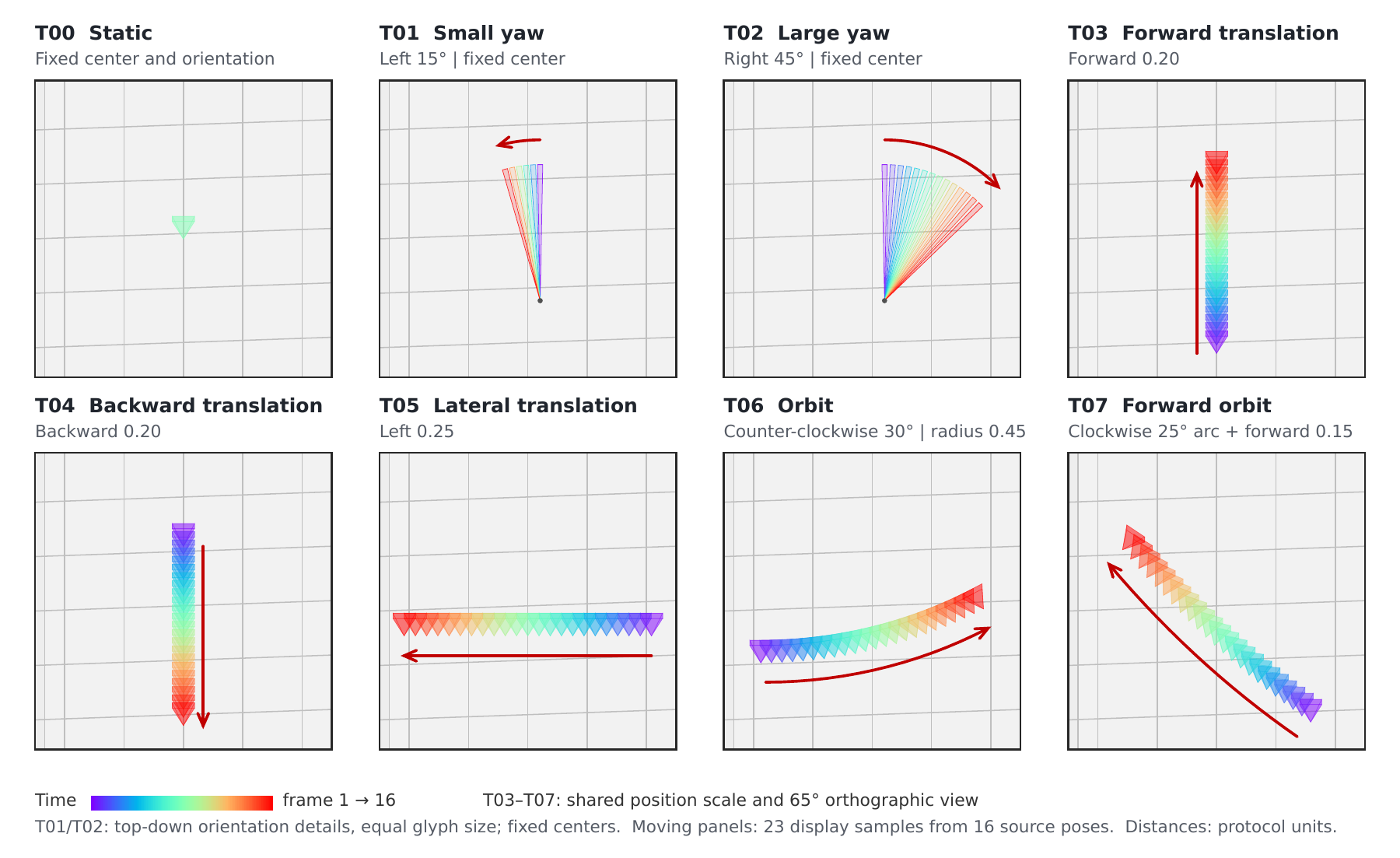}
  \caption{Eight camera trajectory settings in CamFailBench, each shown with one representative direction variant. Colors progress from violet to red over time. Moving-camera panels share a position scale and orthographic view. Their 23 display samples interpolate the 16 source poses and are not additional video frames. The yaw panels show orientation details with coincident camera centers and actual angular ranges. Static is represented by one coincident pose. Red arrows indicate motion or rotation direction. Camera glyphs indicate viewing orientation, with the center at the tip and the image plane at the broad end. Their dimensions are illustrative. Forward orbit combines a $25^\circ$ arc with 0.15 forward translation, yielding a final viewing-direction change of approximately $36.412^\circ$.}
  \label{fig:app_trajectories}
\end{figure*}

\paragraph{Trajectory construction.}
Static poses keep both the center and orientation fixed. Small and large yaw rotate the camera in place by $15^\circ$ and $45^\circ$, respectively. Forward, backward, and lateral translations move the center linearly while retaining the initial orientation. Orbit and forward orbit keep the camera directed toward $\mathbf{q}=(0,0,r)^{\mathsf T}$ with $r=0.45$. Let $s\in[0,1]$ denote normalized time, $r$ the radius of the circular-arc
component, $\alpha$ its total swept angle, and $d$ the total additional
translation along the world $+z$ axis.
Their center paths can be written as
\begin{equation}
  \mathbf{C}(s)=
  \begin{bmatrix}
    -\sigma r\sin(\alpha s)\\
    0\\
    r\bigl(1-\cos(\alpha s)\bigr)+ds
  \end{bmatrix},\quad s\in[0,1],
  \label{eq:app_orbit_path}
\end{equation}
with $(\alpha,d)=(30^\circ,0)$ for orbit and $(25^\circ,0.15)$ for forward orbit. Here $\sigma=+1$ denotes the protocol's clockwise variant, which initially moves toward negative $x$. $\sigma=-1$ denotes its counter-clockwise variant. This coordinate definition fixes the direction convention independently of the viewpoint used to draw the trajectory. In forward orbit, $25^\circ$ describes the circular-arc component before adding forward translation. The resulting final viewing-direction change is approximately $36.412^\circ$, because the camera continues to look at the same target. Figure~\ref{fig:app_trajectories} visualizes one representative direction of each setting at its specified amplitude.

\paragraph{Direction assignment.}
Among the eight settings in Table~\ref{tab:app_trajectory_settings},
static, forward translation, and backward translation each have one
variant, while the other five settings each have two direction variants,
giving 13 variants in total.
Each prompt is paired with one variant of each setting.
Within each category and split, we sort prompt IDs and alternate
the assigned direction for each bidirectional setting.
Each direction receives 60 CamFailBench inputs (12 per category)
and 15 Dev240 inputs (3 per category).

\paragraph{Complete prompt inventory.}
Tables~\ref{tab:app_prompts_nw}--\ref{tab:app_prompts_sb} list all 150 prompts, grouped by category and marked as CamFailBench or Dev. The first two letters of each prompt ID indicate its scene category (e.g., NW in NW001). A prompt ID, trajectory ID, and direction variant identify an input. Generated videos additionally record the generator and seed.

\clearpage
\begin{figure*}[p]
  \centering
  \vspace{-59.258188pt}
  \begingroup
  \setlength{\tabcolsep}{0pt}
  \begin{tabular}{@{}c@{}}
    {\small\bfseries a) Weakly structured natural}\\[5pt]
    \makebox[\textwidth]{%
      \includegraphics[width=0.162\textwidth,trim=0bp 53.62500000bp 0bp 53.62500000bp,clip]{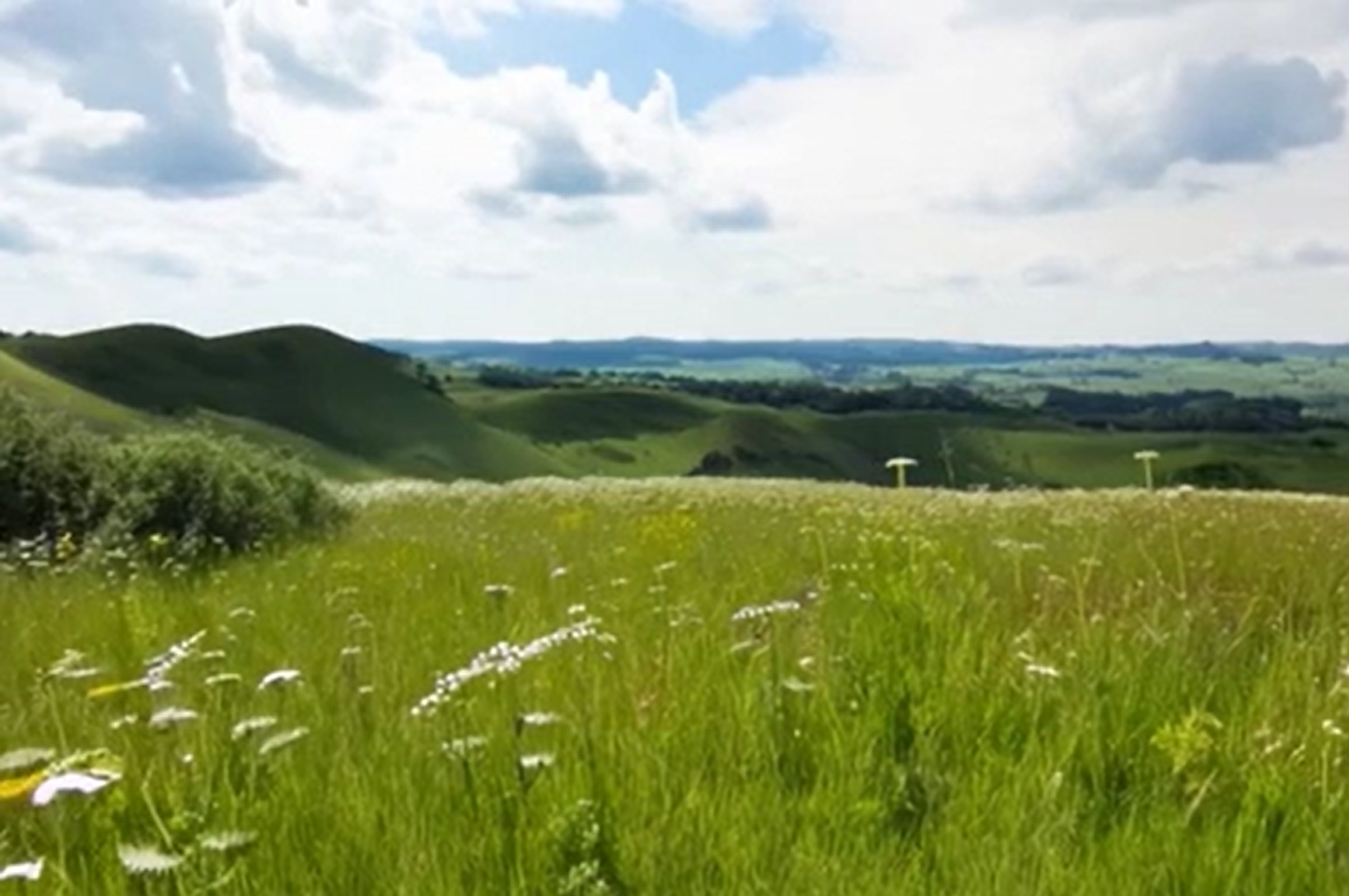}\hfill%
      \includegraphics[width=0.162\textwidth]{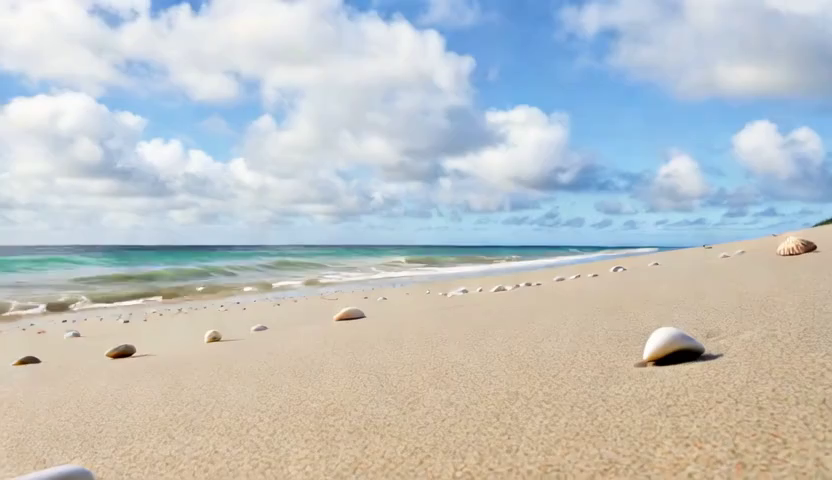}\hfill%
      \includegraphics[width=0.162\textwidth]{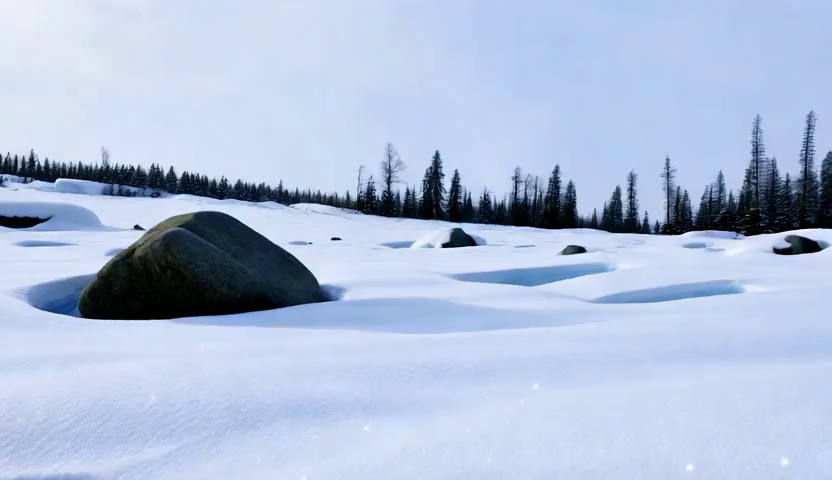}\hfill%
      \includegraphics[width=0.162\textwidth]{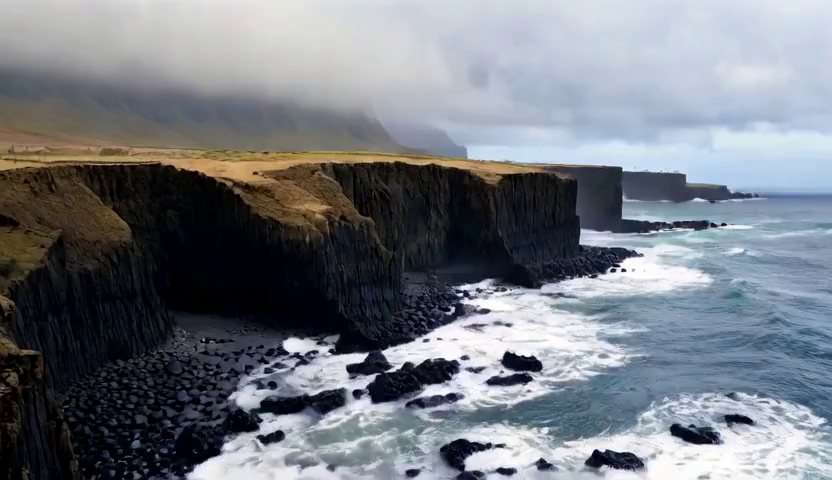}\hfill%
      \includegraphics[width=0.162\textwidth]{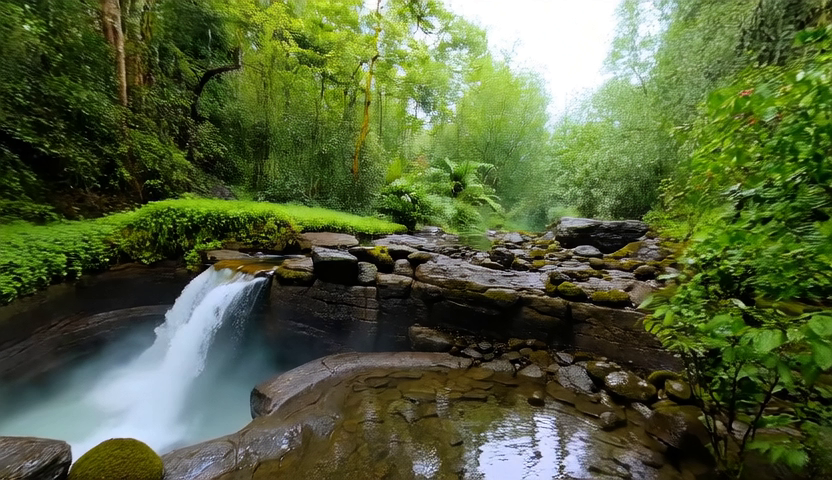}\hfill%
      \includegraphics[width=0.162\textwidth]{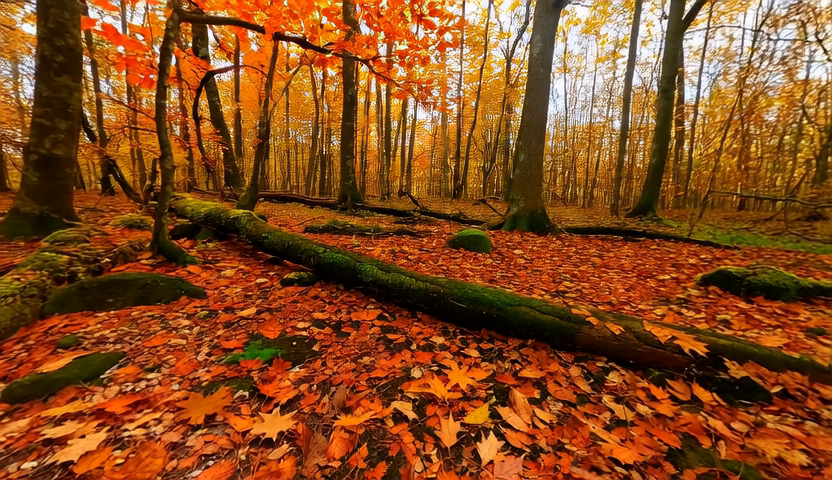}%
    }\\[14pt]
    {\small\bfseries b) Structured indoor}\\[5pt]
    \makebox[\textwidth]{%
      \includegraphics[width=0.162\textwidth,trim=0bp 54.86538462bp 0bp 54.86538462bp,clip]{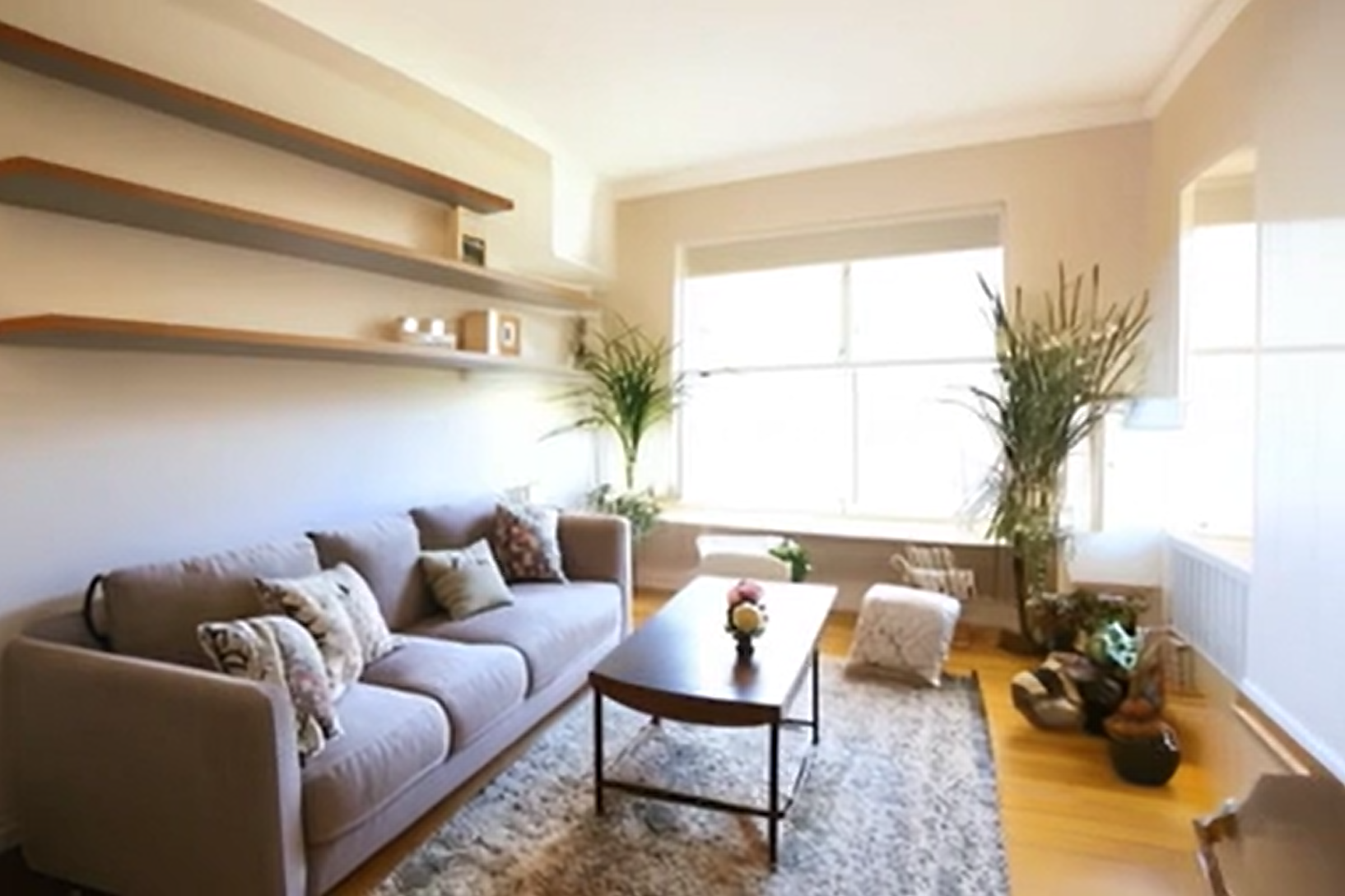}\hfill%
      \includegraphics[width=0.162\textwidth]{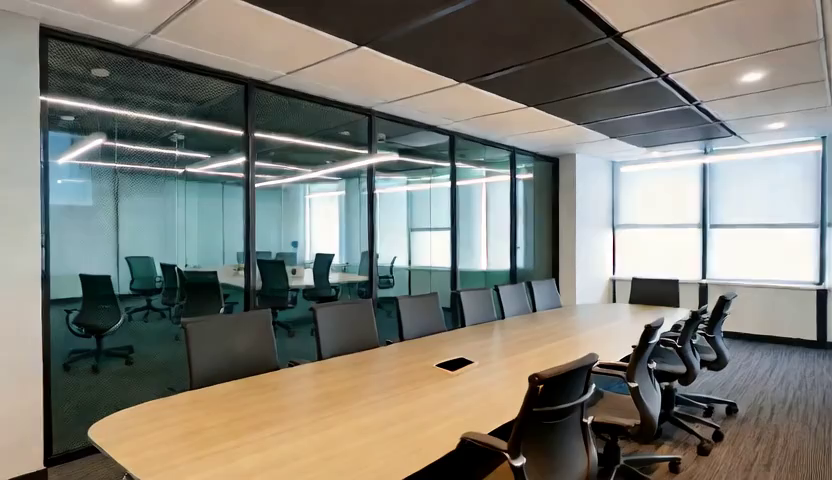}\hfill%
      \includegraphics[width=0.162\textwidth]{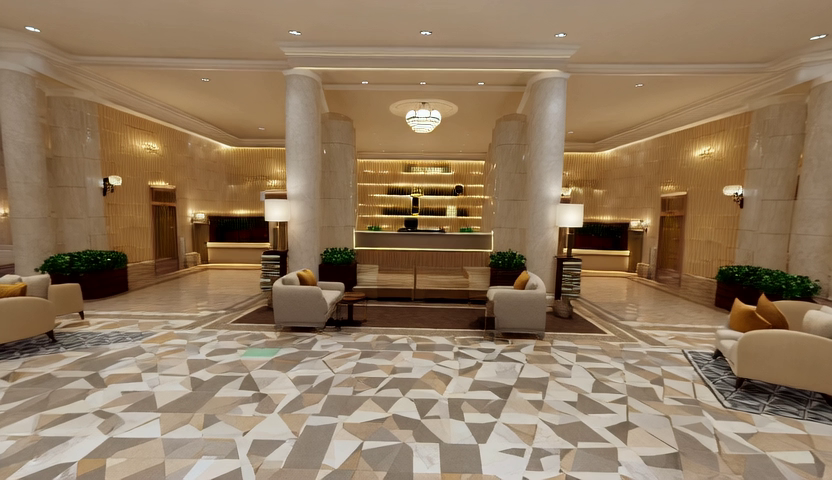}\hfill%
      \includegraphics[width=0.162\textwidth]{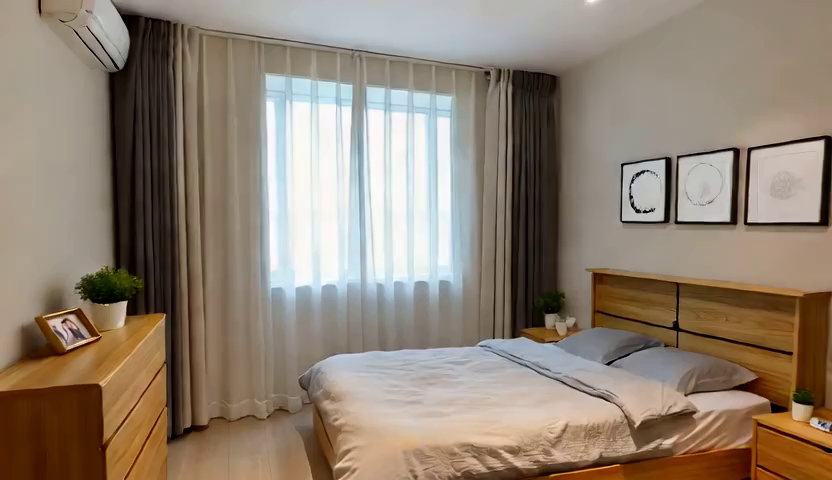}\hfill%
      \includegraphics[width=0.162\textwidth]{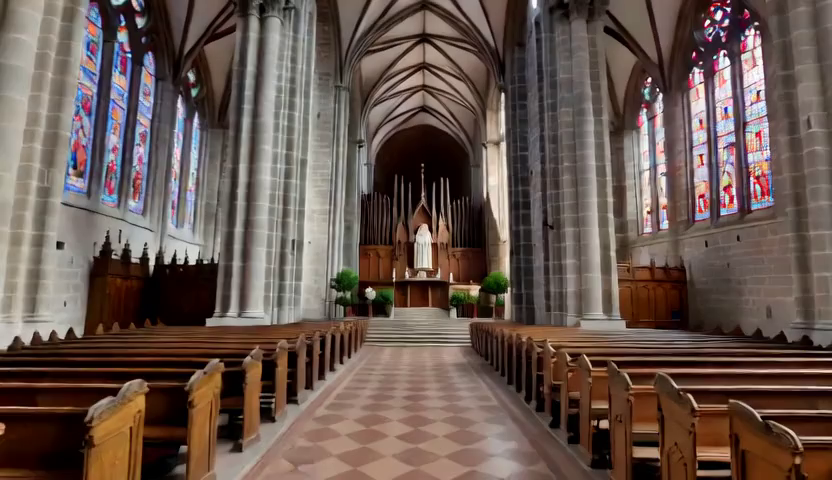}\hfill%
      \includegraphics[width=0.162\textwidth]{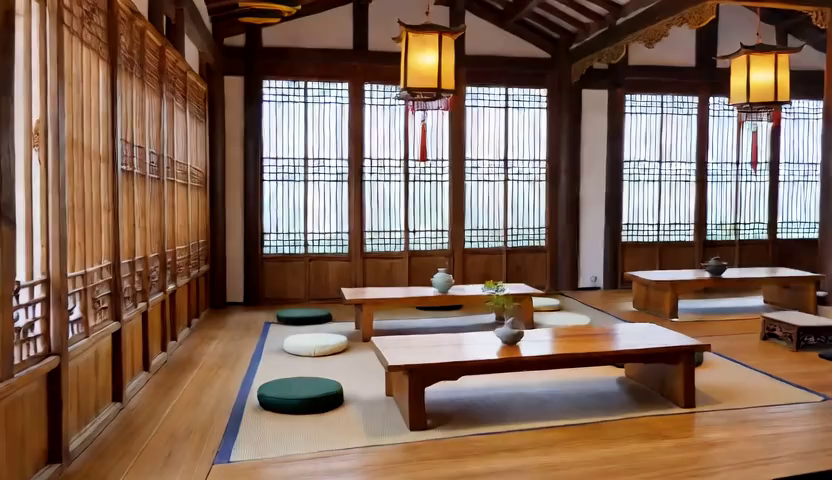}%
    }\\[14pt]
    {\small\bfseries c) Structured outdoor}\\[5pt]
    \makebox[\textwidth]{%
      \includegraphics[width=0.162\textwidth]{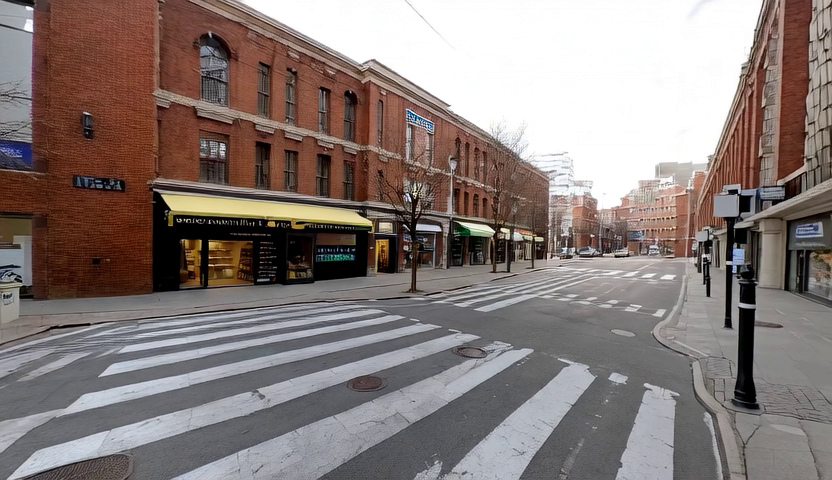}\hfill%
      \includegraphics[width=0.162\textwidth]{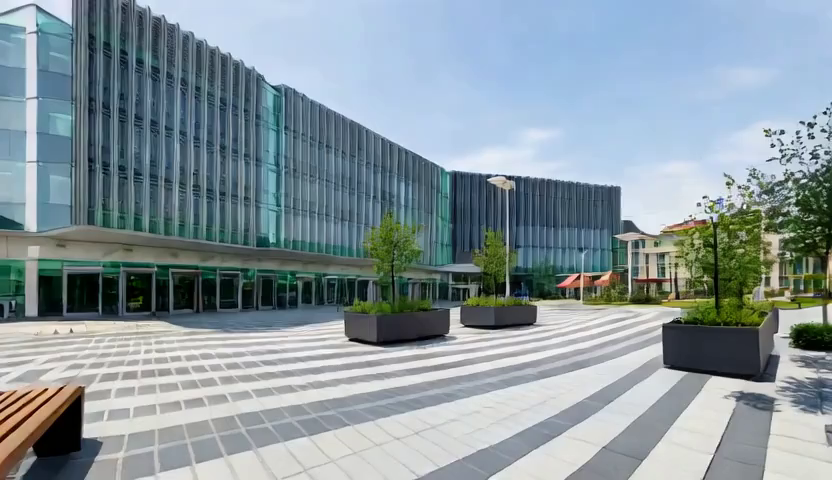}\hfill%
      \includegraphics[width=0.162\textwidth]{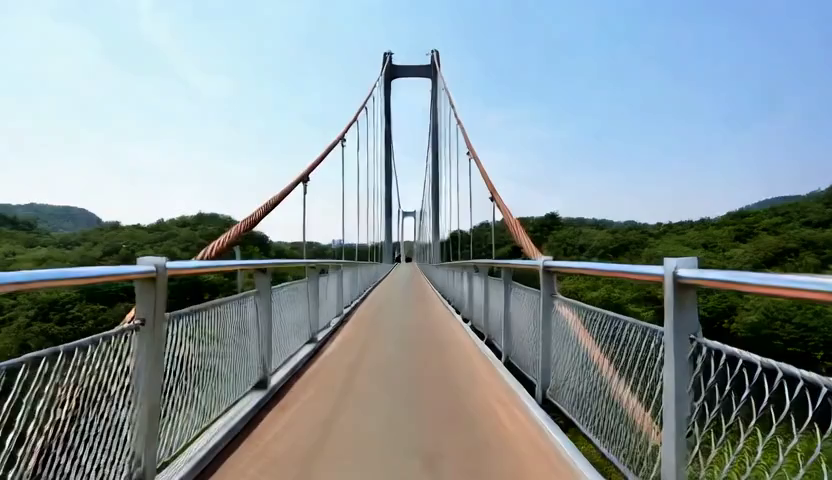}\hfill%
      \includegraphics[width=0.162\textwidth]{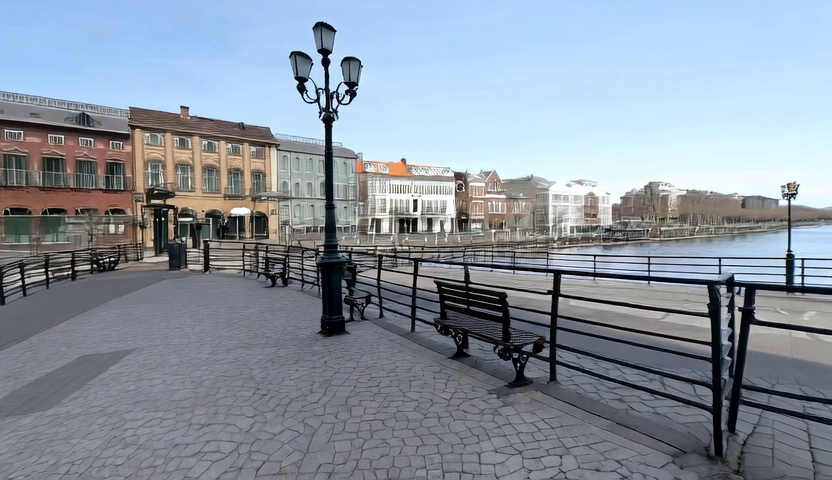}\hfill%
      \includegraphics[width=0.162\textwidth]{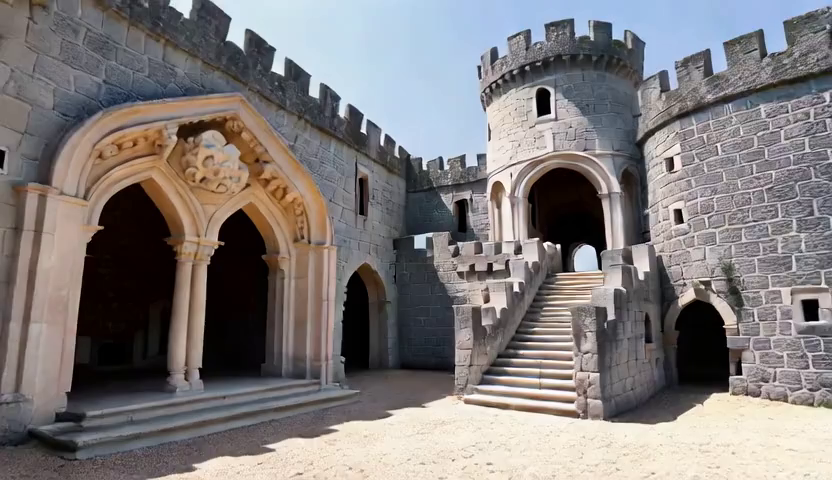}\hfill%
      \includegraphics[width=0.162\textwidth]{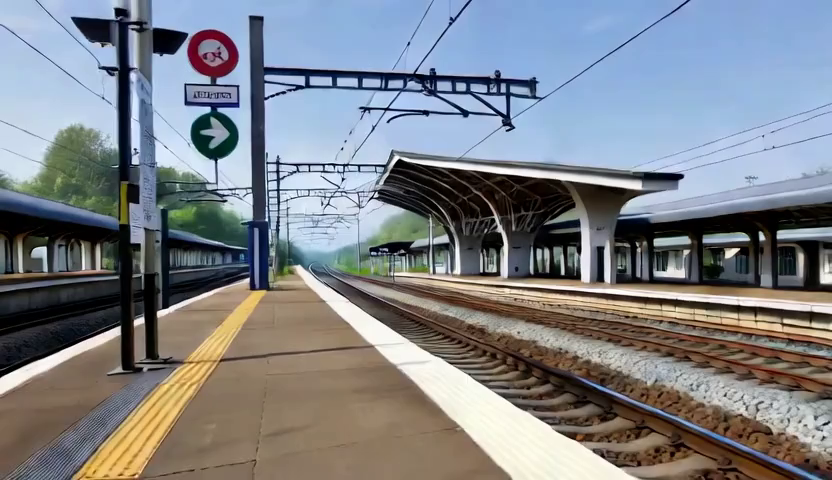}%
    }\\[14pt]
    {\small\bfseries d) Single subject with a simple background}\\[5pt]
    \makebox[\textwidth]{%
      \includegraphics[width=0.162\textwidth,trim=0bp 53.30769231bp 0bp 53.30769231bp,clip]{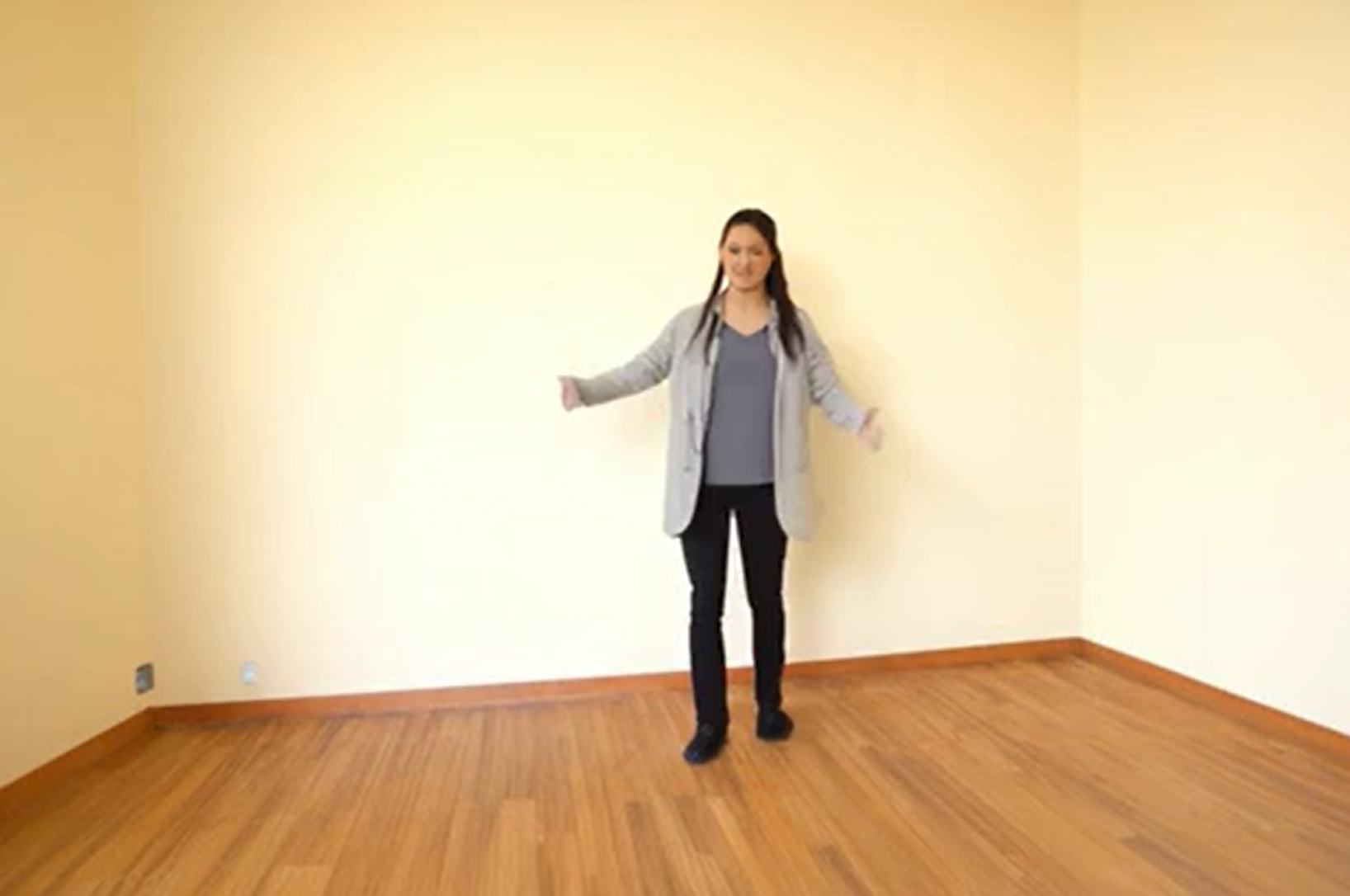}\hfill%
      \includegraphics[width=0.162\textwidth]{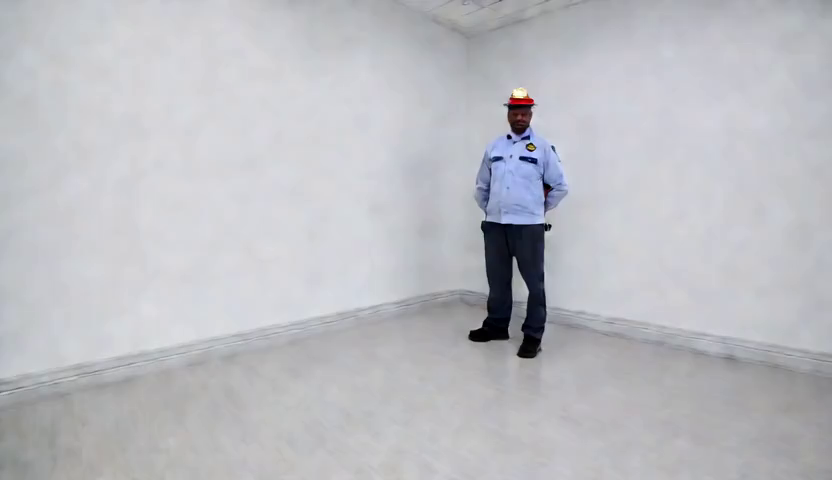}\hfill%
      \includegraphics[width=0.162\textwidth]{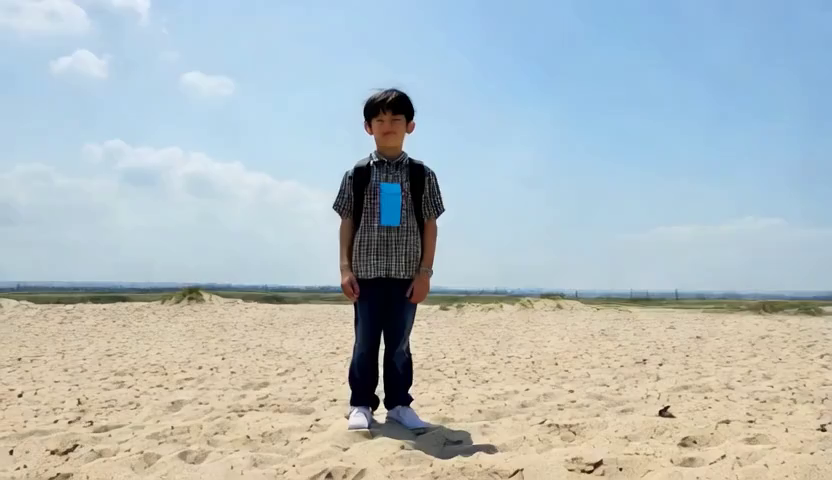}\hfill%
      \includegraphics[width=0.162\textwidth]{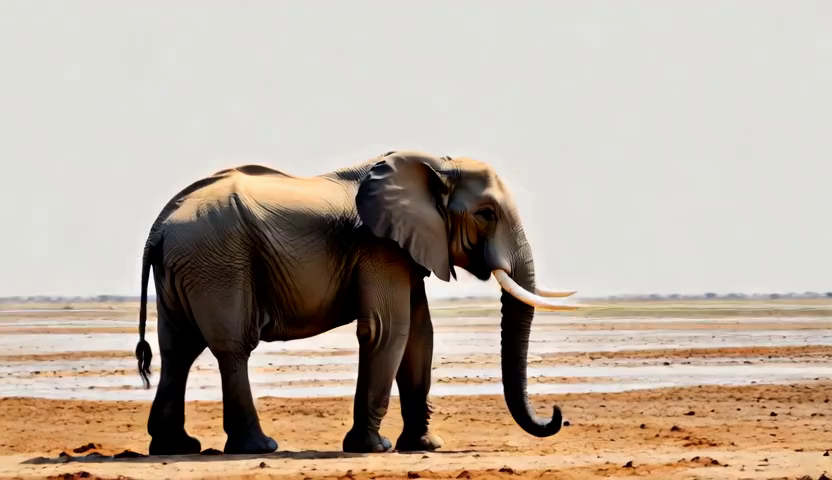}\hfill%
      \includegraphics[width=0.162\textwidth]{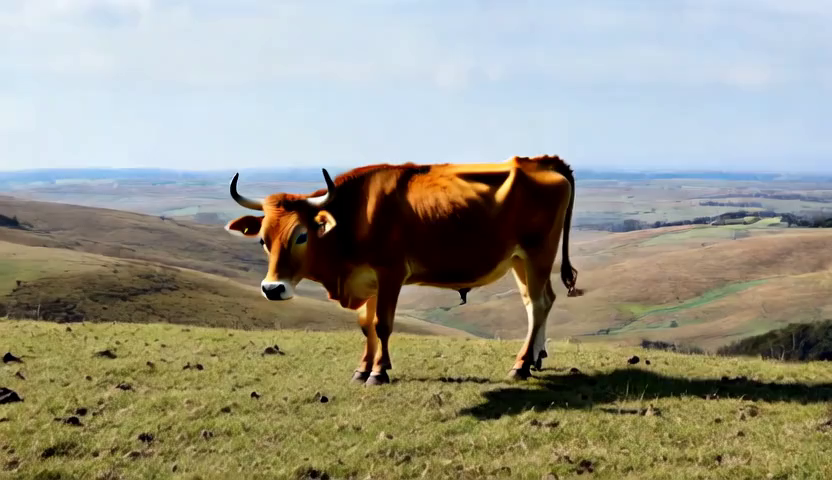}\hfill%
      \includegraphics[width=0.162\textwidth]{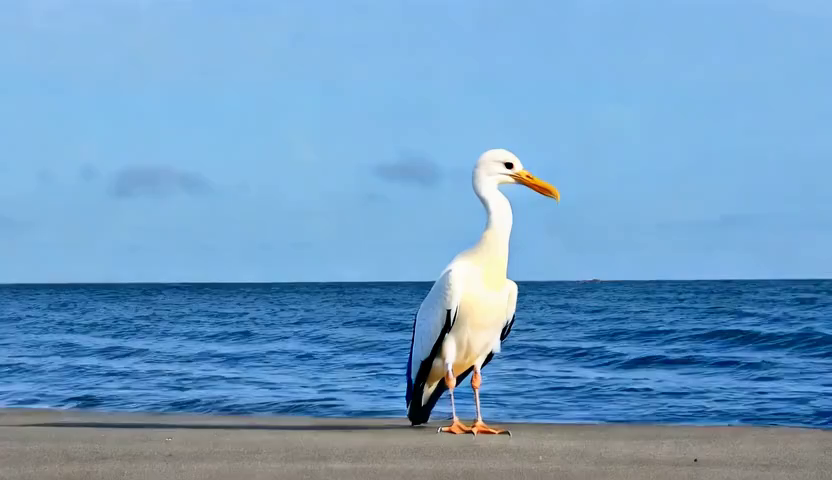}%
    }\\[14pt]
    {\small\bfseries e) Single subject with a structured background}\\[5pt]
    \makebox[\textwidth]{%
      \includegraphics[width=0.162\textwidth]{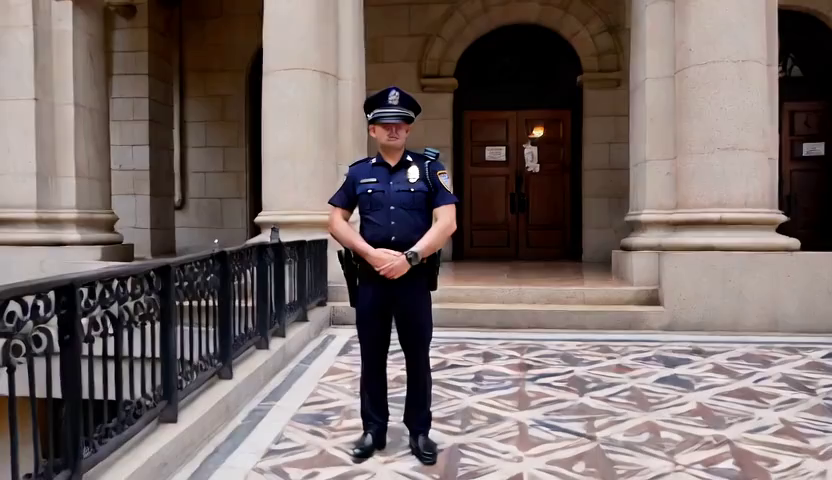}\hfill%
      \includegraphics[width=0.162\textwidth]{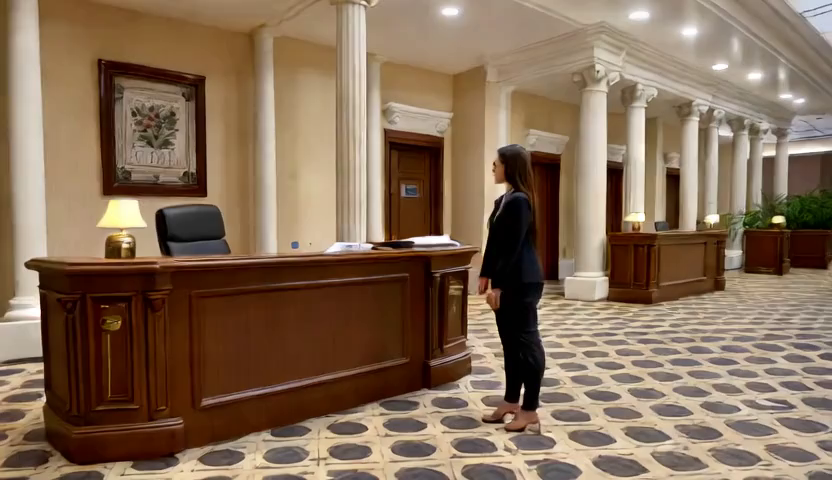}\hfill%
      \includegraphics[width=0.162\textwidth]{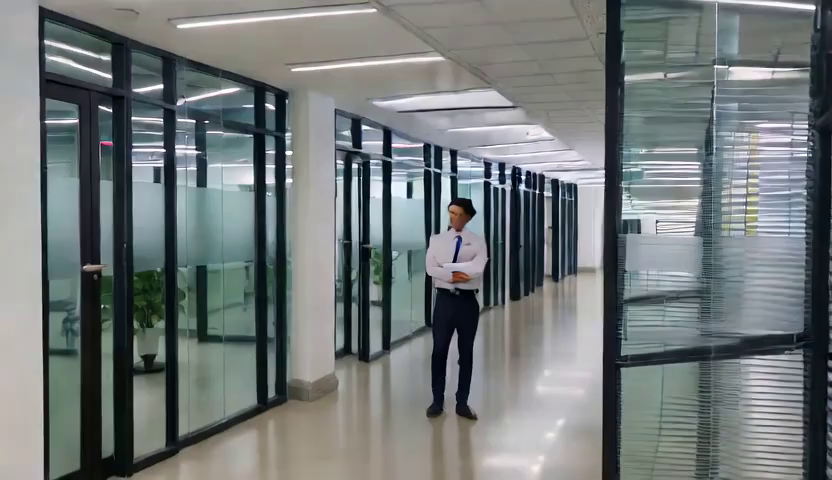}\hfill%
      \includegraphics[width=0.162\textwidth]{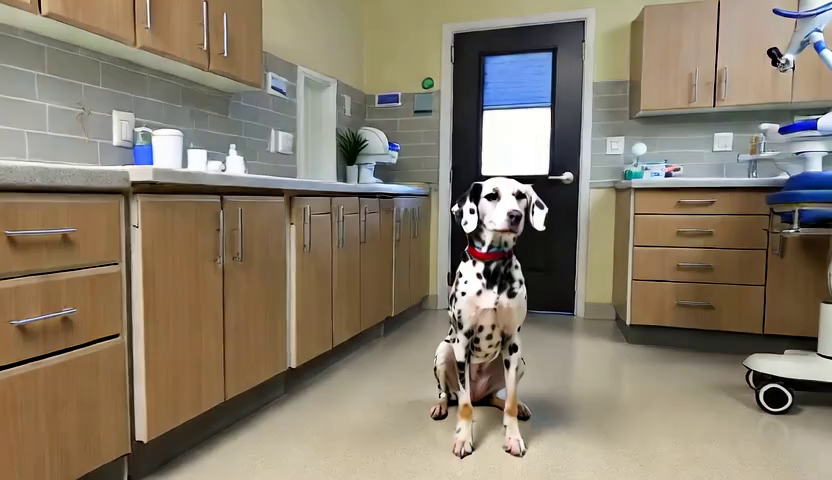}\hfill%
      \includegraphics[width=0.162\textwidth]{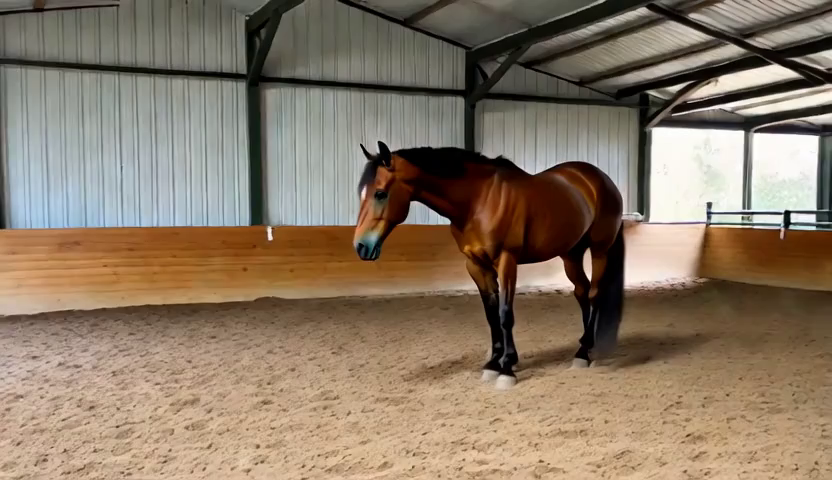}\hfill%
      \includegraphics[width=0.162\textwidth]{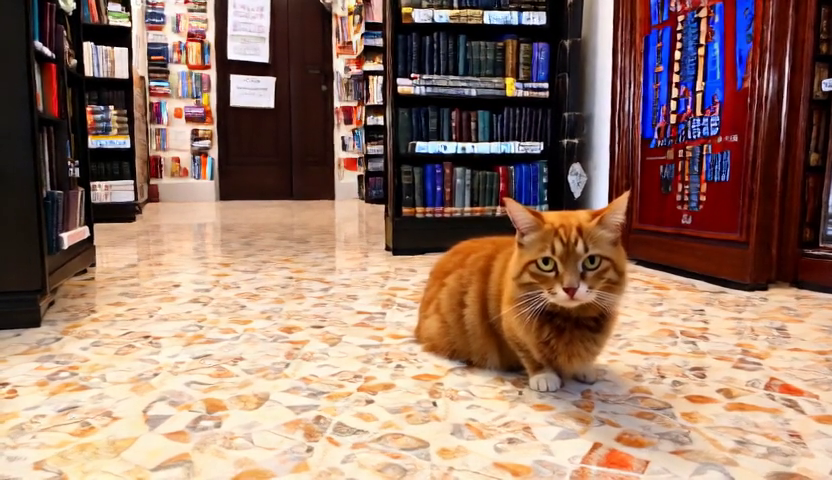}%
    }\\
  \end{tabular}
  \endgroup
  \caption{Illustrations of the five scene categories used to organize CamFailBench. Rows show weakly structured natural scenes, structured indoor scenes, structured outdoor scenes, single subjects with simple backgrounds, and single subjects with structured backgrounds. Each row contains six selected illustrations. The last two rows each include three human and three animal subjects. The montage illustrates scene characteristics. It is not a comparison of generator performance.}
  \label{fig:app_scene_categories}
\end{figure*}

\clearpage
\begin{table*}[t]
  \centering
  \caption{The eight trajectory settings and all 13 direction variants. Parameters refer to the shared input trajectories. For a bidirectional setting, the last column gives the directions assigned to odd/even ranks after sorting prompt IDs within each category and split (one-based ranks).}
  \label{tab:app_trajectory_settings}
  \small
  \setlength{\tabcolsep}{4pt}
  \renewcommand{\arraystretch}{1.2}
  \begin{tabular*}{\textwidth}{@{\extracolsep{\fill}}llll@{}}
    \toprule
    ID & Setting & Motion parameters & Direction: odd / even \\
    \midrule
    T00 & Static & Fixed center and orientation & -- \\
    T01 & Small yaw & In-place rotation, $15^\circ$ & Left / right \\
    T02 & Large yaw & In-place rotation, $45^\circ$ & Right / left \\
    T03 & Forward translation & $\Delta\mathbf{C}=(0,0,0.20)$ & Forward \\
    T04 & Backward translation & $\Delta\mathbf{C}=(0,0,-0.20)$ & Backward \\
    T05 & Lateral translation & $\Delta\mathbf{C}=(\pm0.25,0,0)$ & Left / right \\
    T06 & Orbit & $r=0.45$, $\alpha=30^\circ$, $d=0$ & CCW / CW \\
    T07 & Forward orbit & $r=0.45$, $\alpha=25^\circ$, $d=0.15$ & CW / CCW \\
    \bottomrule
  \end{tabular*}
  \par\smallskip
  \begin{minipage}{\textwidth}
    \footnotesize
    CW and CCW denote clockwise and counter-clockwise under the coordinate convention in Eq.~\ref{eq:app_orbit_path}. Left/right translation corresponds to negative/positive $x$. The yaw magnitudes specify orientation changes. $\alpha$ specifies the orbit component's path angle. Each row contributes 120 CamFailBench inputs and 30 Dev inputs. For bidirectional settings, each direction contributes 60 CamFailBench inputs and 15 Dev inputs. Distances use trajectory coordinate units.
  \end{minipage}
\end{table*}

\clearpage
\begin{table*}[p]
  \centering
  \caption{Complete prompt inventory for weakly structured natural environments (NW). CamFailBench and Dev contain 24 and 6 prompts, respectively. Prompt texts are reproduced from the experiment manifests.}
  \label{tab:app_prompts_nw}
  \small
  \setlength{\tabcolsep}{5pt}
  \renewcommand{\arraystretch}{1.2}
  \begin{tabular}{@{}l l >{\raggedright\arraybackslash}p{0.74\textwidth}@{}}
    \toprule
    ID & Split & Prompt \\
    \midrule
    NW001 & CamFailBench & A quiet forest clearing surrounded by tall trees, ferns, fallen branches, and soft ground cover. \\
    NW002 & CamFailBench & A broad sandy beach with scattered shells, gentle waves, pale clouds, and an open horizon. \\
    NW003 & CamFailBench & A green meadow with wildflowers, uneven grass, distant hills, and a partly cloudy sky. \\
    NW004 & Dev & A rocky mountain valley with layered cliffs, loose stones, sparse shrubs, and distant peaks. \\
    NW005 & CamFailBench & A calm riverbank with reeds, smooth stones, exposed roots, and reflections on the water. \\
    NW006 & CamFailBench & A desert landscape with rolling sand dunes, wind-shaped ridges, and a clear blue sky. \\
    NW007 & CamFailBench & A snow-covered field with gentle drifts, scattered rocks, distant trees, and a pale winter sky. \\
    NW008 & CamFailBench & A rugged coastline with dark cliffs, foamy water, weathered rocks, and low clouds. \\
    NW009 & CamFailBench & A dense bamboo grove with narrow trunks, fallen leaves, patches of moss, and filtered sunlight. \\
    NW010 & CamFailBench & A quiet wetland with tall reeds, shallow water, muddy banks, and distant grassland. \\
    NW011 & CamFailBench & A waterfall basin surrounded by wet rocks, green plants, mist, and a shallow pool. \\
    NW012 & CamFailBench & An autumn forest floor covered with orange leaves, tree trunks, mossy stones, and thin branches. \\
    NW013 & CamFailBench & A pine-covered ridge with exposed rock, dry needles, distant mountains, and clear air. \\
    NW014 & CamFailBench & A volcanic plain with black gravel, hardened lava formations, sparse grass, and smoky clouds. \\
    NW015 & Dev & A tranquil lakeshore with pebbles, low reeds, tree reflections, and distant wooded hills. \\
    NW016 & CamFailBench & A dry canyon floor with layered rock walls, scattered stones, hardy shrubs, and dusty ground. \\
    NW017 & CamFailBench & A tropical jungle path with broad leaves, tangled vines, damp soil, and shafts of sunlight. \\
    NW018 & CamFailBench & A lavender field with long rows of purple flowers, low hills, and a warm evening sky. \\
    NW019 & Dev & A foggy moorland with rough grass, shallow pools, dark soil, and indistinct distant hills. \\
    NW020 & CamFailBench & A glacier valley with blue ice, broken snow, dark rock faces, and cloudy mountain peaks. \\
    NW021 & CamFailBench & A quiet orchard with irregular fruit trees, grass, fallen leaves, and soft afternoon light. \\
    NW022 & Dev & A rocky river gorge with fast water, moss-covered stones, steep banks, and dense vegetation. \\
    NW023 & CamFailBench & A windswept grassland with tall dry grass, scattered bushes, rolling terrain, and dramatic clouds. \\
    NW024 & Dev & A coastal marsh with shallow channels, salt-tolerant plants, muddy flats, and a hazy horizon. \\
    NW025 & CamFailBench & A redwood forest with massive trunks, ferns, fallen logs, and diffuse light beneath the canopy. \\
    NW026 & Dev & A shallow cave chamber with rough stone walls, mineral textures, scattered rocks, and dim natural light. \\
    NW027 & CamFailBench & A field of sunflowers with dense stems, uneven rows, distant trees, and a bright summer sky. \\
    NW028 & CamFailBench & A rocky alpine lake surrounded by scree slopes, low shrubs, snow patches, and clear water. \\
    NW029 & CamFailBench & A mangrove shoreline with exposed roots, shallow water, dense green leaves, and muddy ground. \\
    NW030 & CamFailBench & A quiet hillside after rain with wet grass, scattered stones, low clouds, and small flowing streams. \\
    \bottomrule
  \end{tabular}
\end{table*}
\clearpage

\begin{table*}[p]
  \centering
  \caption{Complete prompt inventory for structured indoor environments (SI). CamFailBench and Dev contain 24 and 6 prompts, respectively. Prompt texts are reproduced from the experiment manifests.}
  \label{tab:app_prompts_si}
  \small
  \setlength{\tabcolsep}{5pt}
  \renewcommand{\arraystretch}{1.2}
  \begin{tabular}{@{}l l >{\raggedright\arraybackslash}p{0.74\textwidth}@{}}
    \toprule
    ID & Split & Prompt \\
    \midrule
    SI001 & CamFailBench & A quiet modern kitchen with white cabinets, a tiled backsplash, a central island, and pendant lights. \\
    SI002 & CamFailBench & A narrow apartment hallway lined with wooden doors, framed prints, and a polished floor. \\
    SI003 & Dev & A spacious museum gallery with framed paintings, stone arches, benches, and patterned flooring. \\
    SI004 & Dev & A long bookstore aisle with tall shelves, category signs, and neatly arranged books. \\
    SI005 & CamFailBench & A modern office conference room with a long table, glass walls, chairs, and ceiling panels. \\
    SI006 & CamFailBench & An elegant hotel lobby with a reception desk, marble columns, sofas, and geometric floor tiles. \\
    SI007 & CamFailBench & An empty subway platform with tiled walls, route signs, benches, and repeating ceiling lights. \\
    SI008 & CamFailBench & A university classroom with rows of desks, a whiteboard, large windows, and storage cabinets. \\
    SI009 & CamFailBench & An industrial workshop with metal workbenches, tool cabinets, exposed pipes, and safety markings. \\
    SI010 & CamFailBench & A clean hospital corridor with identical doors, handrails, wall signs, and ceiling lights. \\
    SI011 & Dev & A supermarket aisle with fully stocked shelves, price labels, overhead signs, and a tiled floor. \\
    SI012 & Dev & A traditional library reading room with wooden tables, green lamps, tall bookshelves, and columns. \\
    SI013 & CamFailBench & A refined restaurant dining room with evenly spaced tables, chairs, partitions, and hanging lights. \\
    SI014 & CamFailBench & A tidy living room with a sofa, wall shelves, large windows, a rug, and a low table. \\
    SI015 & CamFailBench & A calm bedroom with a neatly made bed, wardrobe, nightstands, curtains, and framed wall art. \\
    SI016 & CamFailBench & A bright laundry room with washing machines, storage cabinets, baskets, and patterned floor tiles. \\
    SI017 & CamFailBench & An artist's studio with easels, canvases, paint shelves, stools, and tall windows. \\
    SI018 & CamFailBench & A modern gym with weight racks, mirrors, exercise benches, and clear floor markings. \\
    SI019 & Dev & An empty train carriage with repeating rows of seats, windows, luggage racks, and aisle lights. \\
    SI020 & CamFailBench & An airport waiting lounge with gate signs, rows of seats, glass walls, and patterned carpet. \\
    SI021 & CamFailBench & A factory assembly floor with large machines, steel beams, safety lines, and overhead pipes. \\
    SI022 & CamFailBench & A greenhouse interior with long planter rows, glass panels, irrigation pipes, and narrow walkways. \\
    SI023 & CamFailBench & An underground parking garage with concrete pillars, numbered bays, painted lines, and ceiling pipes. \\
    SI024 & Dev & A theater auditorium with repeating rows of red seats, balconies, aisle lights, and stage curtains. \\
    SI025 & CamFailBench & An electronics store with display tables, wall shelves, product signs, and illuminated panels. \\
    SI026 & CamFailBench & A traditional tea house with wooden screens, low tables, cushions, lanterns, and carved beams. \\
    SI027 & CamFailBench & A science laboratory with long benches, glass cabinets, instruments, sinks, and storage drawers. \\
    SI028 & CamFailBench & An indoor swimming pool with lane lines, tiled walls, ladders, large windows, and ceiling beams. \\
    SI029 & CamFailBench & A warehouse aisle with tall storage racks, stacked pallets, labels, and repeating ceiling beams. \\
    SI030 & CamFailBench & A grand cathedral interior with stone columns, pointed arches, wooden pews, and stained-glass windows. \\
    \bottomrule
  \end{tabular}
\end{table*}
\clearpage

\begin{table*}[p]
  \centering
  \caption{Complete prompt inventory for structured outdoor environments (SO). CamFailBench and Dev contain 24 and 6 prompts, respectively. Prompt texts are reproduced from the experiment manifests.}
  \label{tab:app_prompts_so}
  \small
  \setlength{\tabcolsep}{5pt}
  \renewcommand{\arraystretch}{1.2}
  \begin{tabular}{@{}l l >{\raggedright\arraybackslash}p{0.74\textwidth}@{}}
    \toprule
    ID & Split & Prompt \\
    \midrule
    SO001 & CamFailBench & An empty urban street with storefronts, crosswalks, lane markings, traffic lights, and brick facades. \\
    SO002 & CamFailBench & A modern public plaza with paving grids, benches, planters, and glass office facades. \\
    SO003 & CamFailBench & A university campus walkway bordered by brick buildings, lampposts, steps, and low walls. \\
    SO004 & CamFailBench & A railway station exterior with platforms, signs, tracks, metal canopies, and station buildings. \\
    SO005 & CamFailBench & A suspension bridge pedestrian path with cables, steel railings, support towers, and repeating panels. \\
    SO006 & CamFailBench & A residential courtyard surrounded by apartment facades, balconies, paved paths, and garden walls. \\
    SO007 & Dev & A narrow old-town alley with stone walls, wooden doors, shop signs, balconies, and cobbled paving. \\
    SO008 & CamFailBench & An empty parking lot with painted bays, concrete curbs, lamp posts, signs, and a low perimeter wall. \\
    SO009 & CamFailBench & A construction site with scaffolding, temporary barriers, steel frames, concrete slabs, and warning signs. \\
    SO010 & CamFailBench & A waterfront promenade with metal railings, evenly spaced lamps, benches, paving stones, and nearby buildings. \\
    SO011 & CamFailBench & A stadium concourse with entrance gates, concrete supports, directional signs, and repeating barriers. \\
    SO012 & Dev & A rooftop terrace with railings, ventilation units, tiled flooring, low walls, and a dense skyline. \\
    SO013 & CamFailBench & An empty gas station with fuel pumps, a broad canopy, price signs, lane markings, and a small shop. \\
    SO014 & CamFailBench & A pedestrian overpass with long stairs, metal railings, support beams, and patterned anti-slip flooring. \\
    SO015 & CamFailBench & An industrial yard with stacked containers, exposed pipes, warehouse walls, fences, and concrete lanes. \\
    SO016 & CamFailBench & A stone castle courtyard with arched entrances, towers, stairways, carved walls, and flagstones. \\
    SO017 & Dev & An amusement park entrance with ticket booths, decorative arches, fences, signs, and patterned paving. \\
    SO018 & CamFailBench & An empty outdoor market street with striped awnings, closed stalls, hanging signs, and stone pavement. \\
    SO019 & CamFailBench & A canal-side street with brick buildings, iron railings, arched bridges, windows, and cobbled pavement. \\
    SO020 & CamFailBench & A quiet suburban sidewalk with fences, driveways, lamp posts, mailboxes, and repeating house fronts. \\
    SO021 & CamFailBench & A temple courtyard with broad steps, red columns, carved railings, stone lanterns, and tiled roofs. \\
    SO022 & Dev & An empty marina dock with wooden piers, ropes, metal posts, railings, and waterfront buildings. \\
    SO023 & CamFailBench & A bus terminal with shelters, route signs, lane markings, barriers, and repeating platform columns. \\
    SO024 & Dev & A public park pavilion surrounded by paved paths, low fences, lamp posts, and geometric garden beds. \\
    SO025 & CamFailBench & A concrete dam walkway with heavy railings, control buildings, warning signs, and repeating structural joints. \\
    SO026 & CamFailBench & A vineyard visitor terrace with wooden pergolas, stone walls, tiled paths, tables, and distant farm buildings. \\
    SO027 & CamFailBench & An airport apron seen through terminal windows, with painted ground markings, service gates, and boarding structures. \\
    SO028 & CamFailBench & A metro entrance plaza with glass canopies, escalators, stone paving, signs, and metal railings. \\
    SO029 & CamFailBench & A mountain road tunnel entrance with retaining walls, lane markings, warning signs, and concrete barriers. \\
    SO030 & Dev & A city intersection at night with illuminated facades, traffic lights, crosswalks, road markings, and reflective signs. \\
    \bottomrule
  \end{tabular}
\end{table*}
\clearpage

\begin{table*}[p]
  \centering
  \caption{Complete prompt inventory for single-subject scenes with simple backgrounds (SS). CamFailBench and Dev contain 24 and 6 prompts, respectively. Prompt texts are reproduced from the experiment manifests.}
  \label{tab:app_prompts_ss}
  \small
  \setlength{\tabcolsep}{5pt}
  \renewcommand{\arraystretch}{1.2}
  \begin{tabular}{@{}l l >{\raggedright\arraybackslash}p{0.74\textwidth}@{}}
    \toprule
    ID & Split & Prompt \\
    \midrule
    SS001 & CamFailBench & A firefighter standing calmly on a plain light-gray studio floor against a smooth neutral wall. \\
    SS002 & Dev & A woman in a blue coat standing fully visible on an empty concrete terrace beneath an open sky. \\
    SS003 & CamFailBench & A college student standing still on open sandy ground beneath a clear sky and distant horizon. \\
    SS004 & CamFailBench & An athlete standing upright on a clean indoor track lane against a simple blurred background. \\
    SS005 & Dev & A dancer in a red outfit holding a relaxed pose on an empty white studio floor. \\
    SS006 & CamFailBench & A teacher standing calmly on an empty wooden floor in front of a plain cream wall. \\
    SS007 & CamFailBench & A brown bear standing alone on an open grassy patch with a distant soft tree line. \\
    SS008 & CamFailBench & A zebra standing alone on flat dry ground beneath a clear sky and open horizon. \\
    SS009 & Dev & A white horse standing fully visible in a simple green pasture beneath a clear sky. \\
    SS010 & CamFailBench & A giraffe standing alone on an open savanna with dry grass and a distant horizon. \\
    SS011 & Dev & A red fox standing alert on a smooth patch of snow with a blurred pale background. \\
    SS012 & CamFailBench & A large elephant standing alone on flat sandy ground beneath a pale open sky. \\
    SS013 & CamFailBench & A sheep standing alone on short green grass in a quiet open field. \\
    SS014 & CamFailBench & A brown cow standing alone in a flat meadow with distant hills and open sky. \\
    SS015 & CamFailBench & A large white bird standing alone on a smooth shoreline beneath a simple blue sky. \\
    SS016 & CamFailBench & A city bus parked alone on a wide empty asphalt lot beneath a clear sky. \\
    SS017 & CamFailBench & A passenger train parked alone on a straight open track with a simple distant background. \\
    SS018 & CamFailBench & A passenger airplane parked alone on an empty airport apron beneath a clear sky. \\
    SS019 & CamFailBench & A black motorcycle parked alone on clean concrete against a plain light-gray wall. \\
    SS020 & Dev & A small sailboat resting on calm open water beneath a clear sky. \\
    SS021 & Dev & A polished wooden chair placed alone in the center of a plain light-gray room. \\
    SS022 & CamFailBench & A large backpack placed alone on a clean beige floor against a plain wall. \\
    SS023 & CamFailBench & An open umbrella placed alone on a smooth light-gray floor against a plain backdrop. \\
    SS024 & CamFailBench & A large suitcase placed alone on a clean concrete floor against a plain neutral wall. \\
    SS025 & CamFailBench & A white toilet placed alone against a plain light-gray tiled wall on a clean floor. \\
    SS026 & CamFailBench & A microwave placed alone on a clean kitchen counter against a plain tiled wall. \\
    SS027 & CamFailBench & A large teddy bear sitting alone on a clean rug against a plain wall. \\
    SS028 & CamFailBench & An open laptop placed alone on a clean white table against a plain wall. \\
    SS029 & CamFailBench & A large round wall clock displayed at the center of a plain light-colored wall in a quiet room. \\
    SS030 & CamFailBench & A large soccer ball resting alone on a flat green field with a distant horizon. \\
    \bottomrule
  \end{tabular}
\end{table*}
\clearpage

\begin{table*}[p]
  \centering
  \caption{Complete prompt inventory for single-subject scenes with structured backgrounds (SB). CamFailBench and Dev contain 24 and 6 prompts, respectively. Prompt texts are reproduced from the experiment manifests.}
  \label{tab:app_prompts_sb}
  \small
  \setlength{\tabcolsep}{5pt}
  \renewcommand{\arraystretch}{1.2}
  \begin{tabular}{@{}l l >{\raggedright\arraybackslash}p{0.74\textwidth}@{}}
    \toprule
    ID & Split & Prompt \\
    \midrule
    SB001 & CamFailBench & A single doctor standing in a hospital corridor with repeating doors, ceiling lights, and wall panels. \\
    SB002 & CamFailBench & A single receptionist standing beside a hotel lobby desk with columns, wall panels, and patterned flooring. \\
    SB003 & Dev & A child with a red backpack standing in an empty school corridor with repeating doors and ceiling lights. \\
    SB004 & CamFailBench & A single barista standing beside a cafe counter with tiled walls, shelves, and pendant lights. \\
    SB005 & CamFailBench & A single scientist standing in a laboratory aisle with glass cabinets, benches, instruments, and ceiling panels. \\
    SB006 & CamFailBench & A single police officer standing in a courthouse lobby with stone columns, railings, and patterned flooring. \\
    SB007 & CamFailBench & A single museum visitor standing in a gallery corridor with framed displays, columns, and patterned flooring. \\
    SB008 & CamFailBench & A single store clerk standing in a retail aisle with orderly shelves, wall panels, and tiled flooring. \\
    SB009 & CamFailBench & A single office worker standing in a modern corridor with glass partitions, doors, and ceiling lights. \\
    SB010 & CamFailBench & A single waiter standing in an empty restaurant aisle with aligned tables, windows, and wall panels. \\
    SB011 & CamFailBench & A Dalmatian dog standing in a tiled veterinary clinic with cabinets, doors, and examination furniture. \\
    SB012 & Dev & A black cat sitting on a desk in an office with shelves, windows, chairs, and ceiling panels. \\
    SB013 & CamFailBench & An orange tabby cat sitting on the floor of a bookshop with tall shelves, signs, and patterned tiles. \\
    SB014 & Dev & A small corgi standing on a tiled subway platform beside benches, signs, and repeating wall panels. \\
    SB015 & CamFailBench & A brown horse standing in an indoor riding arena with wooden rails, support beams, and wall panels. \\
    SB016 & CamFailBench & A city bus parked in a transit terminal with pillars, ceiling beams, signs, and lane markings. \\
    SB017 & CamFailBench & A delivery truck parked in a loading bay with warehouse doors, concrete pillars, and painted floor lines. \\
    SB018 & CamFailBench & A large boat resting beside a geometric stone quay with railings, steps, and waterfront buildings. \\
    SB019 & Dev & A white delivery van parked beside stacked containers and warehouse walls in an industrial yard. \\
    SB020 & CamFailBench & A red car parked beneath a hotel entrance canopy with columns, tiled pavement, and glass doors. \\
    SB021 & CamFailBench & A large red fire hydrant standing beside a city sidewalk with brick facades, curbs, and street markings. \\
    SB022 & Dev & A ceramic vase displayed on a pedestal in a museum gallery with arches, benches, and framed artwork. \\
    SB023 & CamFailBench & A large stop sign standing at an empty suburban intersection with lane markings, sidewalks, and low buildings. \\
    SB024 & CamFailBench & A wooden bench placed in a tiled station atrium with columns, signs, and large windows. \\
    SB025 & Dev & A desk lamp placed on a laboratory bench surrounded by glass cabinets, instruments, and storage drawers. \\
    SB026 & CamFailBench & A refrigerator placed in a modern kitchen with cabinets, tiled walls, counters, and ceiling lights. \\
    SB027 & CamFailBench & A dining table placed at the center of a bright hall with wall panels, windows, and tiled flooring. \\
    SB028 & CamFailBench & A couch placed in a modern living room with bookshelves, windows, lamps, and patterned flooring. \\
    SB029 & CamFailBench & A neatly made bed placed in a hotel room with bedside tables, wall panels, curtains, and carpet. \\
    SB030 & CamFailBench & A large television displayed on a wall in a media room with shelves, cabinets, and geometric wall panels. \\
    \bottomrule
  \end{tabular}
\end{table*}
\clearpage

\clearpage
\twocolumn[{
\subsection{Generator settings and camera adapters}
\label{sec:app_generator_setup}
\begin{minipage}{\textwidth}
\centering
\captionof{table}{Native generation settings. Output sizes are width $\times$ height, followed by decoded RGB frame counts. CFG denotes classifier-free guidance. Values separated by a slash
give the text and camera guidance scales, in that order.}
\label{tab:app_generator_configs}
\small
\setlength{\tabcolsep}{4pt}
\renewcommand{\arraystretch}{1.15}
\begin{tabular}{@{}>{\raggedright\arraybackslash}p{0.16\textwidth}>{\raggedright\arraybackslash}p{0.29\textwidth}>{\raggedright\arraybackslash}p{0.15\textwidth}>{\raggedright\arraybackslash}p{0.34\textwidth}@{}}
\toprule
Generator & Model / checkpoint & Native output & Sampling settings \\
\midrule
CameraCtrl~\cite{he2025cameractrl} & SD1.5 + WebVid LoRA v3 + AnimateDiff v3 + CameraCtrl & $384\times256$, 16 & 25 steps, text CFG 14 \\
OmniCamera~\cite{wang2026omnicamera} & Wan2.2-TI2V-5B + 61k camera checkpoint & $1248\times704$, 41 & FlowMatch, 50 steps, shift 5, CFG 5 / 3 \\
UCPE / Wan~\cite{zhang2026unified} & Wan2.1-T2V-1.3B + UCPE (run ID \texttt{6wodf04s}) & $832\times480$, 81 & FlowMatch, 50 steps, shift 5, text CFG 5 \\
Wan2.1-Fun~\cite{aigc_apps_VideoX_Fun_2026} & V1.1-1.3B-Control-Camera & $832\times480$, 81 & Flow, 50 steps, shift 3, text CFG 6 \\
CMG / OpenSora~\cite{Cheong_2025_BMVC} & Released \texttt{cameractrlcmg} & $256\times256$, 16 & Camera-conditioned IDDPM, 100 steps, CFG 6 / 4 \\
Astronex~\cite{zhou2026astronex} & Astronex-World, bidirectional & $832\times480$, 65 & UniPC, 50 steps, text CFG 8 \\
MotionCtrl / VC~\cite{wang2024motionctrl} & Released \texttt{motionctrl.pth} & $256\times256$, 16 & DDIM, 50 steps, $\eta=1$, text CFG 7.5 \\
\bottomrule
\end{tabular}
\end{minipage}
\medskip
}]
We supplement the experimental setup in Sec.~5.1 of the main
paper with native generation settings
(Table~\ref{tab:app_generator_configs}), camera adapters
(Table~\ref{tab:app_camera_adapters}), and a common evaluation
format. Native negative prompts are retained. MotionCtrl's
optional positive-prompt suffix is disabled. To match each
generator's native camera-input time steps, we resample camera
centers by linear interpolation and rotations by shortest-path
SLERP. For an output with $F$ decoded frames, evaluation selects
the indices nearest to $j(F-1)/15$, $j=0,\ldots,15$. The selected
frames are resized to $384\times256$ with Lanczos interpolation,
without cropping, and stored as videos at 8 fps.

Table~\ref{tab:app_camera_adapters} also specifies the native
camera-strength interventions used by diagnosis-guided
regeneration (DGR, Sec.~\ref{sec:app_uf_correction}).
CMG retains the original trajectory-normalization denominator.
Wan2.1-Fun disables TeaCache when camera gain changes.

\begin{table*}[t]
\centering
\caption{Native camera adapters and DGR camera-strength intervention C. Trajectory intervention T precedes native encoding. C retains text guidance. DGR retains the generator, prompt, seed, and sampling settings above.}
\label{tab:app_camera_adapters}
\small
\setlength{\tabcolsep}{4pt}
\renewcommand{\arraystretch}{1.15}
\begin{tabular}{@{}>{\raggedright\arraybackslash}p{0.16\textwidth}>{\raggedright\arraybackslash}p{0.48\textwidth}>{\raggedright\arraybackslash}p{0.31\textwidth}@{}}
\toprule
Generator & Native camera adaptation & Camera-strength intervention C \\
\midrule
CameraCtrl & Relative camera-to-world poses and Pl\"ucker rays, native focal-length adjustment. & Scale camera-conditioning features. \\
OmniCamera & 41 camera-to-world poses, serialized through the inverse native UE-format conversion. & Increase the camera term in hierarchical CFG. \\
UCPE / Wan & 81 first-camera-relative camera-to-world poses, native ray/map encoding and parallel adaptation. & Scale camera-attention residuals. \\
Wan2.1-Fun & 81 world-to-camera poses converted to the native control input. & Scale the camera control-adapter output. \\
CMG / OpenSora & Relative poses with native translation normalization and Pl\"ucker rays. & Increase camera guidance. \\
Astronex & World-to-camera matrices and intrinsics at 17 latent time steps through PRoPE. & Scale PRoPE camera residuals. \\
MotionCtrl / VC & 16 relative world-to-camera poses, each flattened to 12 dimensions, no explicit intrinsics. & Scale camera projection. Retain visual features and the native gate. \\
\bottomrule
\end{tabular}
\end{table*}

\subsection{Diagnostic calibration}
\label{sec:app_calibration}

BG/SC thresholds maximize accuracy on valid, definitively labeled CameraCtrl Dev240 samples and are frozen across generators. Appearance thresholds are fitted jointly. UF thresholds are preset.

\par\smallskip\noindent\begin{minipage}{\linewidth}
\centering
\captionof{table}{Frozen thresholds and Dev fitting counts $N$. Both appearance rows use the same 68 videos.}
\label{tab:app_calibration_thresholds}
\small
\setlength{\tabcolsep}{5pt}
\renewcommand{\arraystretch}{1.2}
\begin{tabular*}{\linewidth}{@{\extracolsep{\fill}}llr@{}}
\toprule
Metric & Failure threshold & $N$ \\
\midrule
MRR / TFDC & $<0.5$ (either) & -- \\
$\mathrm{PBR}$ & $\geq0.01020951$ & 225 \\
$C_{\mathrm{short}}$ & $\leq0.59294916$ & 68 \\
$C_{\mathrm{long}}$ & $\leq0.90217289$ & 68 \\
$J_{\mathrm{pos}}$ & $\geq0.127526735$ & 63 \\
\bottomrule
\end{tabular*}
\end{minipage}\par\smallskip

\subsection{Dataset comparison protocol}
\label{sec:app_dataset_comparison}

The main paper's Table~1 counts distinct content--camera inputs, excluding generator and seed repeats. Full crossing pairs every content condition with every prescribed camera setting. Paired sets retain supplied assignments.

\par\smallskip\noindent\begin{minipage}{\linewidth}
\centering
\captionof{table}{Input-count derivations for the benchmark comparison.}
\label{tab:app_dataset_counts}
\small
\setlength{\tabcolsep}{5pt}
\renewcommand{\arraystretch}{1.2}
\begin{tabular*}{\linewidth}{@{\extracolsep{\fill}}ll@{}}
\toprule
Evaluation set & Distinct inputs \\
\midrule
GeCo-Eval~\cite{gu2026geco} & 80 prompts \\
R2M-Bench~\cite{gu2026r2m} & $100\times3=300$ \\
CamWorldQA~\cite{li2026camworldqa} & $20\times6=120$ \\
MotionCtrl~\cite{wang2024motionctrl} & $8{\times}10+20{\times}10+100+27=407$ \\
WRBench~\cite{lu2026current} & 300 / 400 / 500 (see below) \\
CamFailBench & $120\times8=960$ \\
\bottomrule
\end{tabular*}
\end{minipage}\par\smallskip

MotionCtrl's first two terms are fully crossed prompt/image inputs. The last two are paired. CamWorldQA's 720 videos use 120 inputs across six generators. WRBench's June 18, 2026 release has 100 content conditions: API uses static and two yaw directions (300). Local uses two directions at two amplitudes (400), optionally adding static (500).

\section{Shared analysis and failure diagnosis}
\label{sec:app_analysis_diagnosis}
\subsection{Shared subject and background analysis}
\label{sec:app_shared_analysis}

We detail the shared cues analysis in Sec.~4.1 of the main paper:
subject tracks and reference anchors support subject assessment
and restoration, while background transforms support motion
estimation and frame alignment.

\paragraph{Tracks and anchors.}
For detection, sequential-proposal, and propagated-mask pools $\mathcal C_t$, Viterbi inference~\cite{viterbi1967error} selects
\begin{equation}
\begin{aligned}
\widehat{\mathbf{k}}
={}&\underset{k_t\in\mathcal C_t\cup\{\varnothing\}}{\arg\max}
\Biggl[\sum_{t=0}^{F-1}u_t(k_t)\\
&\qquad+\lambda\sum_{t=1}^{F-1}\psi(k_{t-1},k_t)\Biggr].
\end{aligned}
\label{eq:app_track_objective}
\end{equation}
Here $F=16$, $\varnothing$ is the empty state, $u_t$ scores appearance/semantics/quality, and $\psi$ scores appearance/motion consistency. A second pass updates the identity reference. Gated detector/sequential observations are confirmed. Propagated ones are interpolated. Both support diagnosis, but only confirmed frames supply anchors.

Starting from the highest-quality confirmed frame, subsequent anchors maximize
\begin{equation}
t^*=\underset{t\notin\mathcal A}{\arg\max}
\left[q_t-\beta\sum_{a\in\mathcal A}
\exp\!\left(-\frac{|t-a|}{\sigma_{\mathrm{time}}}\right)\right]
\label{eq:app_anchor_selection}
\end{equation}
over confirmed frames. Quality $q_t$ combines appearance, mask completeness, and image quality. $\beta,\sigma_{\mathrm{time}}>0$ control temporal diversity. Appearance diagnosis needs at least two of the up to three anchors.

Shared models are Mask R-CNN (ResNet-50-FPN v2, COCO), DINOv2 (ViT-B/14), CLIP (ViT-B/32), SegFormer-B0 (ADE20K), and bidirectional OpenCV DIS.

\paragraph{Background support.}
RANSAC fits $W_t$ to tracked Shi--Tomasi points outside subject/dynamic-texture masks: at least 12 tracks, eight inliers, and a $0.25$ inlier ratio. Insufficient support relaxes only texture exclusion.

\paragraph{Diagnostic states.}
Table~\ref{tab:app_diagnosis_states} distinguishes detected failures and passes from inapplicable inputs and cases with insufficient evidence.

\begin{table}[!htb]
\centering
\caption{Diagnosis states, checked in this order. Insufficient evidence is never counted as a Pass.}
\label{tab:app_diagnosis_states}
\small
\setlength{\tabcolsep}{4pt}
\renewcommand{\arraystretch}{1.12}
\begin{tabular}{@{}>{\raggedright\arraybackslash}p{0.29\linewidth}>{\raggedright\arraybackslash}p{0.66\linewidth}@{}}
\toprule
State & Condition \\
\midrule
Not applicable & UF: static target. SC: scene-centric input. BG applies to all inputs. \\
\addlinespace[3pt]
Unobservable & SC applies, but fewer than eight subject frames are valid. \\
\addlinespace[3pt]
Invalid metric & Required evidence fails the branch-validity checks below. \\
\addlinespace[3pt]
Failure & Valid evidence meets a failure criterion. \\
\addlinespace[3pt]
Pass & Valid evidence meets none of the failure criteria. \\
\bottomrule
\end{tabular}
\end{table}

\subsection{Camera under-following diagnosis}
\label{sec:app_uf_diagnosis}
To compute MRR and TFDC in Sec.~4.2 of the main paper, we construct target flow from the prescribed camera poses and observed flow from the shared background transforms, then pool valid samples across frame pairs.

\paragraph{Target projection.}
For pixel $\mathbf{x}_i$, virtual depth $d_i$, intrinsics $K_t$, and world-to-camera pose $(R_t,\mathbf t_t)$,
\begin{equation}
\begin{aligned}
\mathbf{X}_{t,i}^{w}
&=R_t^{\mathsf T}(d_iK_t^{-1}\widetilde{\mathbf{x}}_i-\mathbf{t}_t),\\
\mathbf{g}_{t,i}
&=\pi\!\left(K_{t+1}(R_{t+1}\mathbf{X}_{t,i}^{w}+\mathbf{t}_{t+1})\right)-\mathbf{x}_i,\\
\mathbf{o}_{t,i}&=W_t(\mathbf{x}_i)-\mathbf{x}_i,
\end{aligned}
\label{eq:app_uf_target_flow}
\end{equation}
where $\pi([a,b,c]^{\mathsf T})=[a/c,b/c]^{\mathsf T}$. Evaluation uses the shared trajectory and CameraCtrl's aspect-adjusted intrinsics in pixels. Multiple depths share observed flow but yield separate target samples.

\paragraph{Validity and pooling.}
Retained projections are finite, in front of both cameras, in-frame, and outside protected subjects. Each pair requires a valid $W_t$ and at least 20 samples.
For a moving-camera video, at least eight pairs must be valid and valid pairs must account for at least 60\% of all adjacent frame pairs. For our 16-frame videos, this requires at least nine of the 15 pairs.
The target RMS $\|\mathbf g\|_2/\sqrt N$ must be at least $0.05$ pixels, and both flow energies must exceed $10^{-8}$. Here $N$ counts two-dimensional samples. Static targets are not applicable. Failed checks give Invalid metric.

Pool dot products and energies over all samples before applying the main paper's Eq.~(1). Do not average pairwise ratios.

\subsection{Background geometry drift diagnosis}
\label{sec:app_bg_diagnosis}
We detail how the round-trip error in Sec.~4.2 of the main paper is converted into a background residual map. This map supports both video-level BG diagnosis through PBR and localization of regions for correction.

\paragraph{Residual construction.}
Let $I_t,J_{t+1}$ be smoothed grayscale source/aligned frames, $\mathbf y=\mathbf x+\mathbf f_t(\mathbf x)$, and $p_t(\mathbf x)=|I_t(\mathbf x)-J_{t+1}(\mathbf y)|$. With the main paper's round-trip error $e_t$,
\begin{equation}
\begin{aligned}
\mu_t(\mathbf{x})
&=\tfrac12\bigl(\|\mathbf{f}_t(\mathbf{x})\|_2+\|\mathbf{b}_t(\mathbf{y})\|_2\bigr),\\[3pt]
\rho_t(\mathbf{x})
&=\mathcal C\!\left(\frac{e_t(\mathbf{x})}{1+\mu_t(\mathbf{x})}\right)
\sqrt{\phi(p_t(\mathbf{x}))}.
\end{aligned}
\label{eq:app_bg_residual}
\end{equation}
$\mathcal C$ clips to $[0,1]$. $\phi$ is a fixed clipped linear photometric normalization. The denominator has a one-pixel floor.

\paragraph{Structural and texture support.}
Valid background $\mathcal B_t$ excludes warped borders and protected subjects. Support $P_t$ additionally requires paired gradient magnitude, orientation agreement, and corner response. For semantic water/vegetation regions $\mathcal D_t$,
\begin{equation}
\begin{aligned}
z_t(\mathbf{x})&=\mathcal C\!\left(\frac{\rho_t(\mathbf{x})-a}{b-a}\right),\\
w_t(\mathbf{x})&=\begin{cases}
w_{\min}+(1-w_{\min})z_t^2(3-2z_t),&\mathbf{x}\in\mathcal D_t,\\
1,&\text{otherwise},
\end{cases}
\end{aligned}
\label{eq:app_bg_dynamic_weight}
\end{equation}
where $a<b$ delimit the transition and $w_{\min}=0.15$: weak/moderate residuals are attenuated, while strong inconsistencies remain. Local aggregation gives
\begin{equation}
r_t(\mathbf{x})=
\frac{[\mathcal{G}_{\sigma}*(P_t w_t\rho_t)](\mathbf{x})}
{[\mathcal{G}_{\sigma}*P_t](\mathbf{x})},
\label{eq:app_bg_local_aggregation}
\end{equation}
with Gaussian kernel $\mathcal G_\sigma$ and zero where its denominator lacks support. The scoring domain $\Omega_t$ intersects $\mathcal B_t$ with expanded structural support.

\paragraph{Aggregation and validity.}
For $\mathcal U_t=\{\mathbf x\in\Omega_t:r_t(\mathbf x)\geq Q_{0.80}(r_t|_{\Omega_t})\}$,
\begin{equation}
\begin{aligned}
R_t&=\frac{\sum_{\mathbf{x}\in\mathcal{U}_t}r_t(\mathbf{x})}{|\mathcal{U}_t|},\\[5pt]
S_t&=\frac{|\{\mathbf{x}\in\Omega_t:r_t(\mathbf{x})\geq0.05\}|}{|\Omega_t|}.
\end{aligned}
\label{eq:app_bg_pair_score}
\end{equation}
Here $R_t$ measures residual strength and $S_t$ measures spatial support. Their combination $R_t\sqrt{S_t}$ is the frame-pair score, and PBR is its lower quartile over valid pairs. Each aligned pair requires at least 100 pixels in each background, structural, and scoring domain. PBR is invalid if fewer than eight pairs are valid.

\begin{figure*}[p]
\centering
\includegraphics[width=\textwidth]{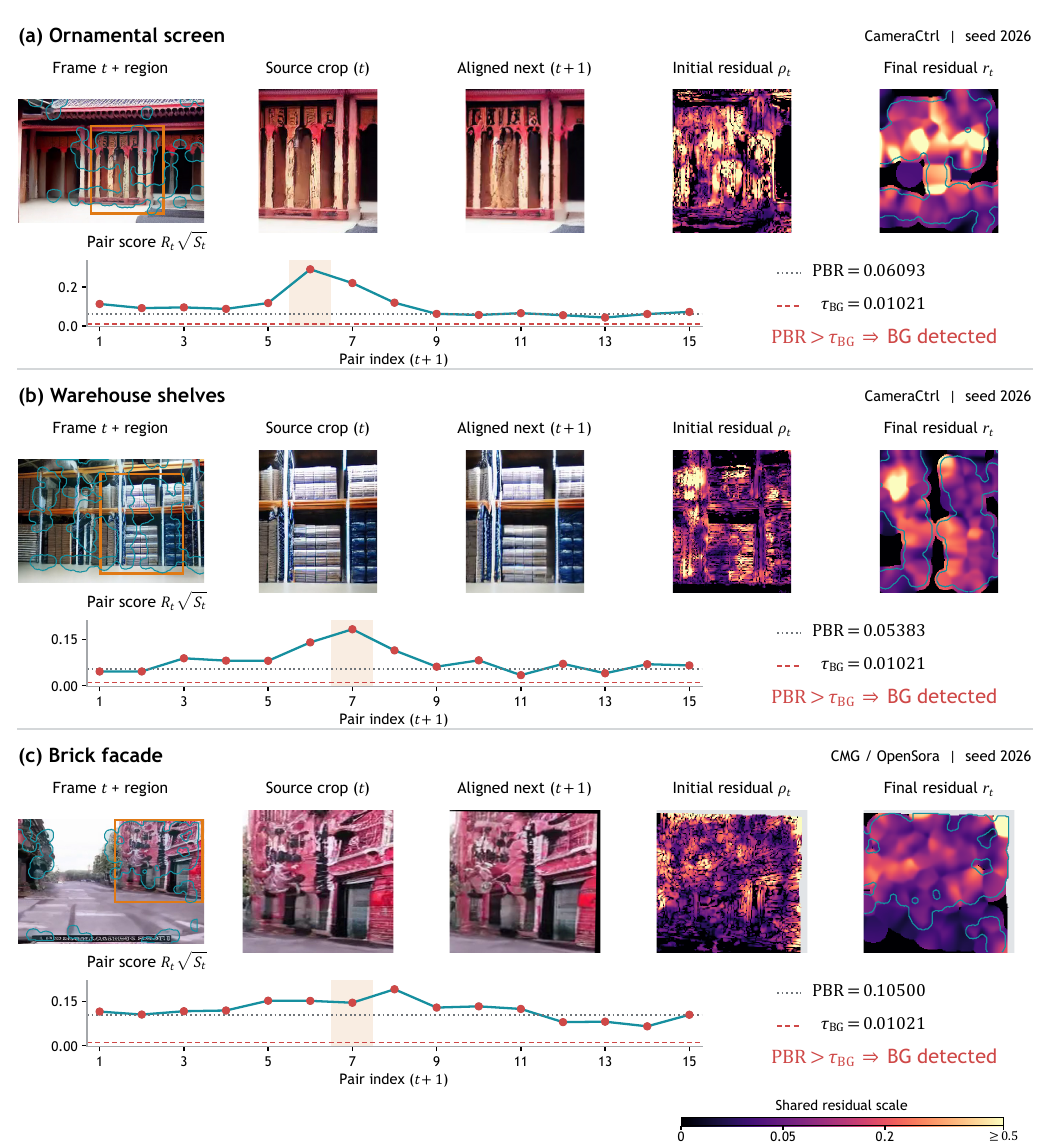}
\caption{Background geometry drift after alignment: (a) an ornamental screen, (b) warehouse shelves, and (c) a brick facade. Each row shows the source frame, a source crop, the aligned next-frame crop, the initial residual $\rho_t$, and the final residual $r_t$. The initial map combines normalized flow-cycle error and photometric disagreement. The final map incorporates dynamic-texture weights and aggregation over structural support. Orange boxes mark the common crop. Cyan overlays and contours mark the localized pair region. Curves show valid frame-pair scores $R_t\sqrt{S_t}$, whose lower quartile gives PBR (gray dotted line). Red points mark pair scores at or above the threshold. All three PBR values exceed $\tau_{\mathrm{BG}}$ (red dashed line), indicating BG. Orange shading marks the displayed pair, selected for visual clarity and not necessarily the highest score. Both BG figures use the same square-root residual color scale, clipped at $0.5$. Gray pixels indicate invalid background support.}
\label{fig:app_bg_structural_drift}
\end{figure*}

\begin{figure*}[p]
\centering
\includegraphics[width=\textwidth]{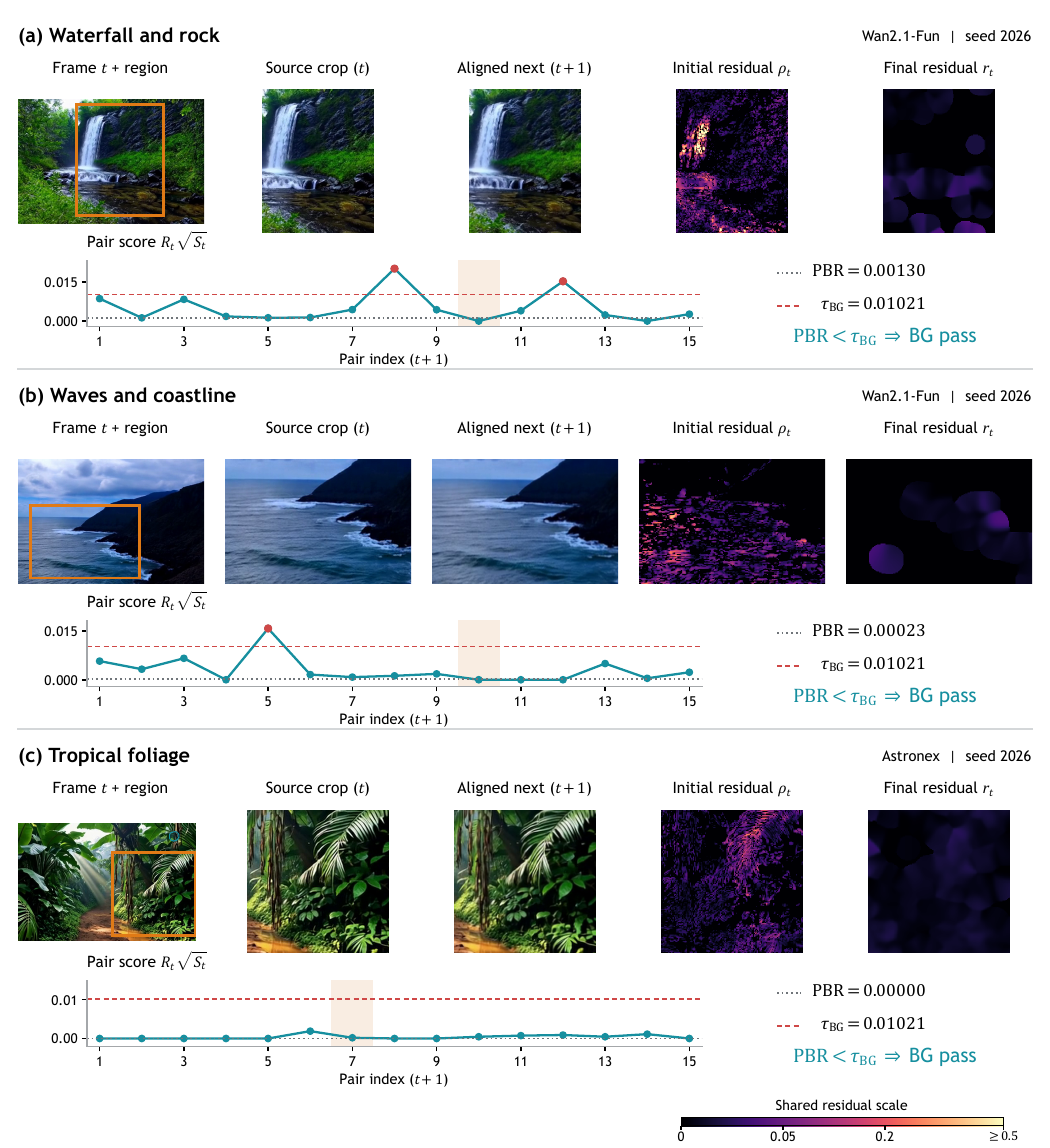}
\caption{Dynamic-texture examples: (a) a waterfall, (b) coastal waves, and (c) tropical foliage. The layout and residual scale match Fig.~\ref{fig:app_bg_structural_drift}. Natural texture changes produce responses in the initial map $\rho_t$, which are attenuated in the final map $r_t$ through dynamic-texture weighting and aggregation over structural support. Orange shading marks the displayed pair, selected for visual clarity. Although individual pair scores (red points) can exceed $\tau_{\mathrm{BG}}$, the complete-video PBR remains below it in all three cases, so BG is not detected.}
\label{fig:app_bg_dynamic_texture}
\end{figure*}

\paragraph{Repair localization.}
Repair seeds $r_t\geq0.05$ undergo expansion, closing, and component filtering. Neighboring-pair regions are merged per frame, excluding subjects. This localization cutoff differs from the video-level threshold in Table~\ref{tab:app_calibration_thresholds}. Figures~\ref{fig:app_bg_structural_drift}--\ref{fig:app_bg_dynamic_texture} show diagnosis stages.

\subsection{Subject collapse diagnosis}
\label{sec:app_sc_diagnosis}
We detail the appearance and position assessments and their validity criteria for SC diagnosis in Sec.~4.2 of the main paper.

\begin{figure*}[p]
\centering
\includegraphics[width=\textwidth]{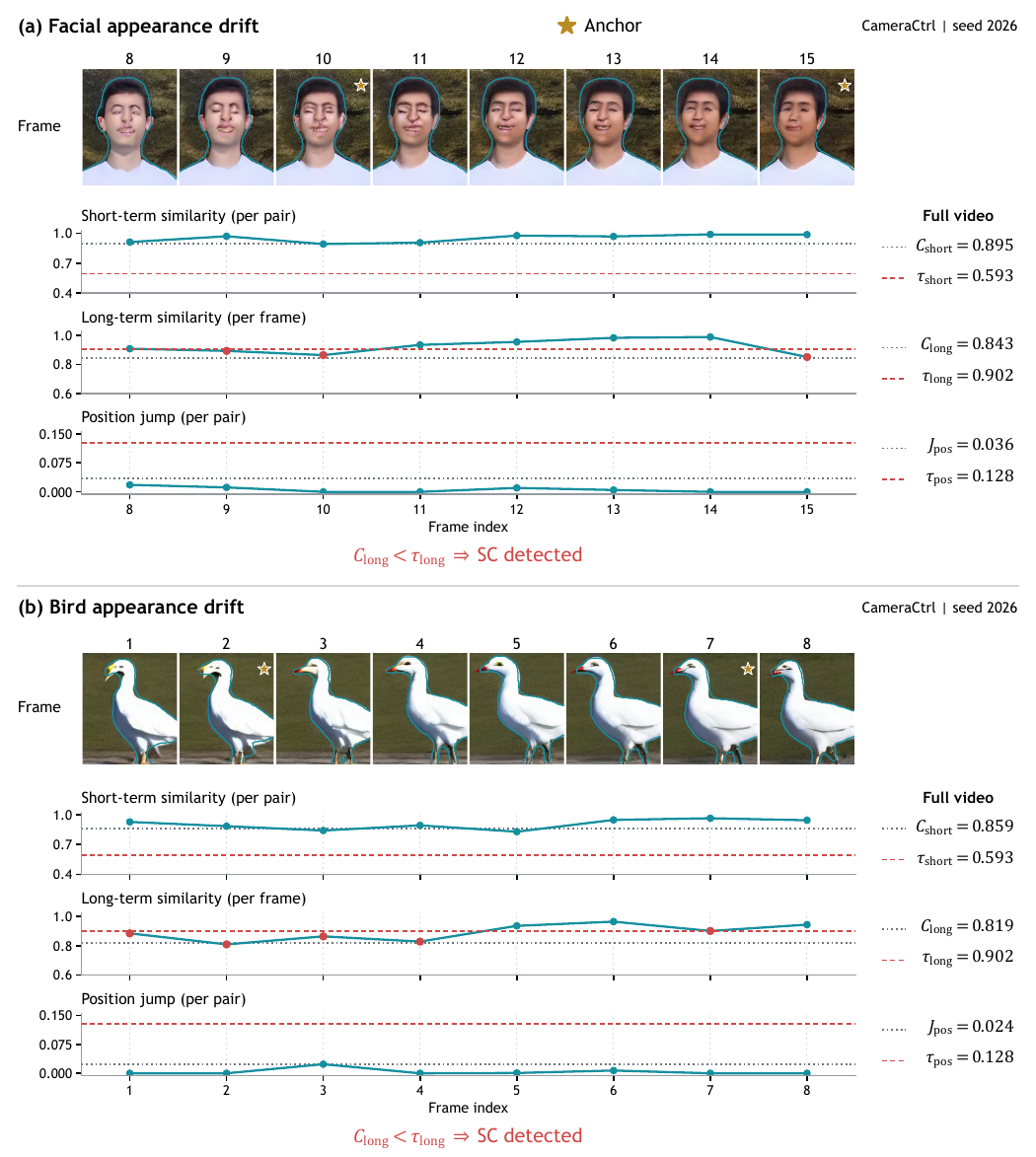}
\caption{Subject appearance drift: (a) facial changes and (b) changes in a bird's bill and head. Eight subject crops align with the three vertically stacked curves in each case. Short-term similarity remains high while the long-term criterion detects appearance drift. The examples show why adjacent-frame agreement alone can miss gradual identity changes. Cyan contours mark masks, gold stars mark anchors, and red points mark threshold crossings. Gray dotted and red dashed lines show full-video metrics and thresholds, respectively. Curves cover the displayed windows. Pair scores are assigned to the later frame and can use a preceding frame outside the window. Values at right identify the reference lines. Footers show the triggered comparisons.}
\label{fig:app_sc_examples}
\label{fig:app_sc_person_drift}
\label{fig:app_sc_bird_drift}
\end{figure*}

\paragraph{Appearance.}
Gray-background masked crops preserve aspect ratio at $224\times224$. Short-term features use true adjacent frames without bridging gaps. Long-term features select the best non-self anchor over the complete video. Strong adjacent agreement can therefore coexist with long-term drift (Fig.~\ref{fig:app_sc_examples}).

\paragraph{Position baseline.}
For valid pair indices $\mathcal I$, the reference excludes the current displacement:
\begin{equation}
\begin{aligned}
\mathcal{N}_t&=\{j\in\mathcal I:0<|j-t|\leq2\},\\[3pt]
\widetilde d_t&=\operatorname{median}_{j\in\mathcal{N}_t}d_j,
\qquad |\mathcal{N}_t|\geq2.
\end{aligned}
\label{eq:app_sc_position_baseline}
\end{equation}
It uses raw camera-compensated displacements before normalization by $\overline D_t$ and truncates at sequence boundaries. Figure~\ref{fig:app_sc_position_jump} gives $(122.39-6.62)/200.52\approx0.577$ for pair $3\rightarrow4$.

\paragraph{Validity.}
Fewer than eight valid subject frames yield Unobservable. Appearance needs six adjacent pairs, two anchors, and finite scores. Position needs one valid jump score. An observable subject missing either branch yields Invalid metric. With both valid, any threshold crossing diagnoses SC. Complete-video scores, rather than displayed windows, determine the result.


\twocolumn[{
\begin{minipage}{\textwidth}
\centering
\includegraphics[width=\textwidth]{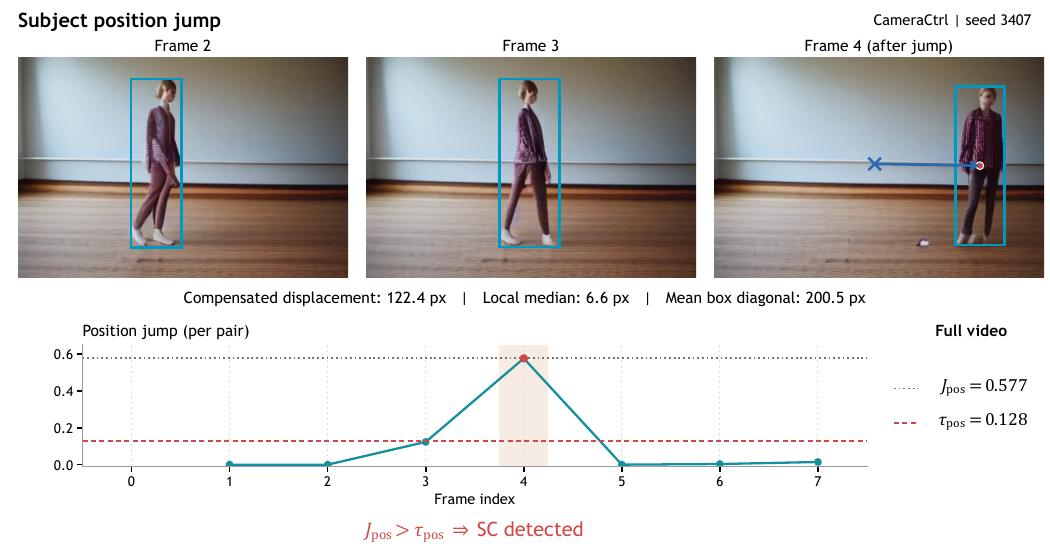}
\captionof{figure}{Subject position jump. Full frames 2--4 preserve the spatial reference around the $3\!\rightarrow\!4$ discontinuity. Cyan boxes mark the subject. The blue cross and arrow connect the background-predicted center to the observed center. The position curve covers frames 0--7, assigning each pair score to its later frame. Orange shading marks the jump. Red points mark threshold crossings. Gray dotted and red dashed lines show the complete-video position score and threshold, respectively, with values at right. The footer shows their comparison. Background compensation separates the abrupt subject displacement from the camera-induced motion.}
\label{fig:app_sc_position_jump}
\end{minipage}
\medskip
}]

\section{Correction algorithms and safeguards}
\label{sec:app_correction}
\subsection{Camera under-following correction}
\label{sec:app_uf_correction}
We provide implementation details of GMC and DGR for the UF correction procedure in Sec.~4.3 of the main paper.

\paragraph{Cumulative GMC warps.}
The cumulative correction warp $H_t$ for frame $t$ is computed from the desired-motion similarity $S_t^{(\alpha)}$ and observed background transform $W_t$ as
\begin{equation}
H_0=I,\qquad H_{t+1}=S_t^{(\alpha)}H_tW_t^{-1}.
\label{eq:app_gmc_warps}
\end{equation}
All frames use the largest common supported crop at the output aspect ratio, resized to $384\times256$. Non-finite warps or insufficient support reject the candidate. Increasing strengths are tested until UF passes with safeguards. Otherwise, DGR follows.

\paragraph{DGR response requirement.}
Let $q$ denote the target-aligned response ratio after intervention. Holding the normalized orthogonal-motion magnitude $p$ fixed, satisfying the MRR and TFDC thresholds $\tau_r$ and $\tau_d$ requires
\begin{equation}
\begin{aligned}
q\geq\tau_r,\quad
\frac{q}{\sqrt{q^2+p^2}}&\geq\tau_d\\
\Longrightarrow\quad
q&\geq\max\!\left(\tau_r,\frac{\tau_d p}{\sqrt{1-\tau_d^2}}\right).
\end{aligned}
\label{eq:app_dgr_increment}
\end{equation}
For $\tau_r=\tau_d=0.5$, subtracting $r$ and clipping at zero gives the main paper's $\Delta$. Re-diagnosis checks the actual response.

\paragraph{Interventions and search.}
T amplifies the trajectory, C strengthens camera conditioning, and T+C combines both.
For camera-to-world poses $P_t$, T scales relative increments by
\begin{equation}
\Delta P_t^{(\gamma)}=\exp\!\left(\gamma\log(P_t^{-1}P_{t+1})\right),
\label{eq:app_dgr_trajectory_increment}
\end{equation}
accumulated from the fixed first pose. Intrinsics stay fixed. Gain $1+\Delta/r$ is projection-capped for $0<r<0.5$. Otherwise, $\gamma=1$. C uses a denoising-decaying gain at Table~\ref{tab:app_camera_adapters}'s native injection points.

From full-dose T, C, and T+C probes, two refinement rounds use threshold interpolation or bisection to seek the weakest eligible individual doses. When none exists, a target-passing or lowest-deficit probe supplies that arm's joint dose. T+C is re-evaluated independently. All checks use the original trajectory, prompt, seed, and generator.

Among eligible videos, maximize
\begin{equation}
Q(V)=\frac{1}{F-1}\sum_{t=0}^{F-2}\mathbf{h}(I_t)^\top\mathbf{h}(I_{t+1}),
\label{eq:app_uf_selection_quality}
\end{equation}
where $\mathbf h$ is the normalized full-frame DINOv2 feature. Ties favor weaker intervention. This adjacent-frame score differs from original--final content similarity.

\subsection{Background reconstruction and residual refinement}
\label{sec:app_bg_correction}
\paragraph{Constraints.}
Table~\ref{tab:app_bg_constraints} specifies the residuals and weights used by the BG reconstruction objective in Sec.~4.3 of the main paper. Only supported repair pixels are unknown. Intact pixels remain fixed and subjects are excluded.

C aggregates mutually consistent intact colors. N/A use adjacent matches with background/structural support. Frobenius normalization balances group counts and scales. Empty groups are omitted. Components without a C/N anchor retain their colors.

\begin{table}[!htb]
\centering
\caption{Reconstruction constraints for one color channel. $\bar c_i$ is a robust canonical reference. $c_j$ is an intact matched color.}
\label{tab:app_bg_constraints}
\small
\setlength{\tabcolsep}{6pt}
\renewcommand{\arraystretch}{1.15}
\begin{tabular*}{\linewidth}{@{\extracolsep{\fill}}clc@{}}
\toprule
Group & Residual & Weight \\
\midrule
C & $z_i-\bar c_i$ & $0.50$ \\
N & $z_i-c_j$ & $0.25$ \\
A & $z_i-z_j$ & $0.25$ \\
\bottomrule
\end{tabular*}
\end{table}

\paragraph{Temporal reference.}
Residual edge/geometry errors define refinement regions, with
\begin{equation}
\widehat I_t(\mathbf{p})=
\operatorname{median}_{s\in\mathcal{N}_t(\mathbf{p})}
[\mathcal{W}_{s\to t}I_s](\mathbf{p})
\label{eq:app_bg_temporal_refinement}
\end{equation}
over valid nearby aligned samples, including the current frame. Fewer than two samples leave a pixel unchanged. Two iterations update regions/colors with fixed alignment. Weights taper to zero at boundaries and vanish outside repairs and on subjects. Acceptance follows Sec.~\ref{sec:app_sequential_safeguards}.

\subsection{Subject restoration and candidate selection}
\label{sec:app_sc_correction}
\begin{figure*}[t]
\centering
\includegraphics[width=\textwidth]{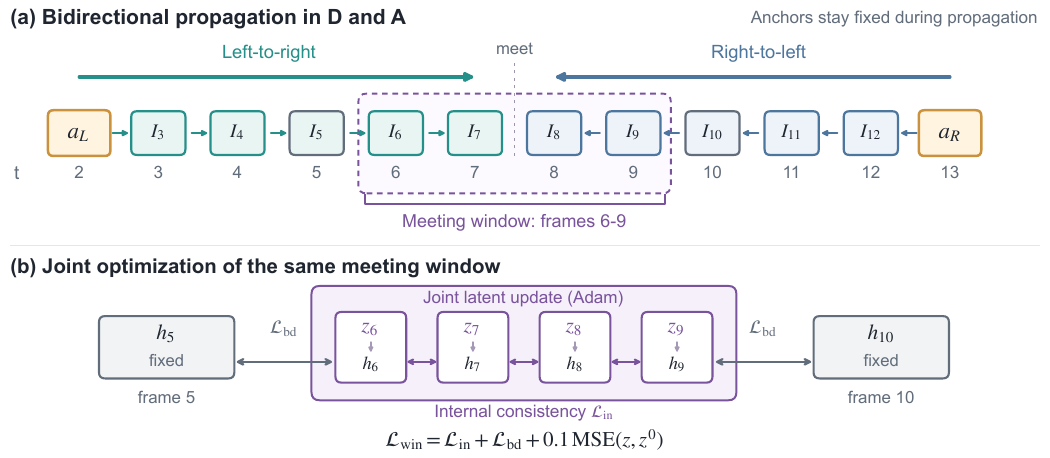}
\caption{Propagation inside D and A. (a) Example paths from anchors 2 and 13 meet between frames 7 and 8. Anchors remain fixed after A's preliminary alignment. (b) The same window updates $z_6,\ldots,z_9$, with frames 5 and 10 fixed. Each $h_t$ is the normalized DINO subject feature from the decoded latent. Internal, boundary, and initialization terms follow Eq.~\ref{eq:app_sc_window_loss}.}
\label{fig:app_sc_bidirectional_window}
\end{figure*}

Table~\ref{tab:app_sc_candidates} details the seven subject candidates used for coarse restoration in Sec.~4.3 of the main paper.

\paragraph{Geometry and candidates.}
Projection previews rank anchors by short-/long-term consistency, then quality and cross-anchor agreement. Centers follow the shared track. Position failures are smoothed after camera compensation with anchor centers pinned. Projection preserves aspect ratio and bounds scale changes.
\begin{table}[!htb]
\centering
\caption{Seven subject alternatives. A1--A3 denote ranked references. A1 is primary. Fixed-scale alternatives use guarded reference sizes.}
\label{tab:app_sc_candidates}
\small
\setlength{\tabcolsep}{4pt}
\renewcommand{\arraystretch}{1.12}
\begin{tabular}{@{}>{\raggedright\arraybackslash}p{0.15\linewidth}>{\raggedright\arraybackslash}p{0.80\linewidth}@{}}
\toprule
ID & Construction \\
\midrule
P & Direct projection from A1 with bounded scale variation. \\
\addlinespace[3pt]
D & Reference-conditioned diffusion with identity and temporal guidance. \\
\addlinespace[3pt]
A & Anchor appearance alignment followed by latent propagation. \\
\addlinespace[3pt]
F1--F3 & Fixed-scale projections at $1.08\times$ the size of A1, A2, and A3, respectively. \\
\addlinespace[3pt]
L & Fixed-scale projection at $1.24\times$ the size of A1 for greater replacement coverage. \\
\bottomrule
\end{tabular}
\end{table}
\paragraph{Propagation.}
The diffusion candidate D uses inpainting diffusion~\cite{rombach2022high} and IP-Adapter~\cite{ye2023ip}, conditioned on the prompt, anchor, and preceding result. The appearance-aligned propagation candidate A aligns nonprimary anchor latents to the primary appearance, then propagates without framewise diffusion. Let $z_t$ denote the latent for frame $t$ and $h_t$ its normalized DINO subject feature after decoding. With $d(u,v)=1-u^\top v$,
\begin{equation}
\begin{aligned}
\mathcal{L}_{\mathrm{prop}}(t)
&=d(h_t,h_a)+d(h_t,h_p)\\
&\quad+\lambda_0d(h_t,h_t^0).
\end{aligned}
\label{eq:app_sc_propagation_loss}
\end{equation}
Here $a$ and $p$ index the route anchor and the preceding frame along the propagation direction. $h_t^0$ is the subject feature before optimization, and $\lambda_0=0.1$ weights initialization fidelity. Bidirectional paths meet near the midpoint between anchors. To improve continuity where they meet, we jointly optimize a central latent window $z=\{z_l,\ldots,z_r\}$, spanning frames $l$ through $r$, by minimizing
\begin{equation}
\begin{aligned}
\mathcal{L}_{\mathrm{win}}&=\mathcal{L}_{\mathrm{in}}+\mathcal{L}_{\mathrm{bd}}+\lambda_0\operatorname{MSE}(z,z^0),\\
\mathcal L_{\mathrm{in}}&=\frac{1}{r-l}\sum_{t=l}^{r-1}d(h_t,h_{t+1}),\\
\mathcal L_{\mathrm{bd}}&=\tfrac12\bigl[d(h_l,h_{l-1})+d(h_r,h_{r+1})\bigr].
\end{aligned}
\label{eq:app_sc_window_loss}
\end{equation}
Here $z^0$ is the initial latent window, and the neighboring features $h_{l-1}$ and $h_{r+1}$ remain fixed. The terms $\mathcal L_{\mathrm{in}}$ and $\mathcal L_{\mathrm{bd}}$ penalize inconsistency within the window and across its boundaries, respectively (Fig.~\ref{fig:app_sc_bidirectional_window}).

\paragraph{Compositing and refinement.}
ProPainter~\cite{zhou2023propainter} removes the old subject/remnants. Direct completion and camera-aligned background plates are compared by boundary continuity, temporal agreement, and residual traces. Color matching and boundary blending integrate replacements. Four refinements target remnants, seams/background errors, unstable scale/detail, and weak background texture. The last adds temporally shared low-amplitude detail outside the subject. Each refines at most one coarse video: seven coarse plus up to four refined candidates.

\paragraph{Selection.}
Eligibility requires SC resolution, non-target safeguards, and the entering-anchor appearance check. Six normalized risks cover exposed completion, remnants, seams, sharpness, aspect ratio, and temporal scale change. Minimize maximum risk, then total risk and refinement magnitude. Appearance consistency breaks remaining ties. If none qualifies, retain the preceding video.

\raggedbottom
\subsection{Sequential correction and safeguards}
\label{sec:app_sequential_safeguards}

\paragraph{Intermediate acceptance.}
Following the correction order in Sec.~4.3 of the main paper, we skip resolved targets and re-diagnose each candidate with refreshed evidence. Rejection retains the preceding video and does not prevent attempts to correct subsequent original failures.
\begin{table}[!t]
\centering
\caption{Allowed non-target state transitions. P: Pass, F: Failure, N: Not applicable, I: Invalid metric, U: Unobservable. The current target must change from F to P.}
\label{tab:app_state_transitions}
\small
\setlength{\tabcolsep}{4pt}
\renewcommand{\arraystretch}{1.15}
\begin{tabular*}{\linewidth}{@{\extracolsep{\fill}}lccccc@{}}
\toprule
Entering state & P & F & N & I & U \\
\midrule
P & \textcolor[RGB]{34,139,34}{\ding{51}} & \textcolor[RGB]{210,35,25}{\ding{55}} & \textcolor[RGB]{210,35,25}{\ding{55}} & \textcolor[RGB]{210,35,25}{\ding{55}} & \textcolor[RGB]{210,35,25}{\ding{55}} \\
F & \textcolor[RGB]{34,139,34}{\ding{51}} & \textcolor[RGB]{34,139,34}{\ding{51}}$^\dagger$ & \textcolor[RGB]{210,35,25}{\ding{55}} & \textcolor[RGB]{210,35,25}{\ding{55}} & \textcolor[RGB]{210,35,25}{\ding{55}} \\
N & \textcolor[RGB]{210,35,25}{\ding{55}} & \textcolor[RGB]{210,35,25}{\ding{55}} & \textcolor[RGB]{34,139,34}{\ding{51}} & \textcolor[RGB]{210,35,25}{\ding{55}} & \textcolor[RGB]{210,35,25}{\ding{55}} \\
I & \textcolor[RGB]{34,139,34}{\ding{51}} & \textcolor[RGB]{210,35,25}{\ding{55}} & \textcolor[RGB]{210,35,25}{\ding{55}} & \textcolor[RGB]{34,139,34}{\ding{51}} & \textcolor[RGB]{210,35,25}{\ding{55}} \\
U & \textcolor[RGB]{34,139,34}{\ding{51}} & \textcolor[RGB]{210,35,25}{\ding{55}} & \textcolor[RGB]{210,35,25}{\ding{55}} & \textcolor[RGB]{210,35,25}{\ding{55}} & \textcolor[RGB]{34,139,34}{\ding{51}} \\
\bottomrule
\end{tabular*}
\par\smallskip
\raggedright\footnotesize $^\dagger$An original failure outside the current target may remain F while another target is corrected. If the current target remains F, reject the candidate. Preserving I or U does not count as a Pass.
\end{table}

For an entering failure $f$, let $s_j(V)$ be module $j$'s state and $\mathcal T_{\mathrm{state}}$ the relation in Table~\ref{tab:app_state_transitions}. Retain $V'$ iff
\begin{equation}
\begin{aligned}
A_f(V,V')={}&[s_f(V')=\mathrm{Pass}]\land\Gamma_f(V,V')\\
&\land\bigwedge_{j\ne f}[(s_j(V),s_j(V'))\in\mathcal T_{\mathrm{state}}],
\end{aligned}
\label{eq:app_intermediate_acceptance}
\end{equation}
where $\Gamma_f$ collects module checks.

\paragraph{Module checks.}
GMC: finite warps and at least $60\%$ common crop area. BG: eight valid pairs, mean repair coverage at most $60\%$, and subject protection. Single-failure BG also preserves entering subject observability, mean mask IoU $\geq0.90$, and anchor count. SC: diagnostic eligibility and appearance checks at the entering anchor indices. Quality risks guide refinement/ranking.

\paragraph{Secondary eligibility.}
Store candidates with introduced/recurring failures separately. A single-failure source qualifies only after its original target passes and another failure appears. For multi-failure sources, every original target must have reached Pass in its own attempt. These passes need not share one video. The saved candidate must still contain a failure. Invalidity, unobservability, or quality-check failure alone does not qualify. Re-diagnosis precedes one additional UF$\rightarrow$BG$\rightarrow$SC pass.

\paragraph{Final acceptance and rollback.}
For secondary input $V_s$, current failures $\mathcal F_s$, and original failures $\mathcal F_0$, require on the same final video
\begin{equation}
\bigwedge_{f\in\mathcal F_0\cup\mathcal F_s}
[s_f(V_s')=\mathrm{Pass}]
\quad\land\quad\text{all safeguards}.
\label{eq:app_secondary_acceptance}
\end{equation}
Apply the same transition/module checks. Earlier passes establish eligibility only. If final acceptance fails, restore the pre-secondary retained video despite intermediate progress. Allow one global secondary pass, separately from within-module refinements.

\newsavebox{\appUFValidationTable}
\begin{lrbox}{\appUFValidationTable}

\begin{minipage}{\linewidth}
\centering
\captionof{table}{UF predictions against geometric ground truth for all 210 videos. UF is the positive class.}
\label{tab:app_uf_controlled_validation}
\fontsize{9}{11}\selectfont
\setlength{\tabcolsep}{4pt}
\renewcommand{\arraystretch}{1.20}
\begin{tabular*}{\linewidth}{@{\extracolsep{\fill}}lrrr@{}}
\toprule
& \multicolumn{2}{c}{CamDoctor prediction} & \\
\cmidrule(lr){2-3}
Geometric ground truth & UF & Non-UF & Total \\
\midrule
UF & 137 & 3 & 140 \\
Non-UF & 2 & 68 & 70 \\
\midrule
Total & 139 & 71 & 210 \\
\bottomrule
\end{tabular*}
\end{minipage}
\end{lrbox}
\begin{table*}[!b]
\begin{minipage}{\textwidth}
\centering
\captionof{table}{Agreement with human labels. Each group gives its valid video count ($N$). A1, A2, and A3 denote annotators 1, 2, and 3, respectively. Their columns count videos on which CamDoctor agrees with that annotator. Mean accuracies are reported in Table~2 of the main paper.}
\label{tab:app_human_validation_counts}
\fontsize{9}{11}\selectfont
\setlength{\tabcolsep}{1.8pt}
\renewcommand{\arraystretch}{1.20}
\begin{tabular*}{\textwidth}{@{\extracolsep{\fill}}l*{12}{r}@{}}
\toprule
& \multicolumn{4}{c}{Joint} & \multicolumn{4}{c}{BG} & \multicolumn{4}{c}{SC} \\
\cmidrule(lr){2-5}\cmidrule(lr){6-9}\cmidrule(l){10-13}
Generator & Valid $N$ & A1 & A2 & A3 & Valid $N$ & A1 & A2 & A3 & Valid $N$ & A1 & A2 & A3 \\
\midrule
CameraCtrl & 897 & 781 & 799 & 774 & 899 & 824 & 838 & 820 & 377 & 319 & 328 & 315 \\
OmniCamera & 211 & 191 & 192 & 187 & 211 & 202 & 200 & 196 & 94 & 80 & 82 & 78 \\
UCPE / Wan & 203 & 189 & 187 & 179 & 203 & 198 & 198 & 190 & 94 & 82 & 81 & 78 \\
Wan2.1-Fun & 202 & 179 & 184 & 177 & 202 & 192 & 194 & 181 & 92 & 77 & 80 & 77 \\
CMG / OpenSora & 221 & 177 & 183 & 182 & 221 & 187 & 193 & 194 & 93 & 75 & 76 & 75 \\
Astronex & 232 & 229 & 229 & 224 & 232 & 231 & 232 & 230 & 92 & 90 & 89 & 86 \\
MotionCtrl / VC & 227 & 202 & 208 & 197 & 227 & 212 & 219 & 209 & 95 & 80 & 78 & 78 \\
\bottomrule
\end{tabular*}
\end{minipage}
\end{table*}

\section{Diagnostic validation and analysis}
\label{sec:app_diagnostic_validation}
\subsection{Controlled geometric validation of UF}
\label{sec:app_uf_validation}
Five Blender scenes (forest clearing, kitchen, urban street, bus terminal, and bus in an open lot) span depth variation and occlusion. The design is
\[
5\ \text{scenes}\times7\ \text{trajectories}\times6\ \text{conditions}
=210\ \text{videos}.
\]
Each has 16 frames at $384\times256$. T01--T07 are crossed with $25\%$, $40\%$, $60\%$, $100\%$, reverse, and directional deviation. Fractions use linear-center/geodesic-rotation interpolation. Reverse uses inverse relative poses. Deviation conjugates motion by $90^\circ$ about $y$ for axial translation, $z$ otherwise.

To establish geometric ground truth, we use the known 3D scene and camera poses to project the same visible background points under the actual and prescribed motions. Their exact optical flows determine the ground-truth label: UF if the geometric response ratio or directional agreement falls below $0.5$, and non-UF otherwise. Independently, CamDoctor estimates motion from the rendered RGB frames and compares it with the prescribed trajectory to predict UF or non-UF. Table~\ref{tab:app_uf_controlled_validation} compares these predictions with the geometric ground truth.

\noindent\usebox{\appUFValidationTable}\par\medskip
\subsection{Human validation of BG and SC}
\label{sec:app_human_validation}
\paragraph{Protocol.}
For the human validation in Sec.~5.2 of the main paper, each 240-video subset uses every evaluation prompt twice, without diagnosis or quality filtering. Each annotator reviews 2,400 videos in total, with no prompt overlap with Dev240. Three annotators work independently, blind to diagnoses. For BG, the two labels are \emph{background geometry drift} and \emph{no background geometry drift}. Normal dynamic-texture changes do not count as BG. For SC, the three labels are \emph{subject collapse}, \emph{no subject collapse}, and \emph{subject unobservable}. Ordinary action, pose, and viewpoint changes do not count as SC. A subject is unobservable when its consistency cannot be assessed reliably.

All participants in this section and Sec.~\ref{sec:app_human_preference} provided verbal informed consent. We did not seek formal ethics review because we regarded these as routine annotation and video-quality assessment tasks.

\paragraph{Scoring.}
Table~\ref{tab:app_human_validation_counts} gives individual counts. Invalid metrics are excluded from the corresponding accuracy denominator. SC additionally requires subject-designated inputs and includes Unobservable as a third class. Joint requires all applicable labels to agree, excluding invalid BG/SC. Average accuracies first over three annotators per generator, then equally over seven generators.

\onecolumn
\clearpage
\subsection{Failure combinations and diagnostic coverage}
\label{sec:app_failure_distribution}
\raggedbottom
\begingroup\normalsize
\noindent\begin{minipage}{\textwidth}
\centering
\captionsetup{skip=2pt}\captionof{table}{Initial diagnoses for 960 videos per generator. The columns give mutually exclusive detected-failure sets. The four combination columns together form the multi-failure group.}
\label{tab:app_failure_distribution}
\begingroup
\small
\setlength{\tabcolsep}{4pt}\setlength{\aboverulesep}{1.5pt}\setlength{\belowrulesep}{1.8pt}
\renewcommand{\arraystretch}{1.05}
\begin{tabular*}{\textwidth}{@{\extracolsep{\fill}}lrrrrrrrr@{}}
\toprule
Generator & None & UF only & BG only & SC only & UF+BG & UF+SC & BG+SC & UF+BG+SC \\
\midrule
CameraCtrl & 418 & 142 & 247 & 73 & 16 & 10 & 53 & 1 \\
OmniCamera & 498 & 368 & 30 & 48 & 2 & 8 & 6 & 0 \\
UCPE / Wan & 827 & 65 & 15 & 50 & 0 & 3 & 0 & 0 \\
Wan2.1-Fun & 803 & 73 & 30 & 44 & 1 & 2 & 7 & 0 \\
CMG / OpenSora & 250 & 187 & 313 & 33 & 87 & 28 & 46 & 16 \\
Astronex & 185 & 754 & 1 & 3 & 1 & 16 & 0 & 0 \\
MotionCtrl / VC & 350 & 55 & 389 & 61 & 6 & 13 & 85 & 1 \\
\bottomrule
\end{tabular*}
\endgroup
\end{minipage}

\begin{multicols}{2}
\ifdefined\makeLineNumberOdd
\renewcommand{\makeLineNumberOdd}{\docolaction{\makeLineNumberLeft}{}{\makeLineNumberRight}}
\let\makeLineNumberEven\makeLineNumberOdd
\fi
Table~\ref{tab:app_failure_distribution} covers all 6,720 initial videos. None denotes videos with no detected UF, BG, or SC.

Figure~\ref{fig:app_failure_group_heatmap} reports each generator's failure detection rates by scene category and camera trajectory. Each cell gives the percentage of videos flagged for that failure among those for which the corresponding diagnostic metric is computable for the given generator and category or trajectory. To compare motion types, we first compute three arithmetic means within each generator: forward, backward, and lateral motion for pure translation; $15^\circ$ and $45^\circ$ yaw for yaw; and orbit and forward orbit for orbital motion. We then average each group equally across the seven generators.

\noindent \textbf{Background geometry drift (BG).}
For six of the seven generators, BG detection rates are higher in both structured indoor and structured outdoor scenes than in weakly structured natural scenes. Across the seven generators, the mean BG detection rates for pure translation, yaw, and orbital motion are 15.2\%, 32.1\%, and 30.7\%, respectively. For every generator, the mean for yaw exceeds its mean for pure translation. Increasing yaw from $15^\circ$ to $45^\circ$ raises the BG detection rate for all seven generators. Overall, geometric drift is more likely in complex backgrounds. Generators also have more difficulty maintaining background geometry during yaw or orbital motion than during pure translation, particularly at larger yaw angles.

\noindent \textbf{Subject collapse (SC).}
In scenes containing a subject, all seven generators have higher SC detection rates against structured backgrounds than against simple ones. Across the seven generators, the mean SC detection rates for pure translation, yaw, and orbital motion are 21.0\%, 40.5\%, and 37.9\%, respectively. For each generator, the yaw and orbital means both exceed its pure-translation mean. All seven generators have a higher SC detection rate at $45^\circ$ yaw than at $15^\circ$ yaw. For six of them, $45^\circ$ yaw gives the highest rate among all eight trajectories. These results suggest that generators have more difficulty maintaining subject consistency against structured backgrounds. Subject collapse is also more common during yaw and orbital motion than during pure translation, most notably at $45^\circ$ yaw.
\end{multicols}
\noindent\begin{minipage}{\textwidth}
\centering
\includegraphics[width=\linewidth]{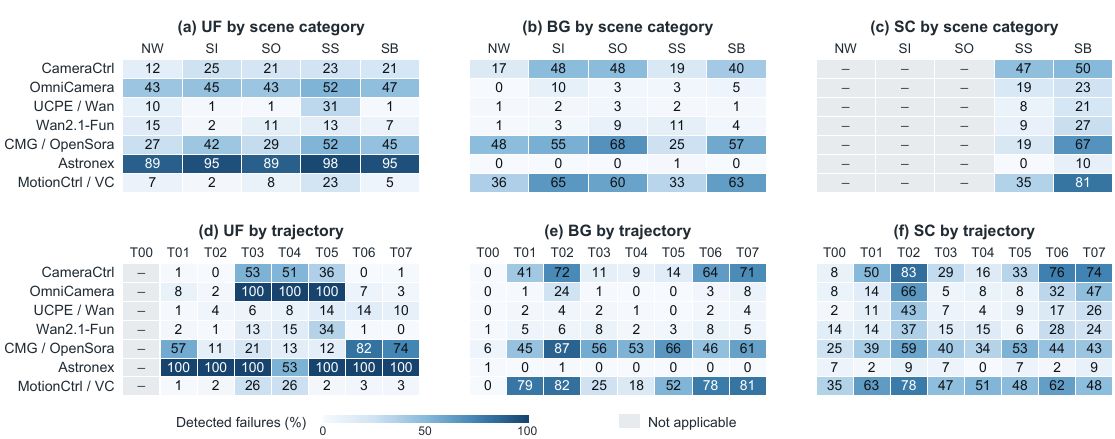}
\captionsetup{skip=2pt}\captionof{figure}{Initial failure detection rates (\%) by scene category (top) and trajectory (bottom). Cells show rounded percentages and are colored by the unrounded rates. Gray dashes denote inapplicable conditions. NW/SI/SO: weakly structured natural, structured indoor, and structured outdoor scenes. SS/SB: subjects with simple or structured backgrounds. Before filtering, each category and each trajectory contains 192 and 120 inputs per generator, respectively. Trajectory IDs follow Table~\ref{tab:app_trajectory_settings}.}
\label{fig:app_failure_group_heatmap}
\end{minipage}\par\endgroup

\twocolumn[{
\section{Correction results and human evaluation}
\label{sec:app_correction_results}
\subsection{Grouped correction results}
\label{sec:app_grouped_correction}
\noindent\begin{minipage}{\textwidth}
\centering
\captionof{table}{Complete correction and final outputs on initially flagged CamFailBench videos. (a) Complete/initial counts by failure group. Multi denotes at least two initial failures. Corr. and the prompt-cluster $95\%$ CI are percentages. (b) Complete, Partial retained, and Original retained sum to Initial. The latter two are incomplete. Secondary complete is included in Complete.}
\label{tab:app_grouped_correction}
\begingroup
\small
\setlength{\tabcolsep}{3pt}
\renewcommand{\arraystretch}{1.1}
\begin{tabular*}{\textwidth}{@{\extracolsep{\fill}}lrrrrrrr@{}}
\toprule
\multicolumn{8}{@{}l}{\textbf{(a) Complete correction by initial failure group}}\\[1pt]
Generator & UF only & BG only & SC only & Multi & Overall & Corr. (\%) & $95\%$ CI (\%) \\
\midrule
CameraCtrl & 131/142 & 187/247 & 62/73 & 47/80 & 427/542 & 78.78 & 74.82--82.88 \\
OmniCamera & 361/368 & 23/30 & 41/48 & 12/16 & 437/462 & 94.59 & 92.73--96.43 \\
UCPE / Wan & 59/65 & 7/15 & 38/50 & 3/3 & 107/133 & 80.45 & 73.91--86.44 \\
Wan2.1-Fun & 71/73 & 22/30 & 30/44 & 8/10 & 131/157 & 83.44 & 76.25--90.44 \\
CMG / OpenSora & 157/187 & 265/313 & 17/33 & 120/177 & 559/710 & 78.73 & 74.20--83.06 \\
Astronex & 643/754 & 1/1 & 3/3 & 12/17 & 659/775 & 85.03 & 83.29--86.66 \\
MotionCtrl / VC & 53/55 & 334/389 & 52/61 & 68/105 & 507/610 & 83.11 & 79.48--86.55 \\
\bottomrule
\end{tabular*}
\par\vspace{4pt}
\begin{tabular*}{\textwidth}{@{\extracolsep{\fill}}lrrrrr@{}}
\toprule
\multicolumn{6}{@{}l}{\textbf{(b) Final output disposition and secondary successes}}\\[1pt]
Generator & Initial & Complete & Partial retained & Original retained & Secondary complete \\
\midrule
CameraCtrl & 542 & 427 & 26 & 89 & 9 \\
OmniCamera & 462 & 437 & 3 & 22 & 2 \\
UCPE / Wan & 133 & 107 & 0 & 26 & 1 \\
Wan2.1-Fun & 157 & 131 & 2 & 24 & 5 \\
CMG / OpenSora & 710 & 559 & 43 & 108 & 16 \\
Astronex & 775 & 659 & 5 & 111 & 0 \\
MotionCtrl / VC & 610 & 507 & 34 & 69 & 6 \\
\bottomrule
\end{tabular*}
\endgroup
\end{minipage}

\par\medskip
}]

\par
\paragraph{Output accounting.}
Table~\ref{tab:app_grouped_correction} fixes initial failure groups and includes every flagged video in the denominator. In (b), the disjoint totals across generators are Complete (2,827), Partial retained (113), and Original retained (449):
\begingroup\setlength{\abovedisplayskip}{2pt}\setlength{\belowdisplayskip}{2pt}\setlength{\abovedisplayshortskip}{2pt}\setlength{\belowdisplayshortskip}{2pt}\[
\begin{gathered}
2{,}827+113+449=3{,}389,\\
N_{\mathrm{changed}}=2{,}827+113=2{,}940.
\end{gathered}
\]\endgroup
All 113 Partial retained outputs come from videos with multiple initial failures. At least one target is resolved by an accepted step, but at least one original failure remains in the retained video. If a later candidate is rejected, the last accepted video is kept. If a secondary pass fails final acceptance, the video retained before that pass is restored. Original retained returns the unchanged source. The 39 secondary successes are already included in Complete.

\paragraph{Uncertainty.}
Use 10,000 prompt-cluster bootstrap replicates: resample 120 prompts, retaining all eight trajectories per prompt, and recompute complete/flagged. The $95\%$ confidence interval for the complete correction rate spans the 2.5th to 97.5th percentiles of these estimates.

\subsection{Continuous metrics and content preservation}
\label{sec:app_continuous_metrics}
\begingroup\normalsize
Table~\ref{tab:app_continuous_metrics}(a) fixes initial module-failure cohorts, including multi-failure, incomplete, and unchanged outputs. All have valid paired scores. Across all seven generators, the paired means of all six metrics move toward their desired values. For MRR, the ideal value is 1. The BG cohort for Astronex contains only two videos.

The mean position-jump score $J_{\mathrm{pos}}$ changes relatively little, from 0.0707 to 0.0543, and some videos show a small increase after correction (Fig.~\ref{fig:app_continuous_metric_changes}(f)). Among the 607 videos with initial SC, the median initial score is 0.0394, well below the failure threshold of 0.1275. Even without a position jump, errors in subject localization and camera-motion compensation impose a practical noise floor. Scores already near this floor can fluctuate or rise slightly after correction while remaining below threshold. Of the 214 videos with an increase, the median rise is 0.0076 and 202 remain below threshold. The number failing the position check falls from 83 to 37. Four newly cross the threshold and count as incomplete corrections. Position jumps are therefore not the main problem for most videos with SC.

Content DINO averages cosine similarities of normalized ViT-B/14 class tokens~\cite{oquab2024dinov} over 16 corresponding $224\times224$ original--final frames, then videos. Table~\ref{tab:app_continuous_metrics}(b) covers all 2,940 changed outputs, including partial corrections, with prompt-cluster intervals.
\par\endgroup
\onecolumn
\noindent\begin{minipage}{\textwidth}
\centering
\captionof{table}{Continuous metrics on CamFailBench. (a) Paired means before and after correction and UF/BG/SC counts for initial module failures. MRR has ideal value 1. (b) DINO on all changed videos. CI denotes the $95\%$ prompt-cluster confidence interval.}
\label{tab:app_continuous_metrics}
\begingroup
\fontsize{9}{11}\selectfont
\setlength{\tabcolsep}{3pt}
\renewcommand{\arraystretch}{1.15}
\begin{tabular*}{\textwidth}{@{\extracolsep{\fill}}llcrrrrrr@{}}
\toprule
\multicolumn{9}{@{}l}{\textbf{(a) Paired diagnostic metrics}}\\[4pt]
Generator & Stage & $n_{\rm UF}/n_{\rm BG}/n_{\rm SC}$ & MRR $\uparrow$ & TFDC $\uparrow$ & $\mathrm{PBR}\downarrow$ & $C_{\rm short}\uparrow$ & $C_{\rm long}\uparrow$ & $J_{\rm pos}\downarrow$ \\
\midrule
CameraCtrl & Before & 169/317/137 & $-0.049$ & $0.359$ & $0.0379$ & $0.822$ & $0.800$ & $0.0562$ \\
 & After & & $0.423$ & $0.692$ & $0.0197$ & $0.901$ & $0.915$ & $0.0419$ \\
\specialrule{0.25pt}{2.5pt}{2.5pt}
OmniCamera & Before & 378/38/62 & $0.029$ & $0.052$ & $0.0191$ & $0.846$ & $0.819$ & $0.0787$ \\
 & After & & $0.598$ & $0.863$ & $0.0104$ & $0.899$ & $0.913$ & $0.0459$ \\
\specialrule{0.25pt}{2.5pt}{2.5pt}
UCPE / Wan & Before & 68/15/53 & $0.269$ & $0.511$ & $0.0185$ & $0.868$ & $0.844$ & $0.0525$ \\
 & After & & $0.659$ & $0.805$ & $0.0114$ & $0.904$ & $0.914$ & $0.0416$ \\
\specialrule{0.25pt}{2.5pt}{2.5pt}
Wan2.1-Fun & Before & 76/38/53 & $0.275$ & $0.529$ & $0.0170$ & $0.831$ & $0.821$ & $0.1047$ \\
 & After & & $0.626$ & $0.810$ & $0.0064$ & $0.876$ & $0.892$ & $0.0985$ \\
\specialrule{0.25pt}{2.5pt}{2.5pt}
CMG / OpenSora & Before & 318/462/123 & $0.234$ & $0.691$ & $0.0465$ & $0.769$ & $0.773$ & $0.0943$ \\
 & After & & $0.661$ & $0.870$ & $0.0173$ & $0.835$ & $0.852$ & $0.0764$ \\
\specialrule{0.25pt}{2.5pt}{2.5pt}
Astronex & Before & 771/2/19 & $-0.103$ & $0.083$ & $0.0188$ & $0.903$ & $0.865$ & $0.0510$ \\
 & After & & $0.515$ & $0.807$ & $0.0071$ & $0.943$ & $0.954$ & $0.0376$ \\
\specialrule{0.25pt}{2.5pt}{2.5pt}
MotionCtrl / VC & Before & 75/481/160 & $0.334$ & $0.521$ & $0.0307$ & $0.815$ & $0.804$ & $0.0589$ \\
 & After & & $0.645$ & $0.788$ & $0.0107$ & $0.898$ & $0.914$ & $0.0429$ \\
\bottomrule
\end{tabular*}
\par\medskip
\renewcommand{\arraystretch}{1.15}
\begin{tabular*}{\textwidth}{@{\extracolsep{\fill}}lccc@{}}
\toprule
\multicolumn{4}{@{}l}{\textbf{(b) Full-frame content preservation}}\\[1pt]
Generator & Changed $n$ & Mean DINO & Prompt-cluster $95\%$ CI \\
\midrule
CameraCtrl & 453 & 0.921 & 0.913--0.928 \\
OmniCamera & 440 & 0.955 & 0.949--0.960 \\
UCPE / Wan & 107 & 0.942 & 0.928--0.954 \\
Wan2.1-Fun & 133 & 0.946 & 0.929--0.961 \\
CMG / OpenSora & 602 & 0.913 & 0.905--0.922 \\
Astronex & 664 & 0.973 & 0.970--0.976 \\
MotionCtrl / VC & 541 & 0.939 & 0.932--0.945 \\
\bottomrule
\end{tabular*}
\endgroup
\end{minipage}

\par\medskip
\noindent\begin{minipage}{\textwidth}
\centering
\includegraphics[width=\textwidth]{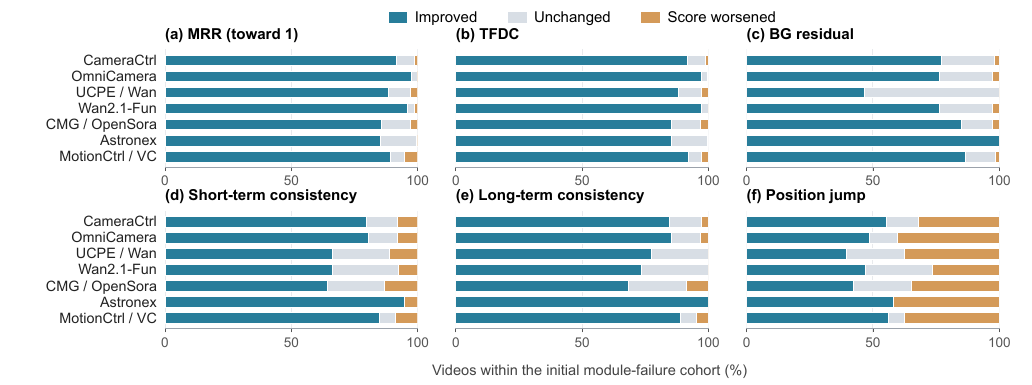}
\captionof{figure}{Paired score changes in the cohorts of Table~\ref{tab:app_continuous_metrics}(a). Bars sum to $100\%$. Changes follow the table's directions, using distance to 1 for MRR. Equal scores are unchanged. Model order is shared across panels. The three SC panels share the same cohort.}
\label{fig:app_continuous_metric_changes}
\end{minipage}

\clearpage
\subsection{Human quality evaluation}
\label{sec:app_human_preference}
\noindent\begin{minipage}{\textwidth}
\centering
\captionof{table}{Individual better/comparable/worse judgments (B/C/W, \%) for corrected videos. Each rater evaluates the same 100 pairs per generator.}
\label{tab:app_human_preference}
\begingroup
\fontsize{9}{11}\selectfont
\setlength{\tabcolsep}{4pt}
\renewcommand{\arraystretch}{1.20}
\begin{tabular*}{\textwidth}{@{\extracolsep{\fill}}lrrrrrrrrr@{}}
\toprule
& \multicolumn{3}{c}{Rater 1} & \multicolumn{3}{c}{Rater 2} & \multicolumn{3}{c}{Rater 3} \\
\cmidrule(lr){2-4}\cmidrule(lr){5-7}\cmidrule(l){8-10}
Generator & B & C & W & B & C & W & B & C & W \\
\midrule
CameraCtrl & 57 & 27 & 16 & 66 & 23 & 11 & 65 & 28 & 7 \\
OmniCamera & 83 & 5 & 12 & 80 & 9 & 11 & 85 & 5 & 10 \\
UCPE / Wan & 52 & 15 & 33 & 58 & 32 & 10 & 59 & 28 & 13 \\
Wan2.1-Fun & 57 & 22 & 21 & 58 & 32 & 10 & 68 & 20 & 12 \\
CMG / OpenSora & 69 & 18 & 13 & 70 & 21 & 9 & 66 & 24 & 10 \\
Astronex & 79 & 17 & 4 & 76 & 18 & 6 & 79 & 15 & 6 \\
MotionCtrl / VC & 54 & 31 & 15 & 58 & 31 & 11 & 60 & 30 & 10 \\
\bottomrule
\end{tabular*}
\endgroup
\end{minipage}

\par\medskip
\noindent\begin{minipage}{\textwidth}
\centering
\captionof{table}{Diagnostic ablations on CameraCtrl. Each rater's columns give the number of matching predictions and the corresponding accuracy. The mean is taken across raters. Temporal mean replaces the lower quartile in the full BG rule. Removing photometric gating or spatial support gives the largest drops in BG accuracy. Removing spatial support retains the structural mask and local aggregation. For SC, the full rule exceeds the strongest single signal, long-term consistency, by 8.05 percentage points.}
\label{tab:app_diagnostic_ablations}
\begingroup
\fontsize{9}{11}\selectfont
\setlength{\tabcolsep}{3pt}
\renewcommand{\arraystretch}{1.20}
\begin{tabular*}{\textwidth}{@{\extracolsep{\fill}}lrrrrrrr@{}}
\toprule
& \multicolumn{2}{c}{Rater 1} & \multicolumn{2}{c}{Rater 2} & \multicolumn{2}{c}{Rater 3} & \\
\cmidrule(lr){2-3}\cmidrule(lr){4-5}\cmidrule(lr){6-7}
Configuration & Correct & Acc. (\%) & Correct & Acc. (\%) & Correct & Acc. (\%) & Mean (\%) \\
\midrule
\multicolumn{8}{@{}l}{\textbf{(a) BG components} \enspace ($n=899$ per rater)}\\
\textbf{Full} & \textbf{824} & \textbf{91.66} & \textbf{838} & \textbf{93.21} & \textbf{820} & \textbf{91.21} & \textbf{92.03} \\
w/o photometric gate & 503 & 55.95 & 505 & 56.17 & 497 & 55.28 & 55.80 \\
w/o dynamic weighting & 737 & 81.98 & 741 & 82.42 & 729 & 81.09 & 81.83 \\
w/o spatial-support factor & 533 & 59.29 & 533 & 59.29 & 525 & 58.40 & 58.99 \\
Temporal mean & 750 & 83.43 & 754 & 83.87 & 750 & 83.43 & 83.57 \\
\midrule
\multicolumn{8}{@{}l}{\textbf{(b) SC signals} \enspace ($n=377$ per rater)}\\
\textbf{Full} & \textbf{319} & \textbf{84.62} & \textbf{328} & \textbf{87.00} & \textbf{315} & \textbf{83.55} & \textbf{85.06} \\
Short-term only & 252 & 66.84 & 256 & 67.90 & 252 & 66.84 & 67.20 \\
Long-term only & 288 & 76.39 & 297 & 78.78 & 286 & 75.86 & 77.01 \\
Position only & 252 & 66.84 & 260 & 68.97 & 246 & 65.25 & 67.02 \\
\bottomrule
\end{tabular*}
\endgroup
\end{minipage}

\newcommand{\appHumanEvaluationText}{%
\paragraph{Sampling and review.}
Sample 100 changed videos per generator without replacement, proportional to initial failure groups with at least one per nonempty group. The 700 pairs include 22 incomplete corrections and undergo no quality filtering. Three raters view identical pairs with randomized A/B positions and replay. Identities, generators, and diagnoses are hidden. Ethics/consent follow Sec.~\ref{sec:app_human_validation}.

Raters assess overall quality across camera response, structure, subject naturalness, sharpness, and temporal consistency. B/C/W means corrected is better/\allowbreak comparable/\allowbreak worse. Average the three raters for the main-paper results. UF-only contributes 82 OmniCamera and 96 \mbox{Astronex} pairs. BG-only contributes 62 MotionCtrl pairs. Human judgments capture blur, repair artifacts, and pasted appearance beyond diagnostic success.
\par}

\begin{multicols}{2}
\ifdefined\makeLineNumberOdd
\renewcommand{\makeLineNumberOdd}{\docolaction{\makeLineNumberLeft}{}{\makeLineNumberRight}}
\let\makeLineNumberEven\makeLineNumberOdd
\fi
\appHumanEvaluationText
\section{Ablation studies and robustness}
\label{sec:app_ablations_robustness}
\subsection{Diagnostic component ablations}
\label{sec:app_diagnostic_ablations}
We evaluate each CameraCtrl configuration against the three annotators' blinded labels from Sec.~\ref{sec:app_human_validation}. We keep the full method's applicability, validity, and observability decisions and the Dev thresholds fixed across configurations. SC counts unobservable as a third class.

\end{multicols}
\clearpage
\begingroup

\noindent\begin{minipage}{\linewidth}
\centering
\captionof{table}{CameraCtrl results across two generation seeds, with 960 videos per seed. Failure rows show complete/initial counts and rates. Each video's group is fixed by its initial diagnosis. DINO uses all changed videos.}
\label{tab:app_cross_seed}
\begingroup
\fontsize{9}{11}\selectfont
\setlength{\tabcolsep}{2pt}
\renewcommand{\arraystretch}{1.20}
\begin{tabular*}{\linewidth}{@{\extracolsep{\fill}}lrr@{}}
\toprule
Group / statistic & Seed 2026 & Seed 3407 \\
\midrule
UF-only & 131/142 (92.25\%) & 104/119 (87.39\%) \\
BG-only & 187/247 (75.71\%) & 206/269 (76.58\%) \\
SC-only & 62/73 (84.93\%) & 53/63 (84.13\%) \\
Multi & 47/80 (58.75\%) & 52/79 (65.82\%) \\
\midrule
Overall & 427/542 (78.78\%) & 415/530 (78.30\%) \\
Changed videos & 453 & 439 \\
Mean DINO & 0.921 & 0.914 \\
\bottomrule
\end{tabular*}
\endgroup
\end{minipage}

\par\vspace{22pt}
\noindent\begin{minipage}{\linewidth}
\centering
\captionof{table}{Mean runtime of CameraCtrl diagnosis and correction on CamFailBench. Times are per source video, except for DGR generation, which is per candidate. The GMC time includes provisional candidate evaluation. A dagger marks means that include batch elapsed time apportioned across source videos.}
\label{tab:app_compute_cost}
\begingroup
\small
\setlength{\tabcolsep}{3pt}
\renewcommand{\arraystretch}{1.20}
\begin{tabular*}{\linewidth}{@{\extracolsep{\fill}}lllr@{}}
\toprule
& Stage & Timing unit & Mean (s) \\
\midrule
Diagnosis & Full initial diagnosis$^\dagger$ & Source video & 14.15 \\
\midrule
UF & Geometric motion compensation$^\dagger$ & Source video ($n=142$) & 94.55 \\
& Diagnosis-guided regeneration & Candidate ($n=124$) & 11.39 \\
\midrule
BG & Background reconstruction & Source video ($n=247$) & 40.90 \\
 & Residual refinement & Source video ($n=246$) & 4.46 \\
\midrule
SC & Coarse restoration$^\dagger$ & Source video ($n=73$) & 62.35 \\
 & Targeted refinement & Source video ($n=69$) & 23.01 \\
\bottomrule
\end{tabular*}
\endgroup
\end{minipage}

\par\medskip
\subsection{Cross-seed robustness and computational cost}
\label{sec:app_cross_seed_cost}
\begin{multicols*}{2}
\ifdefined\makeLineNumberOdd
\renewcommand{\makeLineNumberOdd}{\docolaction{\makeLineNumberLeft}{}{\makeLineNumberRight}}
\let\makeLineNumberEven\makeLineNumberOdd
\fi
\paragraph{Cross-seed evaluation.}
Table~\ref{tab:app_cross_seed} compares CameraCtrl seeds 2026 and 3407 on the same 960 inputs, with fixed generation settings, thresholds, and correction rules. DINO includes all changed videos, including incomplete corrections.

\paragraph{Timing scope.}
Table~\ref{tab:app_compute_cost} reports CameraCtrl timings for 16-frame, $384\times256$ videos on one to seven 24\,GB NVIDIA RTX 4090 GPUs. The correction cohorts use \mbox{CamFailBench} Main960, seed 2026. Recorded stages include computation and input/output, excluding separate model initialization and untimed steps.

{DGR timing covers 124 candidates from 21 sources. In the separate UF-only cohort, 15/142 sources trigger DGR, yielding 88 candidates. Secondary correction is invoked for 12/542 flagged CameraCtrl videos. One BG reconstruction fails before refinement. SC coarse restoration includes seven-candidate construction and initial pixel restoration. Targeted refinement is timed on the 69 source videos that reach that stage.\par}
\end{multicols*}
\endgroup

\par
\onecolumn
\section{Additional qualitative examples}
\label{sec:app_qualitative_examples}

\begin{minipage}{\textwidth}
\centering
\includegraphics[width=0.93\textwidth]{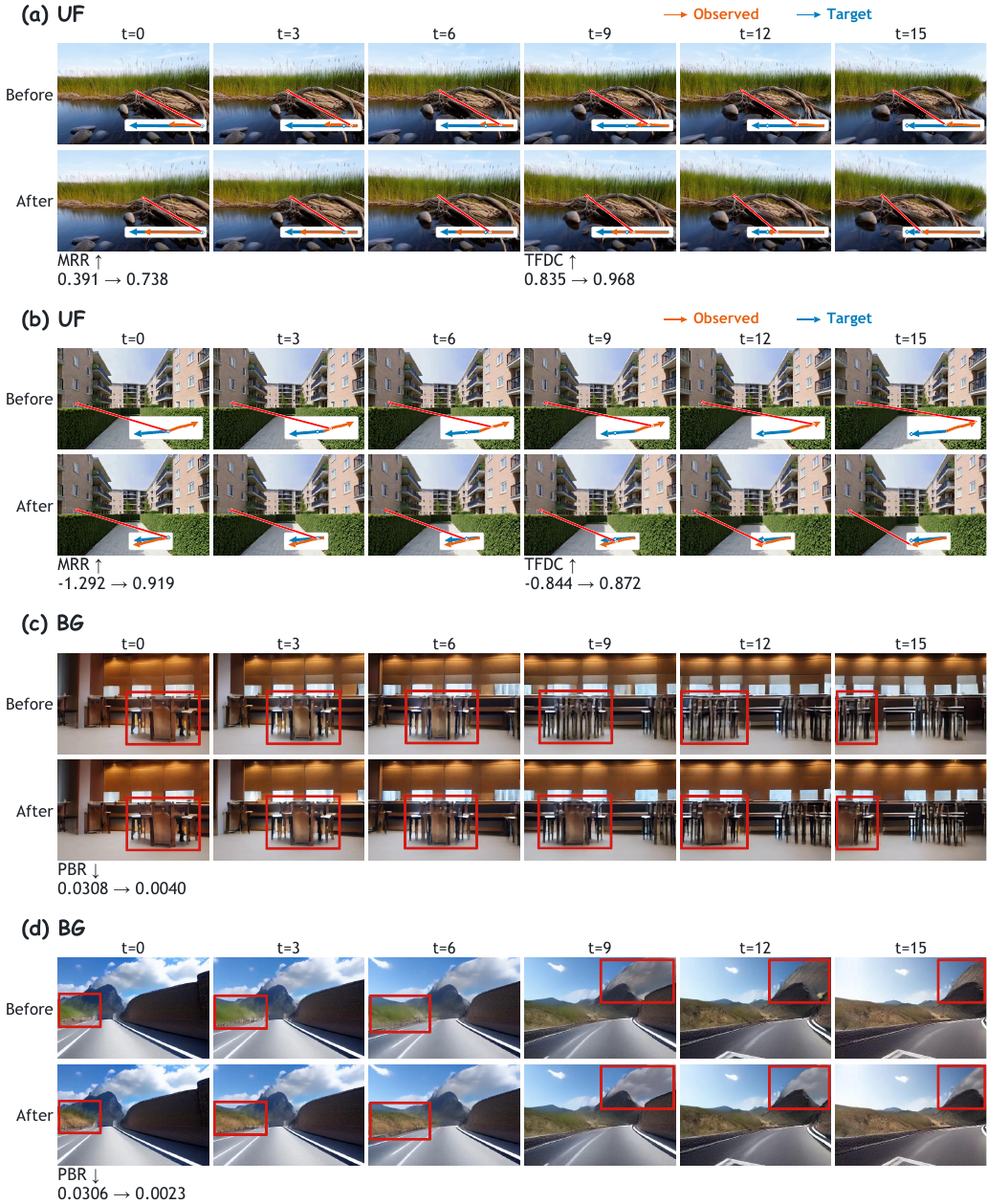}
\captionof{figure}{Additional UF and BG corrections. Six sampled frames compare original and corrected videos. Blue and orange arrows show target and observed motion, respectively. The red line links the tracked point to its position on the observed trajectory. Red boxes mark affected background regions. Metrics summarize the full videos. UF correction strengthens agreement with the prescribed motion, while BG correction reduces localized structural inconsistencies across the displayed views.}
\label{fig:app_qualitative_uf_bg}
\end{minipage}

\clearpage
\begin{figure}[p]
\centering
\includegraphics[width=0.93\textwidth]{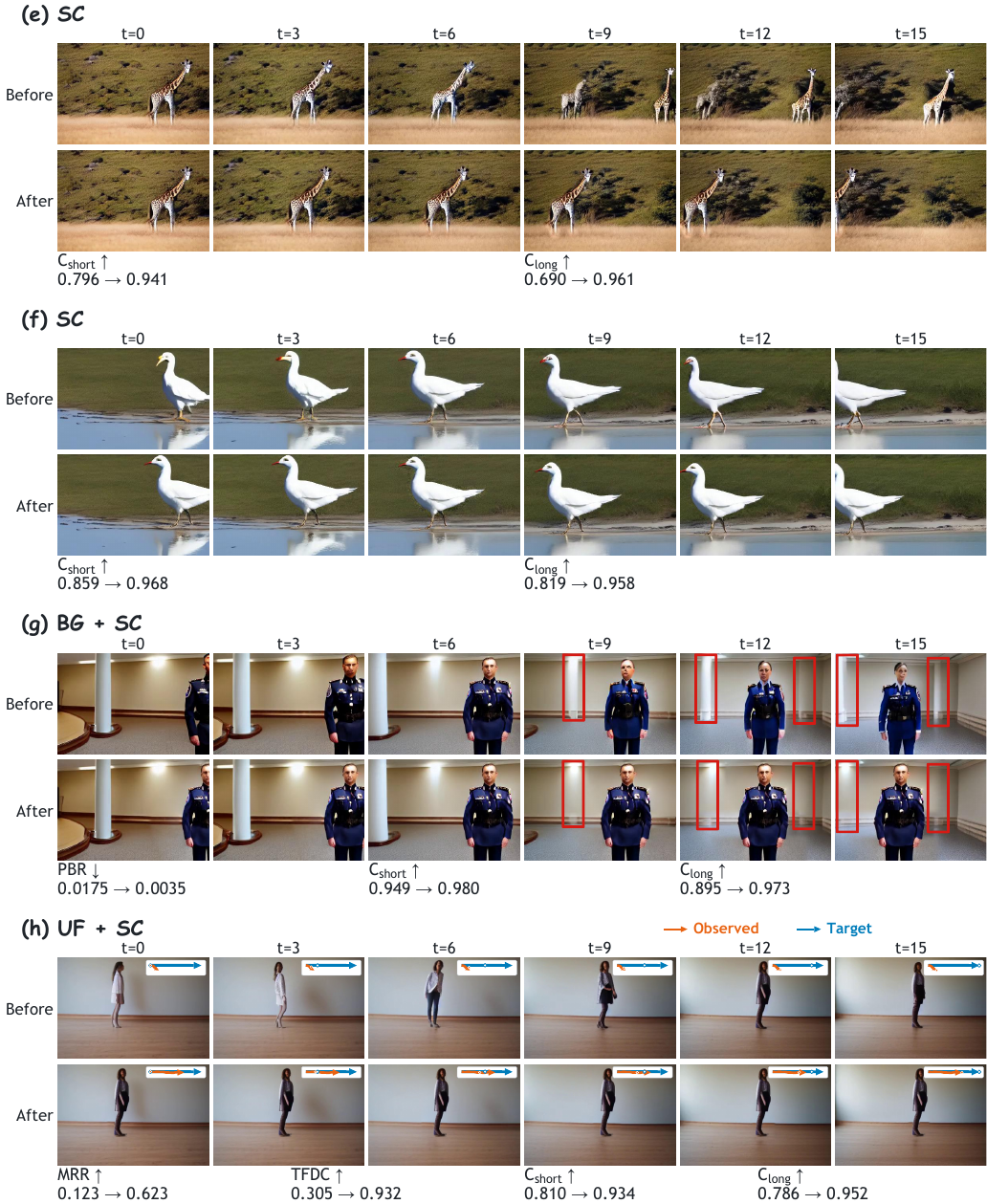}
\caption{Additional SC and multi-failure corrections. In (e) and (f), subject appearance stays more consistent along the camera path after restoration. The last two cases combine SC with BG or UF. In (g), red boxes mark the affected background region. In (h), blue and orange arrows compare cumulative target and observed background motion over valid frame pairs. No red connector is shown because no suitable background landmark is available for annotation. Metrics below each case compare the full original and corrected videos.}
\label{fig:app_qualitative_sc_multi}
\end{figure}

\clearpage
\twocolumn
{
\small
\bibliographystyle{ieeenat_fullname}
\bibliography{main}
}